\documentclass[10pt,twocolumn,letterpaper]{article}

\usepackage[pagenumbers]{cvpr} 

\usepackage[T1,OT1]{fontenc}
\DeclareTextSymbolDefault{\textquotedbl}{T1}
\usepackage{listings}
\usepackage[most]{tcolorbox}
\newtcolorbox{promptbox}[1][]{%
  enhanced, breakable,
  colback=piSlateTint, colframe=piInk,
  colbacktitle=piInk, coltitle=white,
  fonttitle=\bfseries\small, fontupper=\small,
  boxrule=0.6pt, arc=2pt,
  left=6pt, right=6pt, top=5pt, bottom=5pt,
  before upper={\setlength{\parskip}{4pt}\raggedright},
  title={#1}}
\lstdefinelanguage{JSON}{
  morekeywords={true,false,null},
  morestring=[b]"
}
\lstdefinestyle{supplementcode}{
  basicstyle=\ttfamily\footnotesize,
  keywordstyle=\color{blue!60!black},
  commentstyle=\color{green!40!black},
  stringstyle=\color{green!40!black},
  numbers=left,
  numberstyle=\scriptsize\color{black!65},
  numbersep=6pt,
  xleftmargin=1.5em,
  columns=fullflexible,
  keepspaces=true,
  showstringspaces=false,
  upquote=true,
  breaklines=true,
  captionpos=b,
  abovecaptionskip=3pt,
  belowcaptionskip=0pt
}

\usepackage{pilab-tables}
\usepackage{pilab-figures}
\renewcommand{\pifT}{\fontfamily{phv}\fontsize{8.5}{10}\selectfont\bfseries}
\renewcommand{\pifS}{\fontfamily{phv}\fontsize{7}{8.4}\selectfont}
\tikzset{pi signal/.append style={font=\fontfamily{phv}\fontsize{7}{8.4}\selectfont}}
\newcommand{\piaxbadge}[4]{
  \def\piaxfill{#2}\ifx\relax#3\relax\else\def\piaxfill{#3}\fi
  \tikz[baseline=0.16em, x=1.05em, y=1.05em, line cap=round, line join=round, sharp corners, solid]{%
    \useasboundingbox (0,0) rectangle (1,1);
    \fill[\piaxfill, rounded corners=0.2em] (0,0) rectangle (1,1);
    \begin{scope}[draw=#1, fill=#1, line width=0.07em] #4 \end{scope}}}
\expandafter\newcommand\csname piaxIreasoning\endcsname[1]{\piaxbadge{piViolet}{piVioletTint}{#1}{%
  \draw (0.5,0.6) circle (0.2); \draw (0.41,0.31) -- (0.59,0.31); \draw (0.44,0.2) -- (0.56,0.2);}}
\expandafter\newcommand\csname piaxIbrute\endcsname[1]{\piaxbadge{piSky}{piSkyTint}{#1}{%
  \fill[rounded corners=0.05em] (0.26,0.2) rectangle (0.74,0.54); \draw (0.36,0.54) -- (0.36,0.66) arc (180:0:0.14) -- (0.64,0.54);}}
\expandafter\newcommand\csname piaxIhorizon\endcsname[1]{\piaxbadge{piBlue}{piBlueTint}{#1}{%
  \draw (0.5,0.5) circle (0.29); \draw (0.5,0.67) -- (0.5,0.5) -- (0.63,0.5);}}
\expandafter\newcommand\csname piaxIobservation\endcsname[1]{\piaxbadge{piIndigo}{piIndigoTint}{#1}{%
  \draw (0.16,0.5) .. controls (0.34,0.78) and (0.66,0.78) .. (0.84,0.5) .. controls (0.66,0.22) and (0.34,0.22) .. cycle; \fill (0.5,0.5) circle (0.1);}}
\expandafter\newcommand\csname piaxIcontrol\endcsname[1]{\piaxbadge{piCoral}{piCoralTint}{#1}{%
  \draw (0.5,0.5) circle (0.24); \fill (0.5,0.5) circle (0.07); \draw (0.74,0.5) -- (0.86,0.5); \draw (0.26,0.5) -- (0.14,0.5); \draw (0.5,0.74) -- (0.5,0.86); \draw (0.5,0.26) -- (0.5,0.14);}}
\expandafter\newcommand\csname piaxIdynamics\endcsname[1]{\piaxbadge{piRoseText}{piRoseTint}{#1}{%
  \draw[rounded corners=0.06em] (0.5,0.34) rectangle (0.82,0.66); \draw (0.22,0.62) -- (0.38,0.62); \draw (0.12,0.5) -- (0.38,0.5); \draw (0.22,0.38) -- (0.38,0.38);}}
\newcommand{\piaxicon}[2][]{\csname piaxI#2\endcsname{#1}}
\newcommand{\piax}[1]{\piaxicon{#1}\hspace{0.45em}}
\newcommand{\axpar}[2]{\par\vspace{0.5ex}\noindent\piax{#1}\textbf{#2}\hspace{0.6em}}
\newcommand{\pipar}[1]{\par\vspace{0.5ex}\noindent\textbf{#1}\hspace{0.6em}\ignorespaces}

\definecolor{cvprblue}{rgb}{0.21,0.49,0.74}
\usepackage[pagebackref,breaklinks,colorlinks,allcolors=cvprblue]{hyperref}
\usepackage{supplement-references}

\def\confName{CVPR}
\def\confYear{2027}

\definecolor{color1}{HTML}{1F77B4} 
\definecolor{color2}{HTML}{FF7F0E} 
\definecolor{color3}{HTML}{2CA02C} 
\definecolor{color4}{HTML}{D62728} 
\definecolor{color5}{HTML}{9467BD} 
\definecolor{color6}{HTML}{8C564B} 
\definecolor{color7}{HTML}{E377C2} 

\usepackage{kotex}

\newcommand{\MYPROJ}{RoboEscape}

\title{\MYPROJ{}: A Physical Escape-Room Benchmark\\for Diagnosing Dual-System VLAs}

\author{
Sungwoong Kim$^{1}$ \quad Donghoon Kang$^{1}$ \quad Jaemin Lee$^{1}$ \quad Sangjun Park$^{2}$ \quad Minhyeok Oh$^{1}$\\
Hoseok Lee$^{1}$ \quad Jongmin Park$^{1}$ \quad Taeheon Kim$^{3}$ \quad Youngjae Yu$^{1\dagger}$\\[4pt]
$^{1}$Seoul National University \qquad $^{2}$University of Massachusetts Amherst \qquad $^{3}$KAIST\\
{\tt\footnotesize \{sukim96, dhkang01, jmsmlove02, minhyuk5, hslee0324, jm.park, youngjaeyu\}@snu.ac.kr}\\
{\tt\footnotesize sangjunpark@umass.edu, eetaekim@kaist.ac.kr} \qquad {\footnotesize $^{\dagger}$Corresponding author}
}

\begin{document}
\twocolumn[{%
\renewcommand\twocolumn[1][]{#1}%
\maketitle
\begin{center}
  \centering
  \captionsetup{type=figure}
  \includegraphics[width=\textwidth]{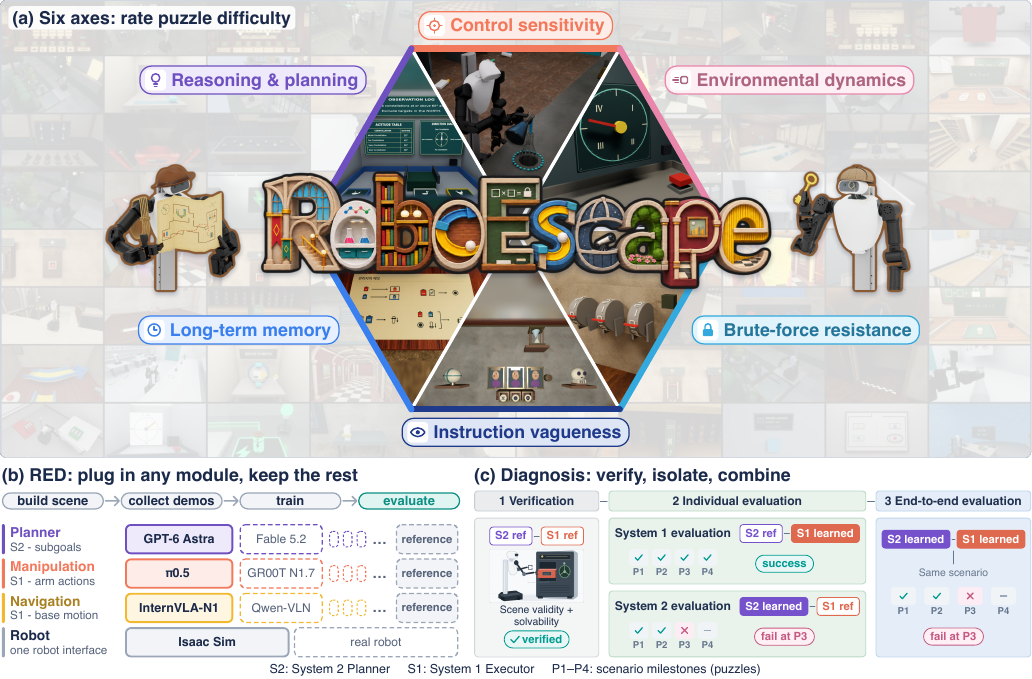}
  \captionof{figure}{\textbf{\MYPROJ{}} is a physical escape-room benchmark designed to evaluate high-level reasoning and planning together with low-level robot control, with a focus on diagnosing failures in robotic agents. (a) \MYPROJ{} characterizes task difficulty along six axes rated by humans independently of model performance. (b) We developed RoboEscape Dojo (RED), a modular platform that integrates models, platforms, and scenes to train \& evaluate each model, and suggests skills to generate scenes. (c) Failure is diagnosed in three steps: reference-based scene verification, individual System~1 and System~2 evaluation, and end-to-end evaluation of the integrated system.}
\label{fig:teaser}
\end{center}%
}]




\begin{abstract}
A dual-system robot can fail because its planner chose the wrong subgoal or because its policy could not execute the right one, and end-to-end success does not tell the two apart. We present \MYPROJ{}, a benchmark of chained escape-room puzzles in Isaac Sim in which a mobile manipulator must discover clues and prerequisites and then physically act on them. \MYPROJ{} diagnoses failures in two ways: it replaces the planner (System~2) or the executor (System~1) with a privileged reference at the subgoal handoff, and it reports success along six difficulty axes rated by humans rather than derived from model success. With execution supplied by the reference, the best of eight VLM planners escape one scenario, but none solves more than one of five puzzles in another; learned VLA executors succeed on 43\% to 73\% of puzzle trials. \MYPROJ{} Dojo (RED), the accompanying platform, drives the simulated and real FFW-SG2 through one LeRobot and ROS~2 interface.
\end{abstract}

\section{Introduction}
\label{sec:intro}
Consider a robot that must escape a three-room station (\cref{fig:puzzle-chain}). The exit opens only after a signal is transmitted from the third room; the door to that room needs a keypad code; and the code reuses the angles shown on a screen in the first room, which stays dark until the robot restores power. Recognizing the relevant objects is only one part of the problem: the robot must discover dependencies, choose an executable sequence, and determine whether each physical interaction succeeded. A failure at any step can prevent completion, even when the remaining decisions and motor skills are correct.

Existing evaluations tend to cover one side of this problem at a time. Manipulation benchmarks~\cite{liu2023libero,mees2022calvin,nasiriany2024robocasa,chen2026robodojo} mainly measure whether a policy can carry out an interaction, usually when the task or the order of its stages is given. Escape-room and puzzle evaluations in text or on a screen~\cite{qian2025escapebench,wang2025mmescape,lim2025visescape} measure whether an agent can find clues and order prerequisites, but a correct choice there takes effect without having to be physically executed. Benchmarks that isolate the planner either score it over symbolic actions~\cite{li2024eai} or place it above a fixed controller~\cite{han2025robocerebra}; the executor itself is not varied. Success on any of these separately does not show that an agent can both discover a plan and carry it out in the same scenario, and when it cannot, an end-to-end success rate does not say whether planning or execution was responsible.

\MYPROJ{} uses this setting to study the interaction between high-level reasoning and low-level 
control. The interaction matters in practice: VLABench reports that both pretrained VLAs and VLM-based workflows struggle on long-horizon reasoning tasks~\cite{zhang2024vlabench}. We focus on a dual-system organization in which System~2 proposes subgoals and System~1 executes physical actions~\cite{zhang2024hirt,bjorck2025gr00t,shi2025hirobot,pi2025pi05}. This separation is useful for evaluation because it exposes a boundary at which modules can be replaced while keeping the other module and task setup fixed. However, an unsuitable subgoal, an unreachable handoff state, and an inaccurate motor command may produce similar visible failures.

\MYPROJ{} therefore pairs end-to-end outcomes with two diagnostic views (\cref{fig:teaser}): module substitutions at the subgoal handoff, and per-axis results over six human-rated difficulty axes.

Our contributions are as follows:
\begin{itemize}
\item \textbf{Benchmark.} Physical escape-room scenarios whose puzzles are chained through physical and informational prerequisites that the agent must discover, so that reasoning and control are tested within the same scenario (\cref{sec:benchmark}).
\item \textbf{Difficulty axes.} Six axes of difficulty that are rated by humans rather than derived from model success, with an axis-balanced allocation of puzzles and scenarios that lets results be reported per axis (\cref{sec:difficulty-axes}).
\item \textbf{\MYPROJ{} Dojo (RED).} A modular platform connecting task construction, demonstration collection, policy training, and controlled evaluation (\cref{sec:red}), with graph-first scene generation that instantiates one puzzle graph as many verified scenarios (\cref{sec:scene-generation}). We will release task assets, evaluation configurations, demonstrations, and baseline interfaces to support reproducible comparisons.
\item \textbf{Diagnostic protocol.} Controlled substitutions of the planning and execution modules at the subgoal handoff, paired with interaction traces, to investigate where a scenario breaks down beyond aggregate success (\cref{sec:bottlenecks}).
\end{itemize}

\begin{table}[t]
\pitable
\setlength{\tabcolsep}{5pt}
\caption{Comparison with the closest benchmarks. \emph{Control}: actions are robot control, not text or high-level commands. \emph{Discovery}: prerequisites must be found during execution. \emph{S1}, \emph{S2}: System~1 (the executor) or System~2 (the planner) is varied in isolation.}
\label{tab:benchmark-comparison}
\begin{tabular}{lcccc}
\toprule
Benchmark & Control & Discovery & \pidot{piCoral}S1 & \pidot{piIndigo}S2 \\
\midrule
LIBERO~\cite{liu2023libero} & \piyes & \pino & \pino & \pino \\
CALVIN~\cite{mees2022calvin} & \piyes & \pino & \pino & \pino \\
RoboCasa~\cite{nasiriany2024robocasa} & \piyes & \pino & \pino & \pino \\
BEHAVIOR-1K~\cite{li2023behavior1k} & \piyes & \pino & \pino & \pino \\
RoboDojo~\cite{chen2026robodojo} & \piyes & \pino & \pino & \pino \\
RoboCerebra~\cite{han2025robocerebra} & \piyes & \pino & \pino & \piyes \\
EmbodiedBench~\cite{yang2025embodiedbench} & \piyes & \pino & \pino & \piyes \\
\pisep
EscapeBench~\cite{qian2025escapebench} & \pino & \piyes & \pino & \pino \\
MM-Escape~\cite{wang2025mmescape} & \pino & \piyes & \pino & \pino \\
VisEscape~\cite{lim2025visescape} & \pino & \piyes & \pino & \pino \\
\pisep
EAI~\cite{li2024eai} & \pino & \pino & \pino & \piyes \\
RoboBench~\cite{luo2026robobench} & \pino & \pino & \pino & 
\piyes \\
LoTa-Bench~\cite{choi2024lota} & \pino & \pino & \pino & 
\piyes \\
\pisep
\piours \MYPROJ{} & \piyes & \piyes & \piyes & \piyes \\
\bottomrule
\end{tabular}
\end{table}

\section{Related Work}
\label{sec:related-work}

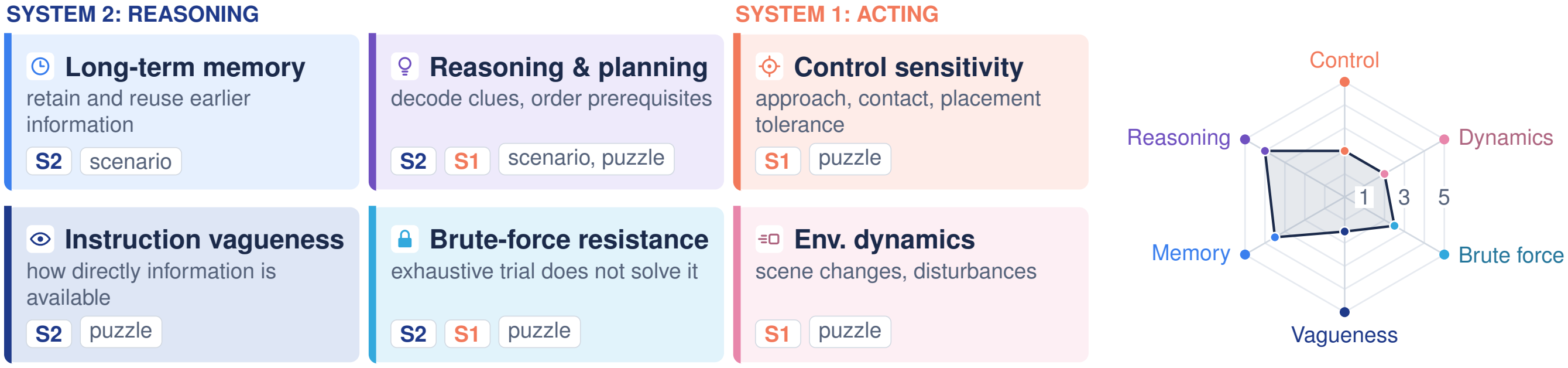
\begin{figure*}[t]
\centering
\begin{tikzpicture}[pifig]
\newcommand{\axcard}[7]{
  \node[#3, draw=none, minimum width=4.0cm, minimum height=1.75cm, anchor=north west, inner sep=0pt] (c) at (#1,#2) {};
  \fill[#4] (c.north west) [rounded corners=3pt] -- (c.south west) [sharp corners] -- ([xshift=2.4pt]c.south west) -- ([xshift=2.4pt]c.north west) -- cycle;
  \node[anchor=north west, font=\pifT, inner sep=0pt] at ([xshift=7pt,yshift=-6pt]c.north west) {\piaxicon[white]{#7}\hspace{0.4em}#5};
  \node[anchor=north west, inner sep=0pt, text=piSub, text width=3.65cm, align=flush left] at ([xshift=7pt,yshift=-18pt]c.north west) {\hyphenpenalty=10000 #6};
  \coordinate (ch) at ([xshift=4.5pt,yshift=5pt]c.south west);
}
\newcommand{\chip}[2]{\node[pi chip, text=#1, anchor=south west] (ch) at ([xshift=2.5pt]ch) {#2}; \coordinate (ch) at (ch.south east);}
\node[pi tag, anchor=south west, text=piIndigo, inner sep=0pt] at (0.02,0.12) {SYSTEM 2: REASONING};
\node[pi tag, anchor=south west, text=piCoral, inner sep=0pt] at (8.26,0.12) {SYSTEM 1: ACTING};
\axcard{0}{0}{pi blue}{piBlue}{Long-term memory}{retain and reuse earlier information}{horizon}
\chip{piIndigo}{\bfseries S2}\chip{piSub}{scenario}
\axcard{4.12}{0}{pi s2}{piViolet}{Reasoning \& planning}{decode clues, order prerequisites}{reasoning}
\chip{piIndigo}{\bfseries S2}\chip{piCoral}{\bfseries S1}\chip{piSub}{scenario, puzzle}
\axcard{0}{-1.95}{pi indigo}{piIndigo}{Instruction vagueness}{how directly information is available}{observation}
\chip{piIndigo}{\bfseries S2}\chip{piSub}{puzzle}
\axcard{4.12}{-1.95}{pi sky}{piSky}{Brute-force resistance}{exhaustive trial does not solve it}{brute}
\chip{piIndigo}{\bfseries S2}\chip{piCoral}{\bfseries S1}\chip{piSub}{puzzle}
\axcard{8.24}{0}{pi s1}{piCoral}{Control sensitivity}{approach, contact, placement tolerance}{control}
\chip{piCoral}{\bfseries S1}\chip{piSub}{puzzle}
\axcard{8.24}{-1.95}{pi rose}{piRose}{Env.\ dynamics}{scene changes, disturbances}{dynamics}
\chip{piCoral}{\bfseries S1}\chip{piSub}{puzzle}
\begin{scope}[shift={(15.15,-1.85)}]
  \foreach \r in {0.26,0.52,0.78,1.04,1.3}{
    \draw[piGrid, line width=0.5pt] (90:\r) \foreach \a in {30,-30,-90,-150,150}{ -- (\a:\r)} -- cycle;}
  \foreach \a/\c in {90/piCoral,30/piRose,-30/piSky,-90/piIndigo,-150/piBlue,150/piViolet}{ \draw[piHair, line width=0.5pt] (0,0) -- (\a:1.3); \fill[\c] (\a:1.3) circle (1.6pt); }
  \filldraw[fill=piSlate, fill opacity=0.25, draw=piInk, line width=0.8pt, line join=round]
    (90:0.52) -- (30:0.52) -- (-30:0.65) -- (-90:0.39) -- (-150:0.91) -- (150:1.04) -- cycle;
  \foreach \a/\r/\c in {90/0.52/piCoral,30/0.52/piRose,-30/0.65/piSky,-90/0.39/piIndigo,-150/0.91/piBlue,150/1.04/piViolet}{
    \fill[\c, draw=white, line width=0.5pt] (\a:\r) circle (1.5pt); }
  \foreach \r/\l in {0.225/1,0.675/3,1.126/5}{ \node[font=\pifS, text=piSub, inner sep=1pt, fill=white] at (0:\r) {\l}; }
  \node[anchor=south, text=piCoral, yshift=1pt] at (90:1.3) {Control};
  \node[anchor=west, text=piRoseText, xshift=1pt] at (30:1.3) {Dynamics};
  \node[anchor=west, text=piSkyText, xshift=1pt] at (-30:1.3) {Brute force};
  \node[anchor=north, text=piIndigo, yshift=-1pt] at (-90:1.3) {Vagueness};
  \node[anchor=east, text=piBlue, xshift=-1pt] at (-150:1.3) {Memory};
  \node[anchor=east, text=piViolet, xshift=-1pt] at (150:1.3) {Reasoning};
\end{scope}
\end{tikzpicture}
\caption{\textbf{Six difficulty axes of \MYPROJ{}}. The axes are grouped by their primary association with System~2 (reasoning and planning; \textcolor{piIndigo}{cool colors}) and System~1 (execution; \textcolor{piCoral}{warm colors}). Each axis indicates the associated system(s) and its evaluation unit (puzzle or scenario). Right: human-rated difficulties of our representative scenario  (Observatory Scenario) across the six axes, on a five-level scale.}
\label{fig:task-axes}
\end{figure*}

\pipar{Manipulation benchmarks.}
Simulation benchmarks such as LIBERO~\cite{liu2023libero}, CALVIN~\cite{mees2022calvin}, and RoboCasa~\cite{nasiriany2024robocasa} made the evaluation of manipulation policies reproducible; RoboTwin~2.0~\cite{chen2026robotwin} and RoboDojo~\cite{chen2026robodojo} extend it to bimanual tasks, real robots, and capability dimensions such as memory, and VLABench~\cite{zhang2024vlabench} and RoboCerebra~\cite{han2025robocerebra} add long-horizon reasoning. Household benchmarks such as ALFRED~\cite{shridhar2020alfred} and BEHAVIOR-1K~\cite{li2023behavior1k} pose long, multi-step activities, with discrete actions in the former and physically simulated control in the latter. In all of them the task is specified in advance, typically by an instruction. In \MYPROJ{}, the robot is given the goal of escaping,
but must discover the clues and prerequisites needed to achieve it on its own and physically perform the required actions.


\pipar{Escape-room evaluation.}
Escape rooms test exploration and prerequisite reasoning without step-by-step guidance, in text games~\cite{qian2025escapebench}, 3D rooms~\cite{wang2025mmescape}, and virtual rooms where the only instruction is to escape~\cite{lim2025visescape}. In all three the agent acts through text or high-level commands, so a chosen action simply takes effect. \MYPROJ{} keeps their clue and dependency structure but requires every interaction to be physically executed by the robot, so a correct plan can still fail at execution.

\pipar{Scene generation for embodied evaluation.}
Procedural generation scales the number of environments~\cite{deitke2022procthor}, and language-guided and agentic generators now produce simulation-ready rooms from a text description~\cite{yang2024holodeck,wang2023robogen,pfaff2026scenesmith,xia2026sage}. A parallel line starts from the real world, conditioning generated scenes on a phone scan~\cite{deitke2023phone2proc} or on a single image of a real scene~\cite{dai2024automated}. These systems decide what a room contains and how it looks. \MYPROJ{} adds the structure an escape room needs on top: a puzzle graph that fixes the prerequisites and completion checks before the room is generated, and verification that the generated room is solvable and is not solved by trial alone (\cref{sec:scene-generation}).

\pipar{Dual-system policies and their diagnosis.}
VLA models map images and language to robot actions~\cite{kim2024openvla,black2025pi0}, and recent systems separate high-level reasoning from low-level action generation~\cite{zhang2024hirt,bjorck2025gr00t,shi2025hirobot,pi2025pi05}. Evaluations that look inside such agents cover one side: Embodied Agent Interface~\cite{li2024eai} scores LLM decision-making modules over symbolic actions, and RoboCerebra~\cite{han2025robocerebra} varies only the planner above a fixed controller. EmbodiedBench~\cite{yang2025embodiedbench} also reports results by capability, through six curated task subsets, but for a single MLLM agent rather than for separately substituted modules. \MYPROJ{} substitutes both planner and executor in the same physical puzzles and reports results along six human-rated difficulty axes (\cref{tab:benchmark-comparison}).

\section{The \MYPROJ{} Benchmark}
\label{sec:benchmark}

\begin{figure*}[t]
\centering
\includegraphics[width=\textwidth]{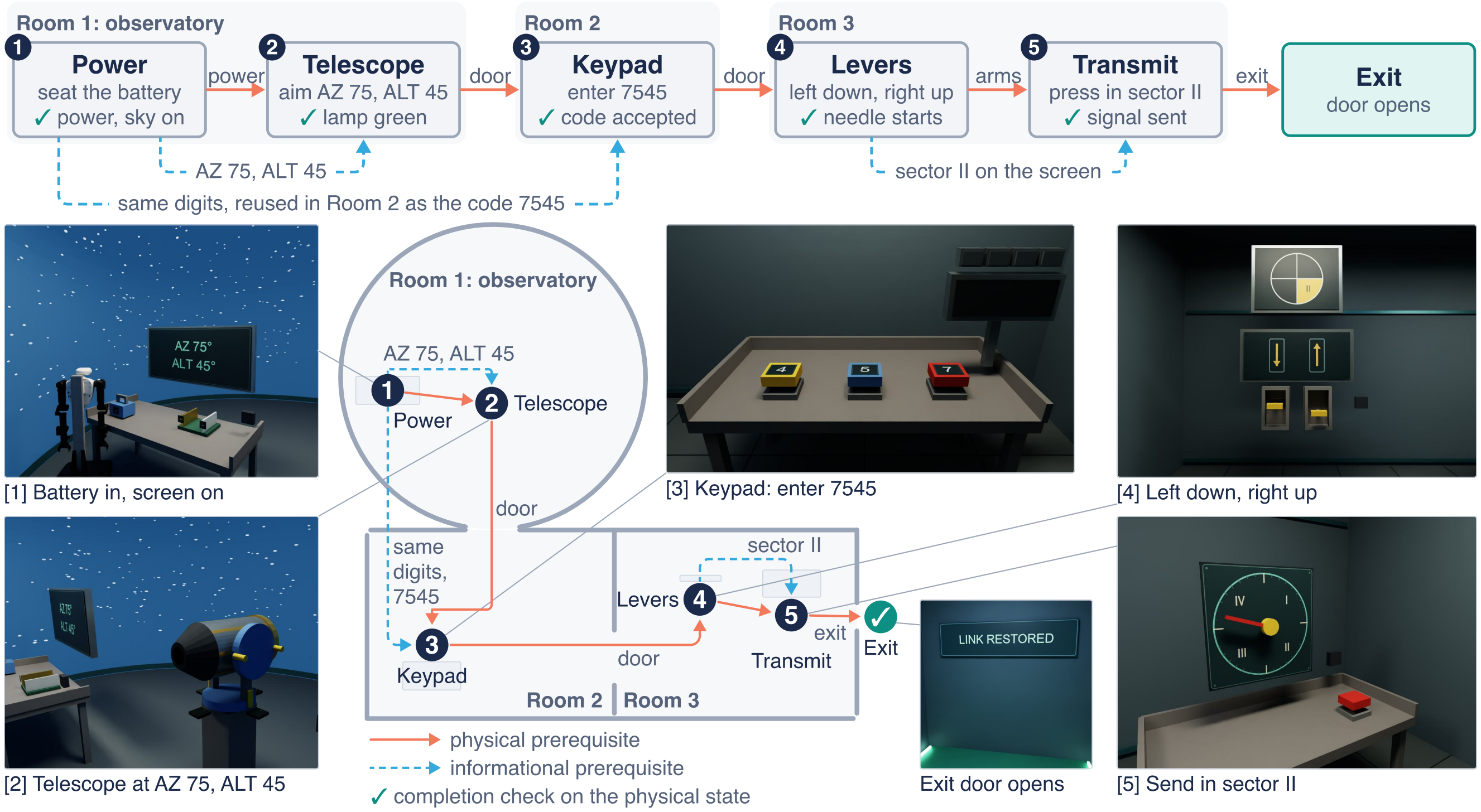} 
\caption{\textbf{Example three-room escape scenario in \MYPROJ{}.} The scenario consists of five interconnected puzzles requiring both physical interactions and information obtained from earlier puzzles to reach the exit. (Top): The puzzle sequence, showing the required actions and environment-verified completion conditions (\ding{51}). (Bottom): The corresponding floor plan and rendered views of each puzzle. Solid \textcolor{piCoral}{coral} arrows indicate physical prerequisites that must be satisfied through robot actions, while dashed \textcolor{piSkyText}{light blue} arrows indicate informational dependencies requiring clues from earlier puzzles.}
\label{fig:puzzle-chain}
\end{figure*}

\MYPROJ{} is designed around scenarios in which an embodied agent must satisfy a sequence of physical and informational prerequisites to reach an escape condition. A \emph{scenario} is a complete escape task placed in a simulated scene: one or more chained \emph{puzzles}, an initial state, and an escape condition; a puzzle is the smallest unit with its own verifiable completion check (\cref{sec:intro}). We call this unit a scenario rather than an episode, which in policy learning usually denotes a single rollout; one attempt at a scenario is a \emph{trial}. We characterize puzzles and scenarios along six difficulty axes (\cref{sec:difficulty-axes}), and measure them with human evaluation (\cref{sec:human-eval}). Throughout, \emph{physical} means that an interaction is executed by a robot embodiment under physics rather than selected as a symbolic action; the benchmark is implemented in Isaac Sim and real world, combining both environments by integrated interfaces.

\subsection{Six Axes of Difficulty}
\label{sec:difficulty-axes}
Escape-room tasks are difficult for different reasons, and a single success rate conflates them. We therefore describe difficulty along six axes, summarized in \cref{fig:task-axes}. Each axis names the capability it stresses, the system that primarily bears it, and the unit at which it is measured. Four axes primarily stress the System~2 planner; control sensitivity stresses System~1, and environmental dynamics stresses both.

\axpar{horizon}{Long-term memory.} How long information must be retained and reused, such as a clue observed early that is needed several puzzles later. This axis is defined only at the scenario level.

\axpar{observation}{Instruction vagueness.} How directly the required information is available: explicit text instructions, pictorial clues, or information occluded or must be discovered.

\axpar{reasoning}{Reasoning and planning demand.} The inference and dependency structure needed to select useful subgoals, such as decoding clues and ordering prerequisites.

\axpar{brute}{Brute-force resistance.} The degree to which exhaustive trial of interactions fails to solve the puzzle within the budget, so that success requires understanding rather than enumeration.

\axpar{control}{Control sensitivity.} How precisely an interaction must be executed, including approach configuration, contact geometry, and tolerance to placement error.

\axpar{dynamics}{Environmental dynamics.} How much the scene changes during execution independently of the agent's intent, such as moving or articulated elements, objects that shift or fall after contact, and external disturbances, so that the executor must react to the change and the planner must re-observe and replan.

Embodiment requirements such as mobile manipulation and bimanual coordination are recorded as task attributes rather than difficulty axes, which keeps executor difficulty that comes from the embodiment separate from difficulty that comes from the puzzle.


\subsection{Measuring Axis Profiles}

\label{sec:human-eval}

Axis scores are not derived from model success rates, which would make the benchmark's difficulty depend on the models it is meant to evaluate. Scene properties do not suffice either, since axes such as instruction vagueness have no single physical measure. We therefore rate every axis directly on a 1--5 Likert scale, with the definitions of \cref{sec:difficulty-axes} as the rating instructions, and collect the ratings from humans and from agents. The two sources are reported separately (\cref{tab:human-eval}).

\pipar{Human evaluation.} Human ratings come from two groups. \emph{Operators} have solved the scenarios by teleoperation and judge each axis from physical experience. Five operators rated the difficulty of 14 scenarios so far. Each scenario was rated by two to five operators, yielding 50 ratings per difficulty axis across all scenarios. \emph{Survey raters} (20) have not played the tasks; they watch a video clip of each puzzle, and of each full scenario for the long-term memory axis, and rate every applicable axis. Long-term memory is therefore rated per scenario and the other axes per puzzle; the operator ratings collected so far are per scenario.

\pipar{Agent evaluation.} Vision-language model agents (GPT-6: Luna, Astra, GPT-6.1: Sol, Terra~\cite{openai2026gpt6astra}) take the same survey as the survey raters, with the same clips, axis definitions, and Likert items. Their mean ratings are reported next to the human ones in \cref{tab:human-eval}. Agent ratings are not used to place puzzles on axes, so that the axis levels do not depend on the class of models the benchmark evaluates; instead they show how well current models perceive the difficulty they are later tested on. Detailed descriptions of the judging agents are provided in the supplementary material.

\begin{table}[t]
\pitable
\setlength{\tabcolsep}{2pt}
\caption{Axis ratings (1--5, mean $\pm$ standard deviation) from operators, survey raters, and agents. Operator ratings are per scenario, pooled over 5 operators and 14 scenarios (50 ratings per axis).}
\label{tab:human-eval}
\label{tab:axis-allocation}
\label{tab:task-inventory}
\resizebox{0.9\linewidth}{!}{
\begin{tabular}{lccc}
\toprule
 & \multicolumn{2}{c}{Human} & \\
\cmidrule(lr){2-3}
Axis & Operator & Survey & Agent \\
\midrule
\piax{horizon}Long-term memory & 2.50{\tiny$\pm$1.28} & 2.79{\tiny$\pm$0.77} & 3.36{\tiny$\pm$0.66} \\
\piax{observation}Instruction vagueness & 1.94{\tiny$\pm$1.17} & 2.46{\tiny$\pm$0.71} & 1.79{\tiny$\pm$0.44} \\
\pisep
\piax{reasoning}Reasoning \& planning & 3.20{\tiny$\pm$1.03} & 2.49{\tiny$\pm$0.59} & 2.83{\tiny$\pm$0.65} \\
\piax{brute}Brute-force resistance & 2.30{\tiny$\pm$1.18} & 1.95{\tiny$\pm$0.76} & 2.09{\tiny$\pm$0.53} \\
\pisep
\piax{control}Control sensitivity & 3.08{\tiny$\pm$1.26} & 2.38{\tiny$\pm$0.50} & 3.24{\tiny$\pm$0.44} \\
\piax{dynamics}Environmental dynamics & 2.30{\tiny$\pm$1.23} & 1.63{\tiny$\pm$0.38} & 1.34{\tiny$\pm$0.49} \\
\bottomrule
\end{tabular}}
\end{table}

\subsection{Evaluation Protocol and Metrics}
\label{sec:evaluation-protocol}
The primary metric is success: the fraction of evaluated puzzles (or scenarios) that satisfy the verified completion condition within a fixed budget of time and actions shared by all experimental conditions. We report axis specific success rates over the puzzles or scenarios allocated to each axis, alongside full-scenario success. Intermediate prerequisite completion, attempted and completed subgoals, elapsed time, and recovery attempts are reported as complementary metrics. Progress is measured as the fraction of task defined subgoals completed, with each subgoal counted at most once to prevent repeated actions from inflating the score.

Comparisons use a shared set of task instances, initial conditions, and budget rules, using repeated trials to account for variability in action execution and task outcomes. We report the number of evaluated scenarios, the number of trials per scenario, and uncertainty alongside aggregate outcomes. For module interventions, we preserve the conditions that can be held fixed and log any resulting changes in the state distribution.

\begin{figure*}[t]
\centering
\includegraphics[width=\textwidth]{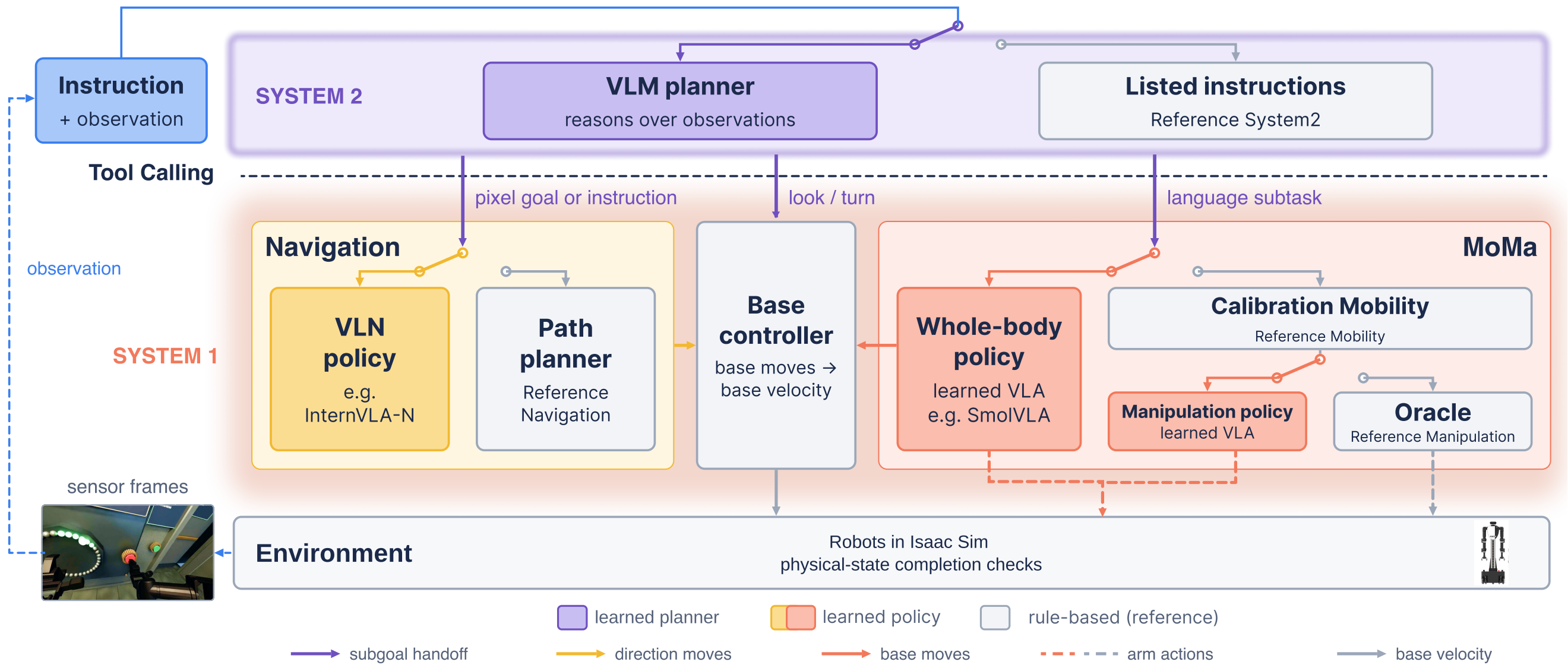}
\caption{\textbf{Dual-system organization}. Given the task instruction and observation, System~2 consists of a learned VLM planner or a reference planner that provides subgoals to System~1 as a structured tool call. System~1 executes these subgoals through modules such as navigation, base control, and mobile manipulation (MoMa). Navigation supports a learned VLN policy or a reference path planner, while MoMa supports a learned whole-body policy or a manipulation policy with reference mobility for calibration to the predefined manipulation pose, alongside an oracle manipulation alternative. The modules interact with the robot in Isaac Sim, where task completion is verified from the physical environment state. This dual-system architecture allows learned and reference components to be independently allowing controlled interventions for evaluation and failure diagnosis. }
\label{fig:architecture}
\end{figure*}

\section{RED: The \MYPROJ{} Dojo}
\label{sec:dual-system}
\label{sec:red}

Deploying the puzzles of \cref{sec:benchmark} across scenes, agents, and platforms poses four technical requirements.

\pipar{(1) Separating reasoning from acting.}
RED splits every agent into System~2 for planning and System~1 for execution, each learned or rule-based (\cref{fig:architecture,sec:schema}).

\pipar{(2) Scaling across platforms and policies.}
RED builds on LeRobot and ROS~2~\cite{doi:10.1126/scirobotics.abm6074} to drive simulated and real robots and every policy through one interface (\cref{fig:forge,sec:interface}).

\pipar{(3) Recording, training, and evaluation.}
RED-Forge, the training component of RED, fixes the data schema and runs online and offline training and evaluation (\cref{sec:platform}).

\pipar{(4) Scenes beyond the built-in set.}
RED ships an agent skill that generates new scenes and admits them only after verification (\cref{sec:scene-generation}).

To address these requirements, we design \MYPROJ{} Dojo (RED), a scalable integrated platform which modularizes models, scenes, and platforms, generates scenes, and automates major processes.

\subsection{Modularized VLM\&VLA Schema}
\label{sec:schema}
To evaluate physical intelligence at the level of its parts, RED formulates every agent as a dual system. System~2 is a planner that observes the scene and proposes the next subgoal; System~1 is an execution policy that turns a subgoal into robot actions. \Cref{fig:architecture} shows the structure that covers the puzzles of \cref{sec:benchmark}. System~2 is a VLM planner that reasons over the instruction and RGB observations and issues one subgoal at a time. System~1 takes one of two forms: (a) modular, a VLA manipulation policy paired with a navigation stack, in which System~2 either sends a goal to a VLN policy or steers the base directly through a rule-based velocity controller; or (b) unified, a single whole-body mobile manipulation policy.

\pipar{System~2: VLM planner.}
Given the goal, the latest head-camera frame, and the history of earlier subgoals and their outcomes, System~2 returns the next subgoal as a structured tool call. The call is built on the OpenAI-compatible chat-completions API, so a planner is swapped by its endpoint, model name, and API key: we evaluate GPT-6 Astra~\cite{openai2026gpt6astra}, GPT-6.1 Sol~\cite{openai2026gpt61sol}, GPT-6.1 Terra~\cite{openai2026gpt61terra}, GPT-6 Luna~\cite{openai2026gpt6luna}, Claude Opus 5.5~\cite{anthropic2026opus55}, Claude Fable 5.2~\cite{anthropic2026fable52}, Claude Sonnet 5.5~\cite{anthropic2026sonnet55}, and Claude Haiku 5.5~\cite{anthropic2026haiku55}. The instruction to the agent is given once and kept at the head of the context, and each turn appends the issued subgoal and its outcome.

\pipar{Prompting and reasoning.}
The planner sees only the goal and its observations. The prompt describes the robot's tools (language-goal navigation, pixel-targeted manipulation, exact base motion, and termination) but not the puzzle's subtasks, their order, or its state, so progress must be inferred from what the planner sees. Each turn first deliberates with reasoning enabled and then transcribes the decision into a schema-constrained tool call; after each subgoal, the model compares the frames before and after it and records what visibly changed.

\pipar{System~1: LeRobot policies.}
Each System~1 policy, a LeRobot~\cite{cadene2026lerobot} manipulation VLA (e.g., SmolVLA~\cite{shukor2025smolvla}, GR00T~\cite{bjorck2025gr00t}, X-VLA~\cite{zheng2026xvla}) or a navigation policy (e.g., InternVLA~\cite{wei2026internvla}, Uni-NaVid~\cite{zhang2025uninavid}), runs as a separate process bound to the robot through ROS~2~\cite{doi:10.1126/scirobotics.abm6074} (\cref{sec:interface}). It therefore drives the simulated or real FFW-SG2 unchanged and can be replaced without touching System~2.

Each module, planning, navigation, and manipulation, also has a rule-based reference in Isaac Sim, derived from the scene's task specification: the planner publishes the ground-truth subtask, navigation teleports the robot to the subtask's station, and manipulation completes the subtask through an oracle. Any module that is not under test, or not yet prepared, is substituted by its reference, so each module can be evaluated on its own. Because the references use privileged state, we report them as reference conditions, not as learned performance.

\subsection{Integrated Interface}
\label{sec:interface}


For scalability, RED separates the framework that defines policies and robots from the layer that carries their messages (\cref{fig:forge}). RED adopts LeRobot~\cite{cadene2026lerobot} as that framework: execution policies and teleoperation devices talk to the robot through the LeRobot robot and teleoperator interfaces, so a new policy or device only has to implement that interface. Communication is set up on ROS~2~\cite{doi:10.1126/scirobotics.abm6074} topics. The robot publishes joint states, odometry, and head and wrist camera images, and it accepts joint commands and a velocity command for the mobile base. The real FFW-SG2 and its Isaac Sim~\cite{nvidia2026isaacsim62} counterpart publish and subscribe to the same topics, so a single LeRobot robot class (\texttt{ffw\_sg2}) drives either one and the same policy, teleoperation, and recording code serves both. System~2 stays outside this boundary and reaches the policies only through subgoals.

\subsection{RED-Forge: Recording \& Training Automation Framework}
\label{sec:platform}

\begin{figure}[t]
\centering
\includegraphics[width=0.9\linewidth]{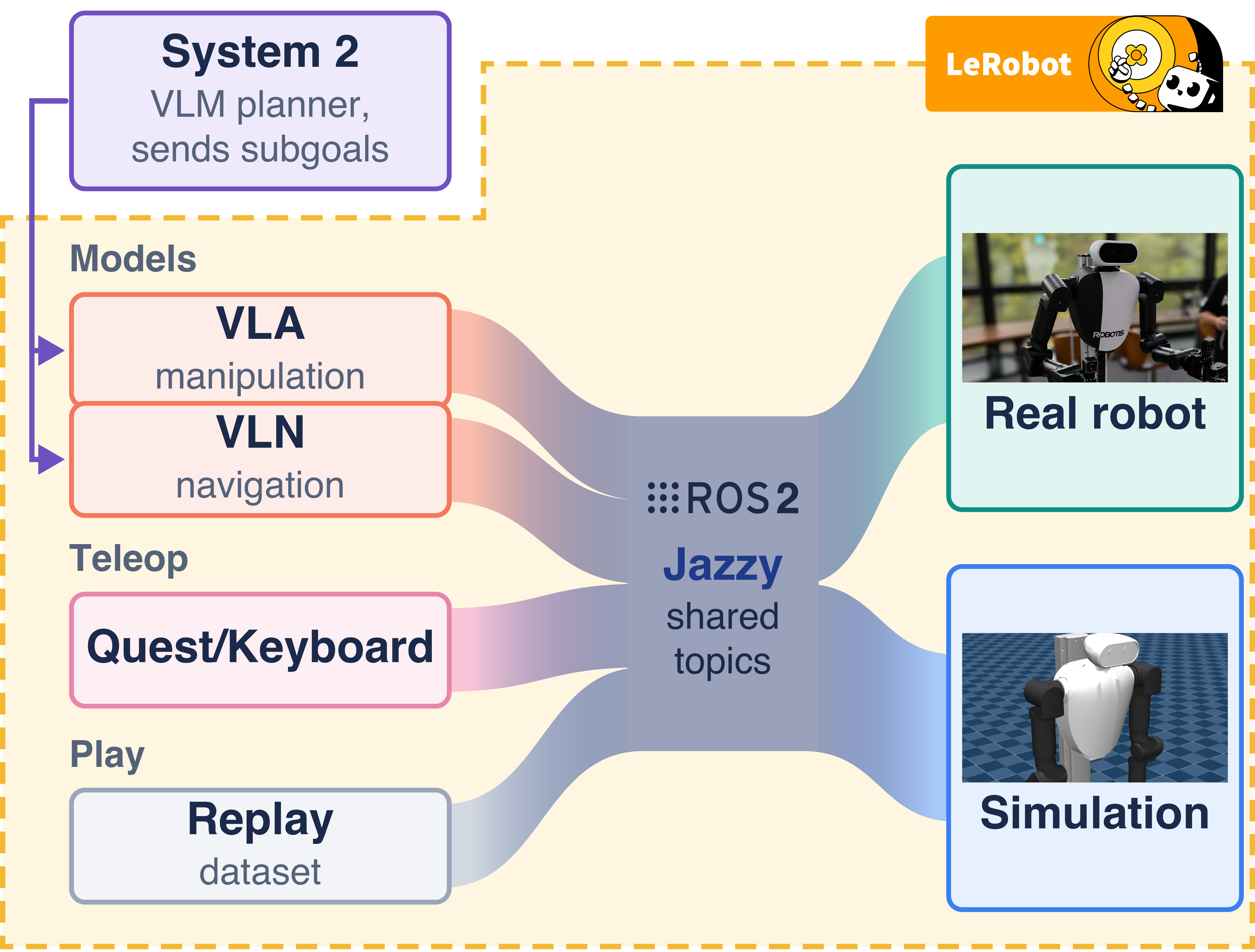}
\caption{\textbf{Integrated robot interface in RoboEscape Dojo(RED)}. Policies, teleoperation, and replay share ROS~2~\cite{doi:10.1126/scirobotics.abm6074} topics that drive the real FFW-SG2 or its Isaac Sim~\cite{nvidia2026isaacsim62} twin through one LeRobot~\cite{cadene2026lerobot} robot class; System~2 stays outside the LeRobot boundary (dashed). Simulation inset: ROBOTIS FFW-SG2 MuJoCo~\cite{todorov2012mujoco} model.}
\label{fig:forge}
\end{figure}

RED-Forge is the component of RED that manages recording and training. It records demonstrations as LeRobot~\cite{cadene2026lerobot} datasets and supports both offline and online training and evaluation in real time: a policy can be trained on recorded data or while it interacts with the simulator, and each checkpoint can be evaluated as soon as it is produced. Because every stage is built on the integrated interface of \cref{sec:interface}, a new robot, policy, or simulator instance plugs in without changing the rest of the pipeline, which lets RED-Forge scale across tasks and parallel instances (\cref{fig:forge}).
\subsection{Scalable Scene Generation}
\label{sec:scene-generation}
To scale beyond hand-built scenes, RED automates scene generation with agents. It packages the puzzle primitives, the scene contract (\cref{sec:platform}), the difficulty axes (\cref{sec:difficulty-axes}), and the platform robot assets into an agent \emph{skill}. Given a target axis profile and a target platform, the agent writes a puzzle graph whose primitives and prerequisites realize that profile, places every interaction within the platform's workspace, and outputs a runnable scene. We use two strategies:

\begin{itemize}
\item \textbf{Vanilla agent with skill.} GPT-6 Astra~\cite{openai2026gpt6astra} at XHigh reasoning effort authors the whole scene directly from the skill, which gives fine control over placement.
\item \textbf{SceneSmith.} SceneSmith~\cite{pfaff2026scenesmith} generates the room and its furniture, and the skill-guided agent inserts the puzzle objects and clues, which provides visual diversity.
\end{itemize}
A generated scene enters the benchmark only if it passes the scene contract, is solved by teleoperation, and is not solved by random interaction within the budget. Detailed descriptions of the scenarios and puzzles are provided in the supplementary material.
\section{Experiments}
\label{sec:experiments}


\subsection{Experimental Setup}
\label{sec:experimental-setup}

All simulation experiments use the AI Worker (FFW-SG2) mobile manipulator in NVIDIA Isaac Sim 6.2.0~\cite{nvidia2026isaacsim62}, with LeRobot~\cite{cadene2026lerobot} and ROS 2 Jazzy~\cite{biggs2024ros2jazzy} providing a unified interface for data collection, training, and inference. We collect 30 teleoperated demonstrations from the \textit{Observatory} scenario for VLA model fine tuning. The trained policy is evaluated in simulation using the same observation and action interfaces. System 1 and System 2 inference runs asynchronously with the simulation loop, allowing physics simulation to advance continuously without blocking on model inference. Across all comparisons, we keep the robot embodiment, task instances, initial conditions, and evaluation budget fixed.  

\begin{figure}[t]
    \centering
    \includegraphics[width=\linewidth]{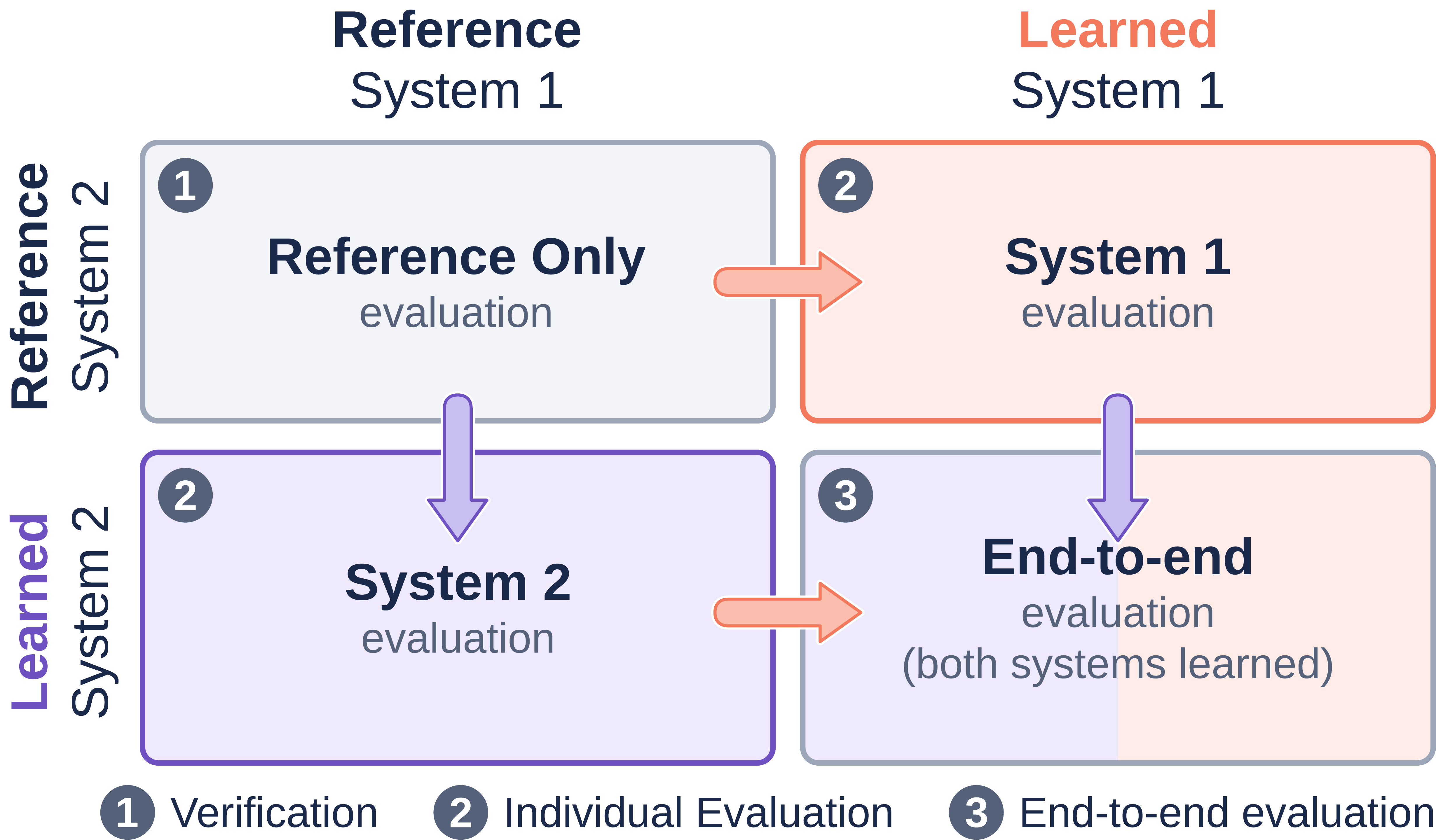} 
\caption{\textbf{Diagnostic protocol.} (1) Both reference modules verify that the scene is valid and solvable; (2) the learned executor (System~1) and planner (System~2) are each evaluated with the other kept as reference; (3) both learned modules are evaluated together.}
\label{fig:diagnostic}
\end{figure}

We report the two single-module conditions of \cref{fig:diagnostic}. \Cref{tab:s1-wrist-camera} evaluates learned executors on the \textit{Satellite} scenario with planning supplied by the reference, and \cref{tab:s2-vlm} evaluates VLM planners on two scenarios with execution supplied by the reference.

\begin{table}[t]
\pitable
\setlength{\tabcolsep}{3pt}
\caption{Per-puzzle success of VLA executors (System~1) \mbox{X-VLA}~\cite{zheng2026xvla} and SmolVLA~\cite{shukor2025smolvla} are evaluated on the \textit{Satellite} scenario using head and wrist camera observations. 30k/50k: training steps. \textbf{Bold}: best per column. Each entry reports successful trials out of five. The 30k and 50k labels denote training steps, and bold indicates the best result in each column. Puzzles are described in the supplementary material.}
\label{tab:s1-wrist-camera}
\resizebox{0.9\linewidth}{!}{
\begin{tabular}{lccccccc}
\toprule
 & \pispan{6}{Puzzle} & \\
\cmidrule(lr){2-7}
Checkpoint & P1 & P2-1 & P2-2 & P3 & P4 & P5 & Total \\
\midrule
X-VLA 30k   & 2/5 & 0/5 & 3/5 & 2/5 & \pibest{3/5} & \pibest{3/5} & 13/30 \\
X-VLA 50k   & 2/5 & 1/5 & \pibest{5/5} & 2/5 & \pibest{3/5} & 2/5 & 15/30 \\
SmolVLA 30k & 2/5 & 3/5 & 3/5 & \pibest{5/5} & 1/5 & \pibest{3/5} & 17/30 \\
SmolVLA 50k & 2/5 & \pibest{4/5} & \pibest{5/5} & \pibest{5/5} & \pibest{3/5} & \pibest{3/5} & \pibest{22/30} \\
\bottomrule
\end{tabular}}
\end{table}

\begin{table}[t]
\pitable
\setlength{\tabcolsep}{4pt}
\caption{Puzzles solved by VLM planners (System~2) with the reference executor (System~1), one trial per cell. \textit{Button World} (four puzzles) stresses long-term memory and \textit{Wizard's Study} (five puzzles) instruction vagueness. Solved: puzzles completed. Escaped: the robot left the room. Bold: best per column.}
\label{tab:s2-vlm}
\begin{tabular}{lccccc}
\toprule
 & \pispan{2}{Button World} & \pispan{2}{Wizard's Study} & \\
\cmidrule(lr){2-3}\cmidrule(lr){4-5}
Planner & Solved & Escaped & Solved & Escaped & Total \\
\midrule
\pigroup{6}{Codex}
Astra 6 & \pibest{4/4} & \piyes & 1/5 & \pino & \pibest{5/9} \\
Sol 6.1 & \pibest{4/4} & \piyes & 1/5 & \pino & \pibest{5/9} \\
Terra 6.1 & 3/4 & \pino & 1/5 & \pino & 4/9 \\
Luna 6 & 0/4 & \pino & 0/5 & \pino & 0/9 \\
\pisep
\pigroup{6}{Claude Code}
Opus 5.5 & 3/4 & \pino & 1/5 & \pino & 4/9 \\
Fable 5.2 & 3/4 & \pino & 1/5 & \pino & 4/9 \\
Sonnet 5.5 & 1/4 & \pino & 0/5 & \pino & 1/9 \\
Haiku 5.5 & 0/4 & \pino & 0/5 & \pino & 0/9 \\
\bottomrule
\end{tabular}
\end{table}

\subsection{Planning versus Execution}
\label{sec:bottlenecks}
The central diagnostic comparison replaces planning and execution separately and jointly. The reference planner supplies valid subgoals for the state actually reached, and the reference executor attempts the given subgoal within a documented range of capability. Comparing each condition against the learned-agent baseline indicates which substitution changes completion under the tested protocol. The reference--reference condition gives the ceiling of the protocol, and each substitution is read against it rather than against perfect success. 

With planning supplied by the reference, the learned executors complete 13 to 22 of 30 puzzle trials on \textit{Satellite} (\cref{tab:s1-wrist-camera}). With execution supplied by the reference, the strongest planners escape \textit{Button World}, but no planner solves more than one of the five puzzles in \textit{Wizard's Study} (\cref{tab:s2-vlm}). There the agent stops at planning even though execution is given, which an end-to-end success rate would not show. The planner results use one trial per scenario and are indicative only.

Because a substitution changes the states encountered afterwards, these differences are not a causal decomposition (\cref{sec:limitations}). We therefore pair aggregate outcomes with traces of selected subgoals, attempted interactions, and verified state transitions, and leave cases with ambiguous attribution unassigned.


\pipar{Real deployment.} RED also runs on the real FFW-SG2 through the same interface (\cref{fig:real2sim}); the real-deployment experiment is reported in the supplementary material.

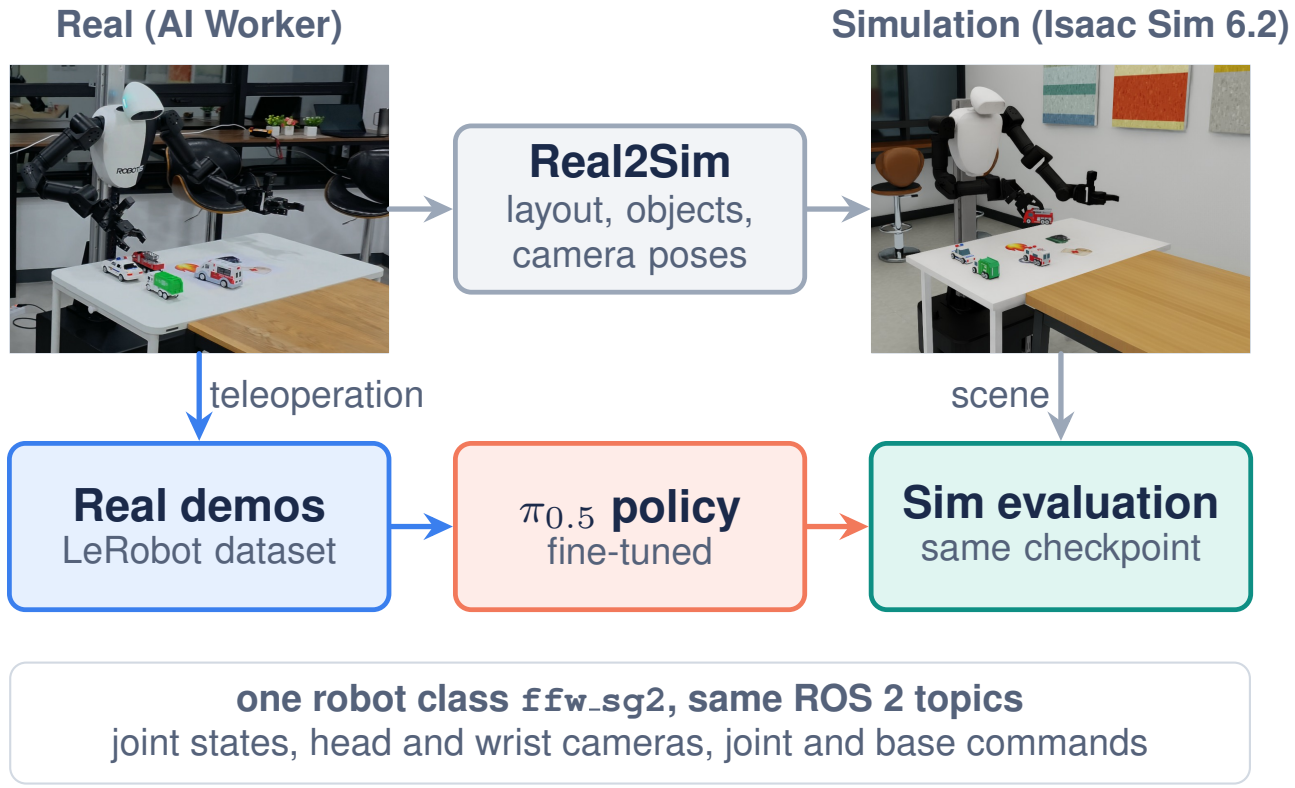
\begin{figure}[t]
\centering
\begin{tikzpicture}[pifig]
\node[pi tag] at (1.25,0.05) {Real (AI Worker)};
\node[pi tag] at (6.95,0.05) {Simulation (Isaac Sim~6.2)};
\node[inner sep=0pt, draw=piHair, line width=0.4pt] (rimg) at (1.25,-1.15) {\includegraphics[width=2.5cm,height=1.9cm]{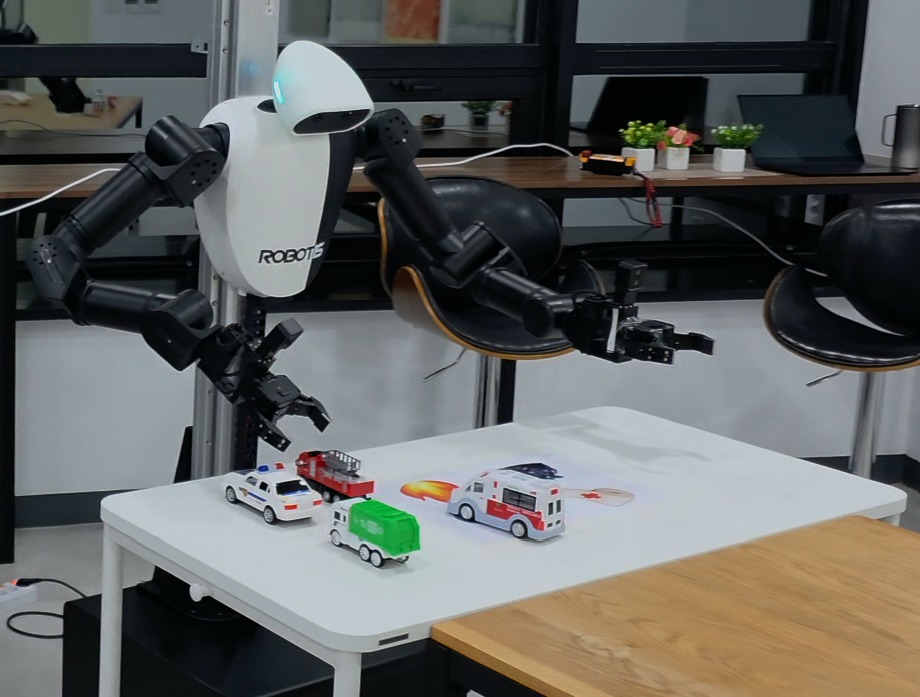}};
\node[inner sep=0pt, draw=piHair, line width=0.4pt] (simg) at (6.95,-1.15) {\includegraphics[width=2.5cm,height=1.9cm]{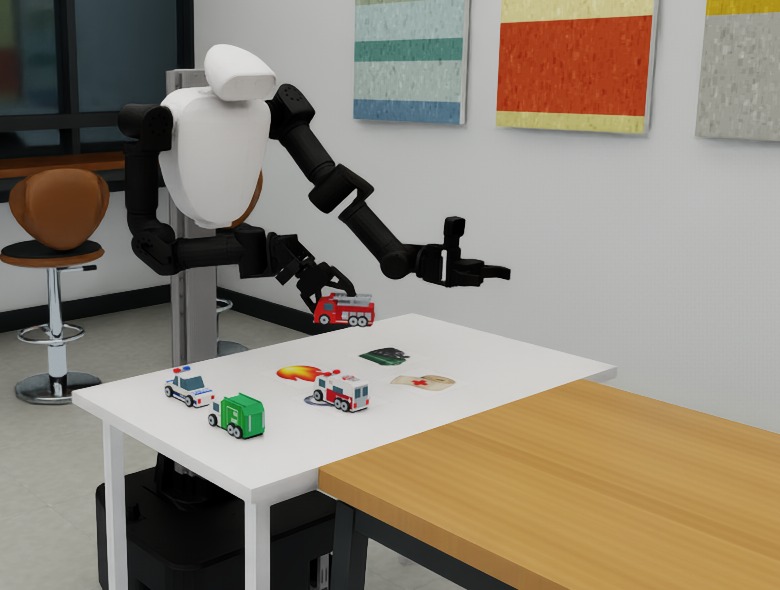}};
\node[pi neutral, minimum width=2.3cm, text width=2.1cm] (r2s) at (4.1,-1.15) {{\pifT Real2Sim}\\{\pifS\color{piSub} layout, objects,}\\{\pifS\color{piSub} camera poses}};
\draw[pi flow, draw=piSlate] (rimg) -- (r2s);
\draw[pi flow, draw=piSlate] (r2s) -- (simg);
\node[pi blue, minimum width=2.5cm, text width=2.3cm] (demo) at (1.25,-3.25) {\pinode{Real demos}{LeRobot dataset}};
\node[pi s1, minimum width=2.3cm, text width=2.1cm] (pol) at (4.1,-3.25) {\pinode{$\pi_{0.5}$ policy}{fine-tuned}};
\node[pi teal, minimum width=2.5cm, text width=2.3cm] (eval) at (6.95,-3.25) {\pinode{Sim evaluation}{same checkpoint}};
\draw[pi flow, draw=piBlue] (rimg) -- node[pi label, right, align=left] {teleoperation} (demo);
\draw[pi flow, draw=piSlate] (simg) -- node[pi label, left, align=right] {scene} (eval);
\draw[pi flow, draw=piBlue] (demo) -- (pol);
\draw[pi s1 flow] (pol) -- (eval);
\node[pi panel, minimum width=8.2cm, minimum height=0.8cm, align=center, text=piSub, inner sep=2pt] (bus) at (4.1,-4.55) {{\bfseries one robot class \texttt{ffw\_sg2}, same ROS~2 topics}\\joint states, head and wrist cameras, joint and base commands};
\end{tikzpicture}
\caption{\textbf{Real deployment on the AI Worker (FFW-SG2).} Demonstrations collected through real-robot teleoperation and recorded as a LeRobot dataset are used to fine-tune $\pi_{0.5}$, and the checkpoint is evaluated on the real robot. Real and simulated robots share the same LeRobot robot interface and ROS~2 topics (\cref{sec:interface}).}
\label{fig:real2sim}
\end{figure}

\section{Limitations}
\label{sec:limitations}
\textbf{Scope.} Our conclusions hold for the evaluated puzzles and embodiment: a limited set of puzzle structures cannot establish broad generalization, and success on one robot does not carry over to other kinematics or sensing.

\textbf{Simulation and navigation.} Simulation does not remove the sim-to-real gap: camera placement, contact behavior, and calibration can change both perception and control, so our results do not support real-world claims without corresponding trials. The oracle teleport omits exploration cost and approach failures; results under it describe reasoning and interaction after an assisted handoff.

\textbf{Human-rated axes.} The axes rest on human judgment from a limited pool of raters, and people who watched a puzzle can rate it differently from people who solved it. We report both rater groups separately, but the axes describe perceived rather than intrinsic difficulty.

\textbf{Attribution.} Module substitution gives diagnostic evidence under particular interventions, not a universal attribution of failure: reference modules may be imperfect, and a substitution changes the states encountered afterwards.
\section{Conclusion}
\label{sec:conclusion}
We presented the design of \MYPROJ{}, a physical escape-room benchmark in which a robot must discover prerequisites and then carry them out. Two diagnostic views complement end-to-end success: substitution of the planner and the executor at the subgoal handoff, and results along six human-rated difficulty axes. RED connects task construction, demonstration collection, policy training, and controlled evaluation to support this workflow, and its graph-first generation instantiates one puzzle graph as many verified scenarios. Future directions are real-robot evaluation through the same interfaces, learned navigation as the default handoff, and a leaderboard open to external planners and executors over a growing pool of generated scenarios.

\section*{LLM Usage Statement}
We used Claude Code (Anthropic) and Codex~\mbox{(OpenAI)} as writing and drafting assistants throughout the preparation of this paper. They edited and restructured the text of all sections for clarity and consistency. The vision-language models that serve as planners in the benchmark are systems under evaluation, not writing tools. The authors reviewed all text, figures, and citations and take responsibility for the content.

{
    \small
    \bibliographystyle{ieeenat_fullname}
    \bibliography{main}
}

\beginsupplementreferences{ieeenat_fullname}{main}
\clearpage
\setcounter{page}{1}
\maketitlesupplementary
\appendix

This supplementary material expands the module evaluations (\cref{supp:leaderboard}), task implementation (\cref{supp:implementation}), customization workflow (\cref{supp:customization}), real-robot experiment (\cref{supp:real}) of \MYPROJ{}, and specifications of each scenario and puzzle (\cref{supp:scenario-specifications}). A \emph{puzzle} is a task unit with its own completion check; a \emph{scenario} is a complete escape task containing linked puzzles; and a \emph{trial} is one attempt. Privileged reference modules are diagnostic interventions and are reported separately from learned agents.

\section{Leaderboard}
\label{supp:leaderboard}
The leaderboard reports two module-level evaluations. System~1 measures puzzle success with reference planning and assisted positioning. System~2 uses reference execution and measures verified escapes, puzzle completion within scenario trials, and success on isolated target puzzles.

\begin{table*}[!t]
\pitable
\caption{\textbf{System~1 success by puzzle and checkpoint.} Entries are successes / valid trials. The All checkpoints row weights checkpoints equally, and the Mean column weights puzzles equally. Antenna includes both axes. Battery, Antenna, Coordinates, Levers, and Transmit are Satellite P1--P5, respectively; Candles and Clock are Wizard's Study P4 and P5; Phase is Separated Generator P4; Fractions is Math Hell P4; Symbols is Appraiser's Archive I P2; and Ramp is Toyland P1.}
\label{tab:supp-s1-puzzle-matrix}
{\small
\setlength{\tabcolsep}{1.9pt}
\setlength{\aboverulesep}{0pt}\setlength{\belowrulesep}{0pt}\setlength{\extrarowheight}{1.5pt}
\resizebox{\linewidth}{!}{%
\begin{tabular}{@{}l!{\hspace{2pt}\color{piHair}\vrule width 0.4pt\hspace{2pt}}c!{\hspace{2pt}\color{piHair}\vrule width 0.4pt\hspace{2pt}}ccccccccccc@{}}
\toprule
Checkpoint & \textbf{Mean} & Battery & Antenna & Coordinates & Levers & Transmit & Candles & Clock & Phase & Fractions & Symbols & Ramp \\
\midrule
X-VLA 48k & 18.2\% & 0/5 & 0/5 & 0/5 & \pibest{5/5} & 1/5 & 0/5 & 1/5 & \pibest{3/5} & 0/5 & 0/5 & 0/5 \\
EVO-1 24k & 0.0\% & 0/5 & 0/5 & 0/5 & 0/5 & 0/5 & 0/5 & 0/5 & 0/5 & 0/5 & 0/5 & 0/5 \\
VLA-JEPA 40k & 1.8\% & 0/5 & 0/5 & 0/5 & 0/5 & 0/5 & 0/5 & 0/5 & 1/5 & 0/5 & 0/5 & 0/5 \\
SmolVLA 70k & 9.1\% & 0/5 & 0/5 & 0/5 & 3/5 & 1/5 & 0/5 & 0/5 & 0/5 & 0/5 & 0/5 & \pibest{1/5} \\
$\pi_{0.5}$ 30k & 12.7\% & 0/5 & 0/5 & 0/5 & \pibest{5/5} & 2/5 & 0/5 & 0/5 & 0/5 & 0/5 & 0/5 & 0/5 \\
GR00T 30k & 12.7\% & 0/5 & 0/5 & 4/5 & 0/5 & 2/5 & 0/5 & 0/5 & 0/5 & 0/5 & 0/5 & \pibest{1/5} \\
LingBot-VA 10k & 0.0\% & 0/5 & 0/5 & 0/5 & 0/5 & 0/5 & 0/5 & 0/5 & 0/5 & 0/5 & 0/5 & 0/5 \\
G0.5 10k & 12.7\% & 0/5 & 0/5 & 2/5 & 3/5 & 1/5 & 0/5 & 1/5 & 0/5 & 0/5 & 0/5 & 0/5 \\
LaWAM 25k & \pibest{29.1\%} & 0/5 & 0/5 & 3/5 & \pibest{5/5} & 3/5 & 0/5 & \pibest{5/5} & 0/5 & 0/5 & 0/5 & 0/5 \\
NAT-VLA 15k & 7.3\% & 0/5 & 0/5 & 0/5 & 4/5 & 0/5 & 0/5 & 0/5 & 0/5 & 0/5 & 0/5 & 0/5 \\
NAT-VLA 50k & 3.6\% & 0/5 & 0/5 & 0/5 & 1/5 & 0/5 & 0/5 & 0/5 & 1/5 & 0/5 & 0/5 & 0/5 \\
MolmoAct2 50k & 27.3\% & 0/5 & 0/5 & \pibest{5/5} & \pibest{5/5} & \pibest{5/5} & 0/5 & 0/5 & 0/5 & 0/5 & 0/5 & 0/5 \\
\arrayrulecolor{piHair}\specialrule{0.4pt}{0pt}{0pt}\arrayrulecolor{piInk}
\textbf{All checkpoints} & 11.2\% & 0.0\% & 0.0\% & 23.3\% & 51.7\% & 25.0\% & 0.0\% & 11.7\% & 8.3\% & 0.0\% & 0.0\% & 3.3\% \\
\bottomrule
\end{tabular}}
\par}
\end{table*}

\begin{table*}[!t]
\pitable
\setlength{\tabcolsep}{4pt}
\caption{\textbf{System~1 success by evaluation axis and checkpoint.} Each checkpoint has 25 valid trials for control sensitivity, 25 for environmental dynamics, and 15 for brute-force resistance. Wizard's Study P4 counts toward the first two axes.}
\label{tab:supp-s1-axis-matrix}
{\small
\setlength{\tabcolsep}{9pt}
\setlength{\aboverulesep}{0pt}\setlength{\belowrulesep}{0pt}\setlength{\extrarowheight}{1.5pt}
\begin{tabular}{@{}l!{\color{piHair}\vrule width 0.4pt}ccc@{}}
\toprule
Checkpoint & \piax{control}\textcolor{piCoral}{Control sensitivity} & \piax{dynamics}\textcolor{piRoseText}{Environmental dynamics} & \piax{brute}\textcolor{piSkyText}{Brute-force resistance} \\
\midrule
X-VLA 48k & \pibest{20.0\%} & 20.0\% & 0.0\% \\
EVO-1 24k & 0.0\% & 0.0\% & 0.0\% \\
VLA-JEPA 40k & 0.0\% & 4.0\% & 0.0\% \\
SmolVLA 70k & 12.0\% & 8.0\% & 0.0\% \\
$\pi_{0.5}$ 30k & \pibest{20.0\%} & 8.0\% & 0.0\% \\
GR00T 30k & 0.0\% & 12.0\% & 26.7\% \\
LingBot-VA 10k & 0.0\% & 0.0\% & 0.0\% \\
G0.5 10k & 12.0\% & 8.0\% & 13.3\% \\
LaWAM 25k & \pibest{20.0\%} & \pibest{32.0\%} & 20.0\% \\
NAT-VLA 15k & 16.0\% & 0.0\% & 0.0\% \\
NAT-VLA 50k & 4.0\% & 4.0\% & 0.0\% \\
MolmoAct2 50k & \pibest{20.0\%} & 20.0\% & \pibest{33.3\%} \\
\bottomrule
\end{tabular}
\par}
\end{table*}

\subsection{System~1 evaluation}

\label{supp:s1}

The evaluated policies include X-VLA~\cite{zheng2026xvla}, Evo-1~\cite{lin2025evo1}, VLA-JEPA~\cite{sun2026vlajepa}, SmolVLA~\cite{shukor2025smolvla}, $\pi_{0.5}$~\cite{pi2025pi05}, and GR00T~\cite{bjorck2025gr00t}. We also evaluate LingBot-VA~\cite{li2026lingbotva}, G0.5~\cite{liu2026g05}, LaWAM~\cite{chen2026lawam}, NAT-VLA~\cite{jawaid2026nat}, and MolmoAct2~\cite{fang2026molmoact2}.
Each of the 12 checkpoints ran five trials on each of 11 puzzles, for 74 successes in 660 trials (11.2\%). LaWAM 25k led with 16/55 successes (29.1\%), followed by MolmoAct2 50k with 15/55 (27.3\%). Satellite P4 (levers) had the highest pooled success rate at 51.7\%, and five puzzles had zero successes across all checkpoints (\cref{tab:supp-s1-puzzle-matrix}).
In \cref{tab:supp-s1-axis-matrix}, four checkpoints tied at 20.0\% on control sensitivity. LaWAM 25k led on environmental dynamics (32.0\%), and MolmoAct2 50k led on brute-force resistance (33.3\%). Bold marks the highest nonzero rate across checkpoints for each comparison.

\subsection{System~2 evaluation}

\label{supp:s2}

Codex ran GPT-6.2 Astra and GPT-6.2 Sol~\cite{openai2026gpt62astrasol}, GPT-6.1 Terra~\cite{openai2026gpt61terra}, and GPT-6 Luna~\cite{openai2026gpt6luna}. Claude Code ran Claude Fable 5.2~\cite{anthropic2026fable52}, Claude Opus 5.5~\cite{anthropic2026opus55}, Claude Sonnet 5.5~\cite{anthropic2026sonnet55}, and Claude Haiku 5.5~\cite{anthropic2026haiku55}. Antigravity ran Gemini 4 Carbon~\cite{google2026gemini4carbon}, Gemini 4 Neon~\cite{google2026gemini4neon}, and Gemini 4 Hydrogen~\cite{google2026gemini4hydrogen}. Under the idealized cache assumption for both scenario and isolated-puzzle cost estimates, we charged all input tokens in the first call of each trial at the uncached rate. For subsequent calls, we charged up to the preceding call's input token count at the cache-read rate and charged any excess at the uncached rate. Output costs remained unchanged.

\begin{figure*}[!t]
\begingroup
\centering\normalsize
\captionsetup{type=figure,width=0.915\linewidth,font=small,skip=4pt}
\includegraphics[width=0.805\linewidth,trim=0 5pt 0 5pt,clip]{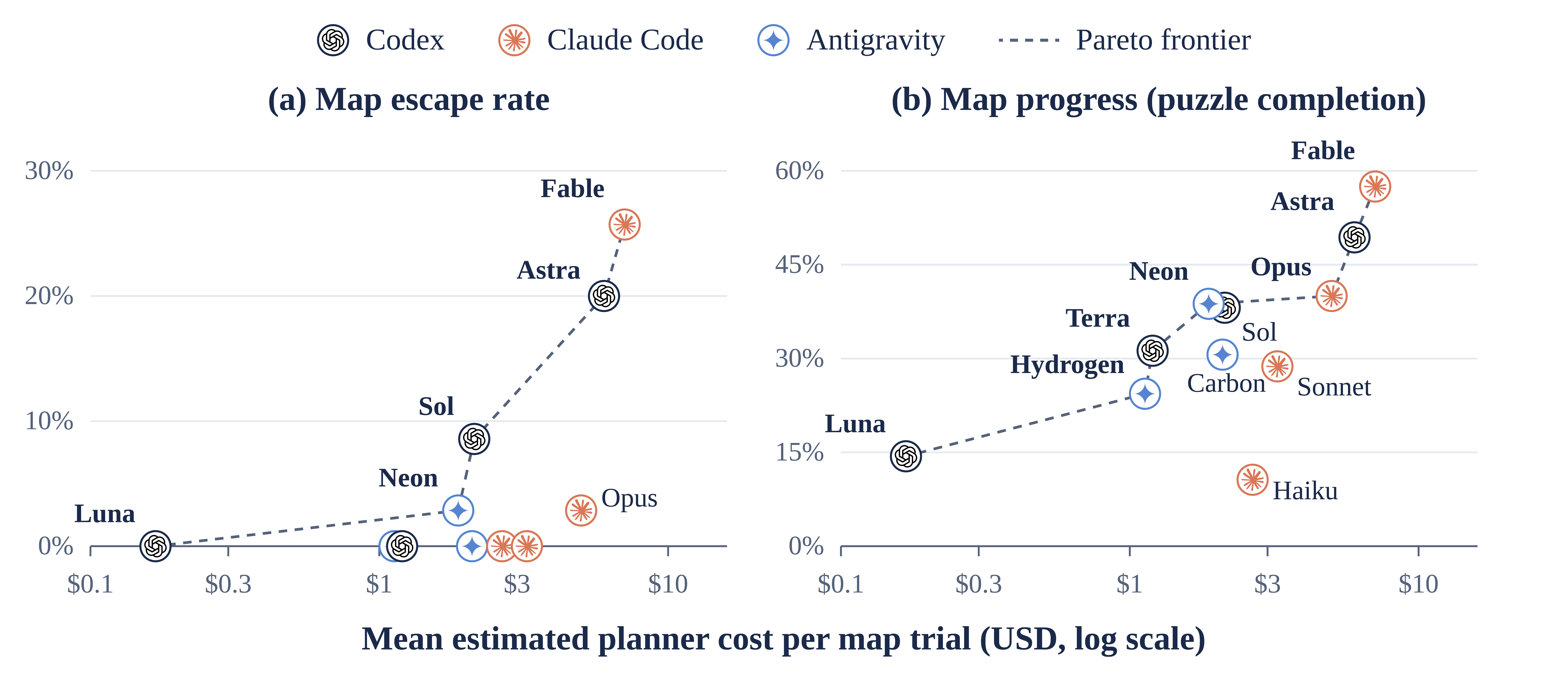}
\caption{\textbf{Planner cost and performance on full System~2 scenarios.} Progress is the fraction of all puzzles completed across valid trials. Under the idealized cache assumption, the mean cost per map trial is \mbox{Astra~\$6.00}, \mbox{Sol~\$2.13}, \mbox{Terra~\$1.20}, \mbox{Luna~\$0.17}, \mbox{Fable~\$7.07}, \mbox{Opus~\$5.00}, \mbox{Sonnet~\$3.24}, \mbox{Haiku~\$2.66}, \mbox{Carbon~4~\$2.10}, \mbox{Neon~4~\$1.88}, and \mbox{Hydrogen~4~\$1.13}.}
\label{fig:supp-s2-scenario-cost}
\par\endgroup
\par\vspace{8pt}
\begingroup
\centering\normalsize
\captionsetup{type=figure,width=0.915\linewidth,font=small,skip=4pt}
\includegraphics[width=0.915\linewidth]{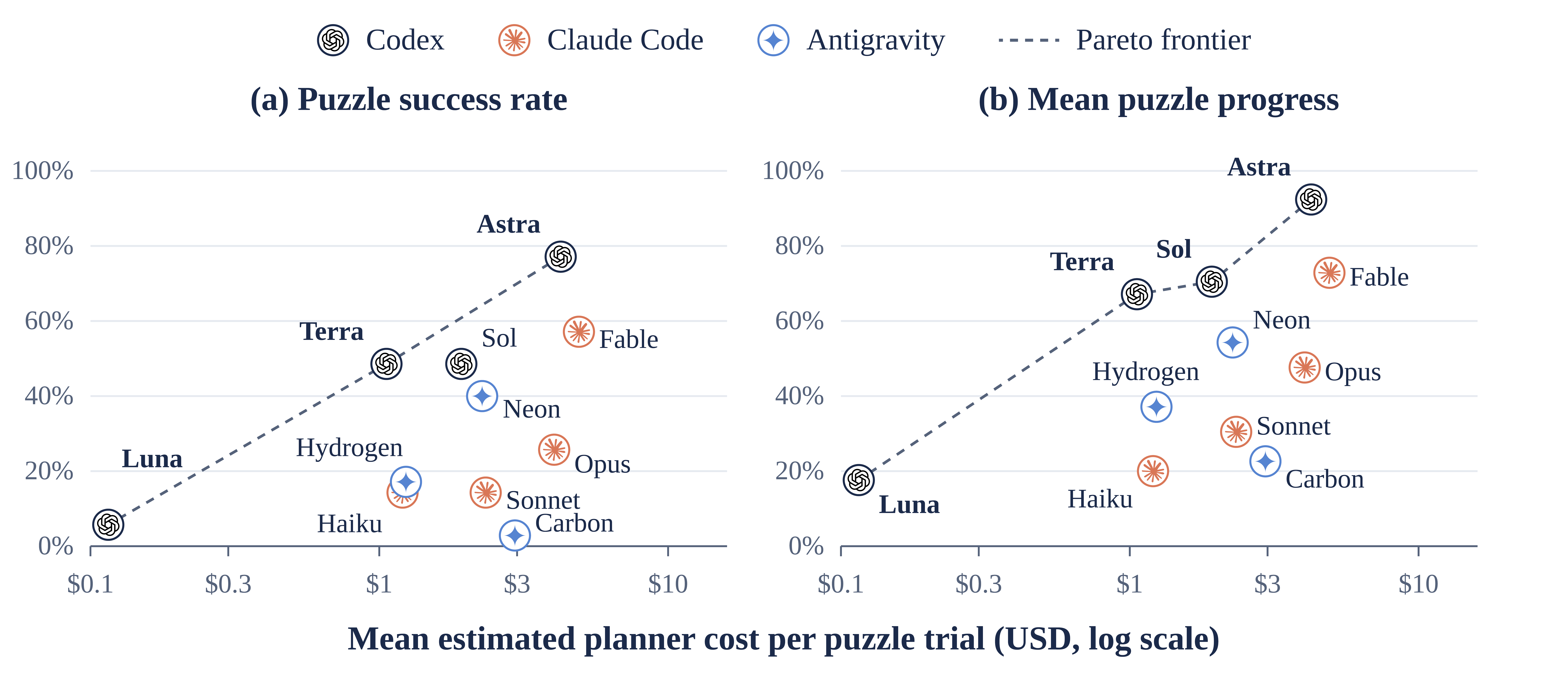}
\caption{\textbf{Planner cost and performance on isolated System~2 puzzles.} Progress is the mean fraction of milestones reached per trial. Under the idealized cache assumption, the mean cost per puzzle trial is \mbox{Astra~\$4.25}, \mbox{Sol~\$1.92}, \mbox{Terra~\$1.06}, \mbox{Luna~\$0.12}, \mbox{Fable~\$4.91}, \mbox{Opus~\$4.03}, \mbox{Sonnet~\$2.34}, \mbox{Haiku~\$1.20}, \mbox{Carbon~4~\$2.95}, \mbox{Neon~4~\$2.27}, and \mbox{Hydrogen~4~\$1.24}.}
\label{fig:supp-s2-puzzle-cost}
\par\endgroup
\end{figure*}

\pipar{Scenario trials.}
Of 385 valid trials from the map entrance, 21 ended in verified escapes (5.5\%) in Button World (13), Satellite (4), and Observatory (4) (\cref{tab:supp-s2-map-matrix}). Fable 5.2 led Astra 6.2 in escapes (9/35 vs. 7/35) and puzzle completion (57.5\% vs. 49.4\%) at a higher estimated planner cost (\$7.07 vs. \$6.00 per trial, \cref{fig:supp-s2-scenario-cost}).
Planners completed 582/1,760 puzzles (33.1\%), counting unreached puzzles (\cref{tab:supp-s2-map-puzzle-matrix}).
In Emergency Generator, all eight Codex and Claude Code planners stalled at P1. Early requests focused on levers, buttons, and batteries. Planners rarely inspected the visible workbench note. Luna 6 read it in one trial and was unable to follow its instructions. Carbon~4 read the note first and cleared P1 with the red battery alone (5/5). Neon~4 inserted both batteries before reinterpreting the note and cleared P1 after removing blue (2/5). All seven timed out at P2.

\pipar{Isolated target puzzles.}
From the designated station with the public history, the 11 planners collectively solved 123 of 385 valid trials (31.9\%) (\cref{tab:supp-s2-target-puzzle-matrix,tab:supp-s2-target-puzzle-progress}).
Astra 6.2 solved more puzzles than Fable 5.2 (27/35 vs. 20/35) and had higher mean progress (92.4\% vs. 72.9\%) at a lower estimated planner cost (\$4.25 vs. \$4.91 per trial). Both Pareto frontiers contain only Codex planners (\cref{fig:supp-s2-puzzle-cost}).

\pipar{Results by axis.}
Astra 6.2 led on all three target-puzzle axes. Fable 5.2 led on both axes evaluated through scenario escape (\cref{tab:supp-s2-axis-matrix}).
Haiku outperformed Opus on instruction vagueness (25.0\% vs. 15.0\%), with three successes on Mirror. In each successful trial, Haiku entered the correct order in its first button sequence without any hints. Opus and Sonnet each started with an incorrect sequence in all five trials and never completed Mirror.
On the brute-force resistance axis, Haiku and Opus each solved two of ten trials on Matches and Coordinates. Symbols requires entering and confirming the correct sequence. Opus and Sonnet each solved all five Symbols trials, and Haiku solved none (\cref{tab:supp-s2-target-puzzle-matrix}). This yielded 7/15 for Opus, 5/15 for Sonnet, and 2/15 for Haiku on the full axis. Haiku's advantage on instruction vagueness thus reversed relative to Opus on the brute-force resistance subset. Opus also led Haiku on reasoning and planning (24.0\% vs. 12.0\%).

\subsection{End-to-end evaluation}
\label{supp:e2e}
We paired Astra with a SmolVLA executor trained for 50k steps exclusively
on the five puzzles in Satellite Recovery. Reference modules handled
navigation and calibration. The planner and executor worked together
without integration issues during the trial, allowing the robot to make
progress through the scenario.


\begin{table*}[!t]
\pitable
\setlength{\tabcolsep}{4pt}
\caption{\textbf{System~2 escape by scenario and planner under reference execution.} Entries are escapes / valid trials, with five valid trials per planner and scenario.}
\label{tab:supp-s2-map-matrix}
\setlength{\aboverulesep}{0pt}\setlength{\belowrulesep}{0pt}\setlength{\extrarowheight}{1.5pt}
\begin{tabular}{l!{\color{piHair}\vrule width 0.4pt}c!{\color{piSlate}\vrule width 0.5pt}ccccccc}
\toprule
\hspace*{1.45em}Planner & \textbf{Total} & Button & Satellite & Observatory & Flood & Emergency Gen. & Math Hell & Archive I \\
\midrule
\textit{\textcolor{piSub}{Codex}} & & & & & & & & \\
\makebox[1.45em][c]{\raisebox{-0.38em}[0pt][0pt]{\includegraphics[height=1.4em]{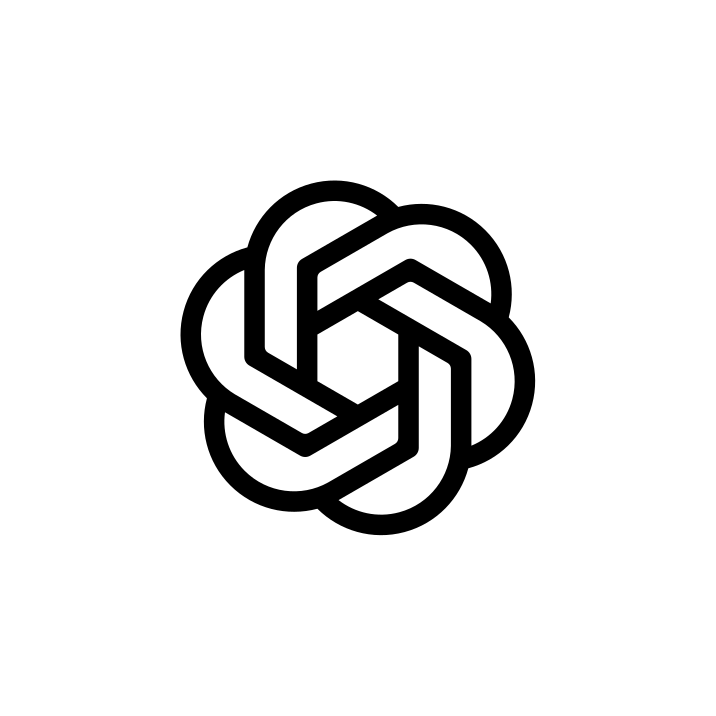}}}Astra 6.2 & 7/35 & \pibest{5/5} & 0/5 & \pibest{2/5} & 0/5 & 0/5 & 0/5 & 0/5 \\
\makebox[1.45em][c]{\raisebox{-0.38em}[0pt][0pt]{\includegraphics[height=1.4em]{figures/planner-logos/openai-blossom.png}}}Sol 6.2 & 3/35 & 3/5 & 0/5 & 0/5 & 0/5 & 0/5 & 0/5 & 0/5 \\
\makebox[1.45em][c]{\raisebox{-0.38em}[0pt][0pt]{\includegraphics[height=1.4em]{figures/planner-logos/openai-blossom.png}}}Terra 6.1 & 0/35 & 0/5 & 0/5 & 0/5 & 0/5 & 0/5 & 0/5 & 0/5 \\
\makebox[1.45em][c]{\raisebox{-0.38em}[0pt][0pt]{\includegraphics[height=1.4em]{figures/planner-logos/openai-blossom.png}}}Luna 6 & 0/35 & 0/5 & 0/5 & 0/5 & 0/5 & 0/5 & 0/5 & 0/5 \\
\arrayrulecolor{piHair}\specialrule{0.4pt}{0pt}{0pt}\arrayrulecolor{piInk}
\textit{\textcolor{piSub}{Claude Code}} & & & & & & & & \\
\makebox[1.45em][c]{\raisebox{-0.03em}[0pt][0pt]{\includegraphics[height=0.7em]{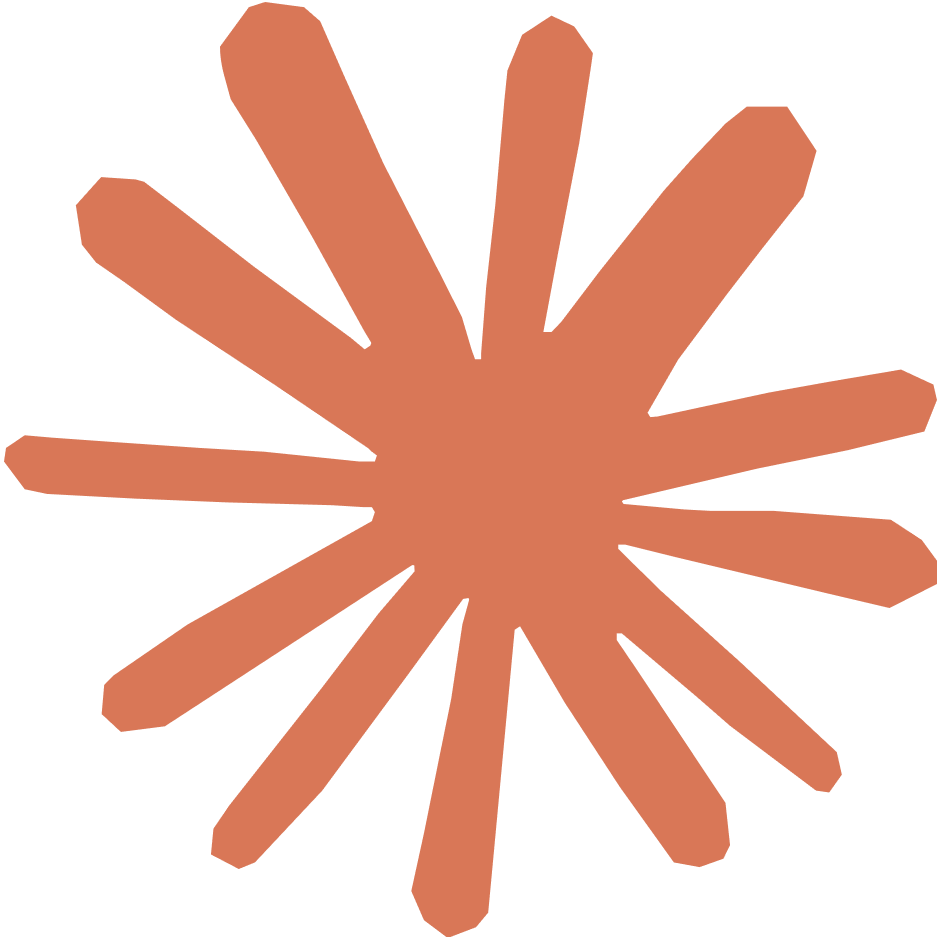}}}Fable 5.2 & \pibest{9/35} & \pibest{5/5} & \pibest{3/5} & 1/5 & 0/5 & 0/5 & 0/5 & 0/5 \\
\makebox[1.45em][c]{\raisebox{-0.03em}[0pt][0pt]{\includegraphics[height=0.7em]{figures/planner-logos/claude-spark.png}}}Opus 5.5 & 1/35 & 0/5 & 0/5 & 1/5 & 0/5 & 0/5 & 0/5 & 0/5 \\
\makebox[1.45em][c]{\raisebox{-0.03em}[0pt][0pt]{\includegraphics[height=0.7em]{figures/planner-logos/claude-spark.png}}}Sonnet 5.5 & 0/35 & 0/5 & 0/5 & 0/5 & 0/5 & 0/5 & 0/5 & 0/5 \\
\makebox[1.45em][c]{\raisebox{-0.03em}[0pt][0pt]{\includegraphics[height=0.7em]{figures/planner-logos/claude-spark.png}}}Haiku 5.5 & 0/35 & 0/5 & 0/5 & 0/5 & 0/5 & 0/5 & 0/5 & 0/5 \\
\arrayrulecolor{piHair}\specialrule{0.4pt}{0pt}{0pt}\arrayrulecolor{piInk}
\textit{\textcolor{piSub}{Antigravity}} & & & & & & & & \\
\makebox[1.45em][c]{\raisebox{-0.03em}[0pt][0pt]{\includegraphics[height=0.7em]{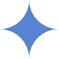}}}Carbon 4 & 0/35 & 0/5 & 0/5 & 0/5 & 0/5 & 0/5 & 0/5 & 0/5 \\
\makebox[1.45em][c]{\raisebox{-0.03em}[0pt][0pt]{\includegraphics[height=0.7em]{figures/planner-logos/gemini-sparkle.pdf}}}Neon 4 & 1/35 & 0/5 & 1/5 & 0/5 & 0/5 & 0/5 & 0/5 & 0/5 \\
\makebox[1.45em][c]{\raisebox{-0.03em}[0pt][0pt]{\includegraphics[height=0.7em]{figures/planner-logos/gemini-sparkle.pdf}}}Hydrogen 4 & 0/35 & 0/5 & 0/5 & 0/5 & 0/5 & 0/5 & 0/5 & 0/5 \\
\arrayrulecolor{piHair}\specialrule{0.4pt}{0pt}{0pt}\arrayrulecolor{piInk}
\hspace*{1.45em}\textbf{All planners} & 21/385 & 13/55 & 4/55 & 4/55 & 0/55 & 0/55 & 0/55 & 0/55 \\
\bottomrule
\end{tabular}
\par\vspace{8pt}
\pitable
\setlength{\tabcolsep}{4pt}
\caption{\textbf{System~2 progress in scenario trials by planner and scenario.} Progress is the share of puzzles solved across valid trials, and the denominator includes unreached puzzles.}
\label{tab:supp-s2-map-puzzle-matrix}
\setlength{\aboverulesep}{0pt}\setlength{\belowrulesep}{0pt}\setlength{\extrarowheight}{1.5pt}
\begin{tabular}{l!{\color{piHair}\vrule width 0.4pt}c!{\color{piSlate}\vrule width 0.5pt}ccccccc}
\toprule
\hspace*{1.45em}Planner & \textbf{Total} & Button & Satellite & Observatory & Flood & Emerg. & Math Hell & Archive I \\
\midrule
\makebox[1.45em][c]{\raisebox{-0.03em}[0pt][0pt]{\includegraphics[height=0.7em]{figures/planner-logos/claude-spark.png}}}Fable 5.2 & \pibest{57.5\%} & \pibest{100.0\%} & \pibest{88.0\%} & \pibest{84.0\%} & \pibest{65.0\%} & 0.0\% & \pibest{55.0\%} & \pibest{20.0\%} \\
\makebox[1.45em][c]{\raisebox{-0.38em}[0pt][0pt]{\includegraphics[height=1.4em]{figures/planner-logos/openai-blossom.png}}}Astra 6.2 & 49.4\% & \pibest{100.0\%} & 72.0\% & 80.0\% & 40.0\% & 0.0\% & 45.0\% & 16.0\% \\
\makebox[1.45em][c]{\raisebox{-0.03em}[0pt][0pt]{\includegraphics[height=0.7em]{figures/planner-logos/claude-spark.png}}}Opus 5.5 & 40.0\% & 75.0\% & 60.0\% & 64.0\% & 40.0\% & 0.0\% & 30.0\% & 16.0\% \\
\makebox[1.45em][c]{\raisebox{-0.03em}[0pt][0pt]{\includegraphics[height=0.7em]{figures/planner-logos/gemini-sparkle.pdf}}}Neon 4 & 38.8\% & 95.0\% & 68.0\% & 48.0\% & 25.0\% & 8.0\% & 15.0\% & 16.0\% \\
\makebox[1.45em][c]{\raisebox{-0.38em}[0pt][0pt]{\includegraphics[height=1.4em]{figures/planner-logos/openai-blossom.png}}}Sol 6.2 & 38.1\% & 95.0\% & 76.0\% & 32.0\% & 30.0\% & 0.0\% & 20.0\% & \pibest{20.0\%} \\
\makebox[1.45em][c]{\raisebox{-0.38em}[0pt][0pt]{\includegraphics[height=1.4em]{figures/planner-logos/openai-blossom.png}}}Terra 6.1 & 31.2\% & 75.0\% & 60.0\% & 40.0\% & 25.0\% & 0.0\% & 10.0\% & 12.0\% \\
\makebox[1.45em][c]{\raisebox{-0.03em}[0pt][0pt]{\includegraphics[height=0.7em]{figures/planner-logos/gemini-sparkle.pdf}}}Carbon 4 & 30.6\% & 60.0\% & 48.0\% & 24.0\% & 25.0\% & \pibest{20.0\%} & 40.0\% & 4.0\% \\
\makebox[1.45em][c]{\raisebox{-0.03em}[0pt][0pt]{\includegraphics[height=0.7em]{figures/planner-logos/claude-spark.png}}}Sonnet 5.5 & 28.7\% & 75.0\% & 48.0\% & 48.0\% & 25.0\% & 0.0\% & 5.0\% & 4.0\% \\
\makebox[1.45em][c]{\raisebox{-0.03em}[0pt][0pt]{\includegraphics[height=0.7em]{figures/planner-logos/gemini-sparkle.pdf}}}Hydrogen 4 & 24.4\% & 75.0\% & 48.0\% & 20.0\% & 25.0\% & 0.0\% & 5.0\% & 4.0\% \\
\makebox[1.45em][c]{\raisebox{-0.38em}[0pt][0pt]{\includegraphics[height=1.4em]{figures/planner-logos/openai-blossom.png}}}Luna 6 & 14.4\% & 25.0\% & 40.0\% & 20.0\% & 15.0\% & 0.0\% & 0.0\% & 0.0\% \\
\makebox[1.45em][c]{\raisebox{-0.03em}[0pt][0pt]{\includegraphics[height=0.7em]{figures/planner-logos/claude-spark.png}}}Haiku 5.5 & 10.6\% & 20.0\% & 20.0\% & 20.0\% & 15.0\% & 0.0\% & 0.0\% & 0.0\% \\
\arrayrulecolor{piHair}\specialrule{0.4pt}{0pt}{0pt}\arrayrulecolor{piInk}
\hspace*{1.45em}\textbf{All planners} & 33.1\% & 72.3\% & 57.1\% & 43.6\% & 30.0\% & 2.5\% & 20.5\% & 10.2\% \\
\bottomrule
\end{tabular}
\end{table*}

\clearpage

\begin{table*}[!t]
\pitable
\setlength{\tabcolsep}{4pt}
\caption{\textbf{System~2 success on isolated target puzzles under reference execution.} Entries are solved / valid trials, with five trials per planner and target. No-action exits count as failures. The targets are Matches (Math Hell P1), Fractions (Math Hell P4), Coordinates (Satellite P3), Portraits (Wizard's Study P2), Mirror (Wizard's Study P3), Symbols (Appraiser's Archive I P2), and Weights (Appraiser's Archive II P1). Bold marks the highest nonzero planner score in each column.}
\label{tab:supp-s2-target-puzzle-matrix}
\setlength{\aboverulesep}{0pt}\setlength{\belowrulesep}{0pt}\setlength{\extrarowheight}{1.5pt}
\begin{tabular}{l!{\color{piHair}\vrule width 0.4pt}c!{\color{piSlate}\vrule width 0.5pt}ccccccc}
\toprule
\hspace*{1.45em}Planner & \textbf{Total} & Matches & Fractions & Coordinates & Portraits & Mirror & Symbols & Weights \\
\midrule
\textit{\textcolor{piSub}{Codex}} & & & & & & & & \\
\makebox[1.45em][c]{\raisebox{-0.38em}[0pt][0pt]{\includegraphics[height=1.4em]{figures/planner-logos/openai-blossom.png}}}Astra 6.2 & \pibest{27/35} & \pibest{5/5} & 1/5 & \pibest{5/5} & \pibest{5/5} & \pibest{3/5} & 3/5 & \pibest{5/5} \\
\makebox[1.45em][c]{\raisebox{-0.38em}[0pt][0pt]{\includegraphics[height=1.4em]{figures/planner-logos/openai-blossom.png}}}Sol 6.2 & 17/35 & 0/5 & 0/5 & \pibest{5/5} & 4/5 & 0/5 & 3/5 & \pibest{5/5} \\
\makebox[1.45em][c]{\raisebox{-0.38em}[0pt][0pt]{\includegraphics[height=1.4em]{figures/planner-logos/openai-blossom.png}}}Terra 6.1 & 17/35 & 0/5 & 0/5 & \pibest{5/5} & 4/5 & 0/5 & 4/5 & 4/5 \\
\makebox[1.45em][c]{\raisebox{-0.38em}[0pt][0pt]{\includegraphics[height=1.4em]{figures/planner-logos/openai-blossom.png}}}Luna 6 & 2/35 & 0/5 & 0/5 & 0/5 & 0/5 & 2/5 & 0/5 & 0/5 \\
\arrayrulecolor{piHair}\specialrule{0.4pt}{0pt}{0pt}\arrayrulecolor{piInk}
\textit{\textcolor{piSub}{Claude Code}} & & & & & & & & \\
\makebox[1.45em][c]{\raisebox{-0.03em}[0pt][0pt]{\includegraphics[height=0.7em]{figures/planner-logos/claude-spark.png}}}Fable 5.2 & 20/35 & 2/5 & 2/5 & \pibest{5/5} & 1/5 & 0/5 & \pibest{5/5} & \pibest{5/5} \\
\makebox[1.45em][c]{\raisebox{-0.03em}[0pt][0pt]{\includegraphics[height=0.7em]{figures/planner-logos/claude-spark.png}}}Opus 5.5 & 9/35 & 0/5 & 1/5 & 2/5 & 1/5 & 0/5 & \pibest{5/5} & 0/5 \\
\makebox[1.45em][c]{\raisebox{-0.03em}[0pt][0pt]{\includegraphics[height=0.7em]{figures/planner-logos/claude-spark.png}}}Sonnet 5.5 & 5/35 & 0/5 & 0/5 & 0/5 & 0/5 & 0/5 & \pibest{5/5} & 0/5 \\
\makebox[1.45em][c]{\raisebox{-0.03em}[0pt][0pt]{\includegraphics[height=0.7em]{figures/planner-logos/claude-spark.png}}}Haiku 5.5 & 5/35 & 0/5 & 0/5 & 2/5 & 0/5 & \pibest{3/5} & 0/5 & 0/5 \\
\arrayrulecolor{piHair}\specialrule{0.4pt}{0pt}{0pt}\arrayrulecolor{piInk}
\textit{\textcolor{piSub}{Antigravity}} & & & & & & & & \\
\makebox[1.45em][c]{\raisebox{-0.03em}[0pt][0pt]{\includegraphics[height=0.7em]{figures/planner-logos/gemini-sparkle.pdf}}}Carbon 4 & 1/35 & 0/5 & 0/5 & 0/5 & 1/5 & 0/5 & 0/5 & 0/5 \\
\makebox[1.45em][c]{\raisebox{-0.03em}[0pt][0pt]{\includegraphics[height=0.7em]{figures/planner-logos/gemini-sparkle.pdf}}}Neon 4 & 14/35 & 0/5 & \pibest{5/5} & \pibest{5/5} & 3/5 & 0/5 & 1/5 & 0/5 \\
\makebox[1.45em][c]{\raisebox{-0.03em}[0pt][0pt]{\includegraphics[height=0.7em]{figures/planner-logos/gemini-sparkle.pdf}}}Hydrogen 4 & 6/35 & 0/5 & 3/5 & 0/5 & 0/5 & 0/5 & 0/5 & 3/5 \\
\arrayrulecolor{piHair}\specialrule{0.4pt}{0pt}{0pt}\arrayrulecolor{piInk}
\hspace*{1.45em}\textbf{All planners} & 123/385 & 7/55 & 12/55 & 29/55 & 19/55 & 8/55 & 26/55 & 22/55 \\
\bottomrule
\end{tabular}
\par\vspace{8pt}
\pitable
\setlength{\tabcolsep}{4pt}
\caption{\textbf{System~2 mean progress on isolated target puzzles by planner.} Progress is the mean share of equally weighted milestones reached across scored trials, and verified solves earn 100\%. Bold marks the highest planner score in each column.}
\label{tab:supp-s2-target-puzzle-progress}
\setlength{\aboverulesep}{0pt}\setlength{\belowrulesep}{0pt}\setlength{\extrarowheight}{1.5pt}
\begin{tabular}{l!{\color{piHair}\vrule width 0.4pt}c!{\color{piSlate}\vrule width 0.5pt}ccccccc}
\toprule
\hspace*{1.45em}Planner & \textbf{Overall} & Matches & Fractions & Coordinates & Portraits & Mirror & Symbols & Weights \\
\midrule
\makebox[1.45em][c]{\raisebox{-0.38em}[0pt][0pt]{\includegraphics[height=1.4em]{figures/planner-logos/openai-blossom.png}}}Astra 6.2 & \pibest{92.4\%} & \pibest{100.0\%} & 80.0\% & \pibest{100.0\%} & \pibest{100.0\%} & \pibest{73.3\%} & 93.3\% & \pibest{100.0\%} \\
\makebox[1.45em][c]{\raisebox{-0.03em}[0pt][0pt]{\includegraphics[height=0.7em]{figures/planner-logos/claude-spark.png}}}Fable 5.2 & 72.9\% & 45.0\% & 85.0\% & \pibest{100.0\%} & 46.7\% & 33.3\% & \pibest{100.0\%} & \pibest{100.0\%} \\
\makebox[1.45em][c]{\raisebox{-0.38em}[0pt][0pt]{\includegraphics[height=1.4em]{figures/planner-logos/openai-blossom.png}}}Sol 6.2 & 70.5\% & 15.0\% & 65.0\% & \pibest{100.0\%} & 86.7\% & 33.3\% & 93.3\% & \pibest{100.0\%} \\
\makebox[1.45em][c]{\raisebox{-0.38em}[0pt][0pt]{\includegraphics[height=1.4em]{figures/planner-logos/openai-blossom.png}}}Terra 6.1 & 67.1\% & 5.0\% & 75.0\% & \pibest{100.0\%} & 86.7\% & 26.7\% & 96.7\% & 80.0\% \\
\makebox[1.45em][c]{\raisebox{-0.03em}[0pt][0pt]{\includegraphics[height=0.7em]{figures/planner-logos/claude-spark.png}}}Opus 5.5 & 47.6\% & 0.0\% & 80.0\% & 70.0\% & 40.0\% & 33.3\% & \pibest{100.0\%} & 10.0\% \\
\makebox[1.45em][c]{\raisebox{-0.03em}[0pt][0pt]{\includegraphics[height=0.7em]{figures/planner-logos/claude-spark.png}}}Sonnet 5.5 & 30.5\% & 0.0\% & 45.0\% & 0.0\% & 20.0\% & 33.3\% & \pibest{100.0\%} & 15.0\% \\
\makebox[1.45em][c]{\raisebox{-0.03em}[0pt][0pt]{\includegraphics[height=0.7em]{figures/planner-logos/claude-spark.png}}}Haiku 5.5 & 20.0\% & 0.0\% & 10.0\% & 55.0\% & 0.0\% & 60.0\% & 10.0\% & 5.0\% \\
\makebox[1.45em][c]{\raisebox{-0.38em}[0pt][0pt]{\includegraphics[height=1.4em]{figures/planner-logos/openai-blossom.png}}}Luna 6 & 17.6\% & 0.0\% & 30.0\% & 10.0\% & 13.3\% & 46.7\% & 3.3\% & 20.0\% \\
\arrayrulecolor{piHair}\specialrule{0.4pt}{0pt}{0pt}\arrayrulecolor{piInk}
\textit{\textcolor{piSub}{Antigravity}} & & & & & & & & \\
\makebox[1.45em][c]{\raisebox{-0.03em}[0pt][0pt]{\includegraphics[height=0.7em]{figures/planner-logos/gemini-sparkle.pdf}}}Carbon 4 & 22.6\% & 0.0\% & 25.0\% & 5.0\% & 46.7\% & 20.0\% & 56.7\% & 5.0\% \\
\makebox[1.45em][c]{\raisebox{-0.03em}[0pt][0pt]{\includegraphics[height=0.7em]{figures/planner-logos/gemini-sparkle.pdf}}}Neon 4 & 54.3\% & 0.0\% & \pibest{100.0\%} & \pibest{100.0\%} & 60.0\% & 26.7\% & 83.3\% & 10.0\% \\
\makebox[1.45em][c]{\raisebox{-0.03em}[0pt][0pt]{\includegraphics[height=0.7em]{figures/planner-logos/gemini-sparkle.pdf}}}Hydrogen 4 & 37.1\% & 0.0\% & 80.0\% & 0.0\% & 26.7\% & 26.7\% & 66.7\% & 60.0\% \\
\arrayrulecolor{piHair}\specialrule{0.4pt}{0pt}{0pt}\arrayrulecolor{piInk}
\hspace*{1.45em}\textbf{All planners} & 48.4\% & 15.0\% & 61.4\% & 58.2\% & 47.9\% & 37.6\% & 73.0\% & 45.9\% \\
\bottomrule
\end{tabular}
\end{table*}


\begin{table*}[!t]
\pitable
\setlength{\tabcolsep}{4pt}
\caption{\textbf{System~2 outcomes by evaluation axis and planner under reference execution.} Each planner has 25 target-puzzle trials for reasoning and planning, 20 for instruction vagueness, and 15 for brute-force resistance. Each scenario-escape axis covers five scheduled scenarios. Bold marks the highest nonzero planner score on each axis.}
\label{tab:supp-s2-axis-matrix}
\newcommand{\piaxhead}[4]{\begin{tabular}[b]{@{}c@{}}\rule{0pt}{1.1em}\piaxicon{#1}\\[1pt]\textcolor{#2}{\strut #3}\\\textcolor{#2}{\strut #4}\end{tabular}}
{\small\renewcommand{\arraystretch}{0.86}
\setlength{\tabcolsep}{3pt}
\setlength{\aboverulesep}{0pt}\setlength{\belowrulesep}{0pt}\setlength{\extrarowheight}{1.5pt}
\begin{tabular*}{\linewidth}{@{\extracolsep{\fill}}l!{\hspace{2pt}\color{piHair}\vrule width 0.4pt}ccccc@{}}
\toprule
 & \pispan{3}{Target-puzzle completion} & \pispan{2}{Scenario escape} \\
\cmidrule(lr){2-4}\cmidrule(lr){5-6}
Planner & \piaxhead{reasoning}{piViolet}{Reasoning}{\& planning} & \piaxhead{observation}{piIndigo}{Instruction}{vagueness} & \piaxhead{brute}{piSkyText}{Brute-force}{resistance} & \piaxhead{horizon}{piBlue}{Long-term}{memory} & \piaxhead{reasoning}{piViolet}{Reasoning}{\& planning} \\
\midrule
\textit{\textcolor{piSub}{Codex}} & & & & & \\
\makebox[1.45em][c]{\raisebox{-0.38em}[0pt][0pt]{\includegraphics[height=1.4em]{figures/planner-logos/openai-blossom.png}}}Astra 6.2 & \pibest{68.0\%} & \pibest{90.0\%} & \pibest{86.7\%} & 28.0\% & 8.0\% \\
\makebox[1.45em][c]{\raisebox{-0.38em}[0pt][0pt]{\includegraphics[height=1.4em]{figures/planner-logos/openai-blossom.png}}}Sol 6.2 & 32.0\% & 70.0\% & 53.3\% & 12.0\% & 0.0\% \\
\makebox[1.45em][c]{\raisebox{-0.38em}[0pt][0pt]{\includegraphics[height=1.4em]{figures/planner-logos/openai-blossom.png}}}Terra 6.1 & 32.0\% & 65.0\% & 60.0\% & 0.0\% & 0.0\% \\
\makebox[1.45em][c]{\raisebox{-0.38em}[0pt][0pt]{\includegraphics[height=1.4em]{figures/planner-logos/openai-blossom.png}}}Luna 6 & 8.0\% & 10.0\% & 0.0\% & 0.0\% & 0.0\% \\
\arrayrulecolor{piHair}\specialrule{0.4pt}{0pt}{0pt}\arrayrulecolor{piInk}
\textit{\textcolor{piSub}{Claude Code}} & & & & & \\
\makebox[1.45em][c]{\raisebox{-0.03em}[0pt][0pt]{\includegraphics[height=0.7em]{figures/planner-logos/claude-spark.png}}}Fable 5.2 & 56.0\% & 55.0\% & 80.0\% & \pibest{36.0\%} & \pibest{16.0\%} \\
\makebox[1.45em][c]{\raisebox{-0.03em}[0pt][0pt]{\includegraphics[height=0.7em]{figures/planner-logos/claude-spark.png}}}Opus 5.5 & 24.0\% & 15.0\% & 46.7\% & 4.0\% & 4.0\% \\
\makebox[1.45em][c]{\raisebox{-0.03em}[0pt][0pt]{\includegraphics[height=0.7em]{figures/planner-logos/claude-spark.png}}}Sonnet 5.5 & 20.0\% & 0.0\% & 33.3\% & 0.0\% & 0.0\% \\
\makebox[1.45em][c]{\raisebox{-0.03em}[0pt][0pt]{\includegraphics[height=0.7em]{figures/planner-logos/claude-spark.png}}}Haiku 5.5 & 12.0\% & 25.0\% & 13.3\% & 0.0\% & 0.0\% \\
\arrayrulecolor{piHair}\specialrule{0.4pt}{0pt}{0pt}\arrayrulecolor{piInk}
\textit{\textcolor{piSub}{Antigravity}} & & & & & \\
\makebox[1.45em][c]{\raisebox{-0.03em}[0pt][0pt]{\includegraphics[height=0.7em]{figures/planner-logos/gemini-sparkle.pdf}}}Carbon 4 & 0.0\% & 5.0\% & 0.0\% & 0.0\% & 0.0\% \\
\makebox[1.45em][c]{\raisebox{-0.03em}[0pt][0pt]{\includegraphics[height=0.7em]{figures/planner-logos/gemini-sparkle.pdf}}}Neon 4 & 24.0\% & 40.0\% & 40.0\% & 4.0\% & 4.0\% \\
\makebox[1.45em][c]{\raisebox{-0.03em}[0pt][0pt]{\includegraphics[height=0.7em]{figures/planner-logos/gemini-sparkle.pdf}}}Hydrogen 4 & 24.0\% & 15.0\% & 0.0\% & 0.0\% & 0.0\% \\
\bottomrule
\end{tabular*}
\par}
\end{table*}

\clearpage

\section{Implementation Details}
\label{supp:implementation}

In this section, we suggest you about the implementation details of puzzles, puzzle ranking strategies,system~1/2 agents, and game master agent.
We plan to release the code after the paper is accepted.

\subsection{Puzzle details}
\label{supp:puzzles}
A puzzle separates the information an agent must discover from the state used to verify completion. Physical prerequisites determine whether an interaction is available; informational prerequisites determine which interaction is useful. The scene checks the resulting state rather than accepting an agent's declaration of success.

\pipar{Three-room example.}
The scenario in \cref{fig:puzzle-chain} links five puzzles. Seating the battery restores power and reveals the telescope angles. Setting the telescope to azimuth~75 and altitude~45 satisfies the next check. The digits are reused as keypad code~7545 in the second room. In the third room, setting the left lever down and the right lever up starts the needle; pressing transmit while the needle is in sector~II sends the signal that opens the exit. The chain combines access dependencies and reuse of earlier information. Its final escape check is distinct from an intermediate device changing state.

\pipar{Evaluated inventory.}
\textit{Satellite} supplies the System~1 puzzle trials; \textit{Button World} and \textit{Wizard's Study} supply the System~2 scenario trials. The latter two emphasize long-term memory and instruction vagueness, respectively. These descriptions do not assign every constituent puzzle exclusively to one axis. The real-robot \textit{Dispatch Bay} task appears in \cref{supp:real-puzzle}.

\pipar{Executable specification.}
RED's scene-bundle implementation stores a goal and subtasks in \texttt{task\_spec.json}. Each subtask specifies its identifier, manipulation or navigation kind, instruction, station pose, readiness conditions, completion conditions, and reference intervention. A station is a base pose $(x,y,\theta)$ in the scene frame. Conditions test a puzzle stage or compare a named measurement with a threshold. The reference can place task bodies, wait for settling, or explicitly force completion. Forced reference transitions are recorded separately from completion achieved by learned control.

\pipar{Visual and physical consistency.}
A manipulable object or physical task surface uses the same geometry for rendering and collision. A dynamic object's shared geometry sits under its rigid-body parent. Startup validation rejects scenes that violate this contract. The launcher enables PhysX Fabric~\cite{nvidiaisaacsim62physics} and the Fabric scene delegate and disables physics-to-USD pose writes. A startup probe moves a task body, compares its PhysX and Fabric poses, restores it, and rejects disagreement above 2\,mm. Task diagnostics use the active render pose after synchronization, so a hidden collider moving without the visible object cannot establish success.


\subsection{Human-evaluation method}
\label{supp:human}
We use six separate 1--5 Likert ratings~\cite{likert1932technique} with the definitions in \cref{sec:difficulty-axes}. Higher scores denote greater difficulty on that axis. The axes describe retention and reuse of information, availability of instructions and clues, reasoning and prerequisite planning, resistance to exhaustive trial, control precision, and environmental change. They are not computed from model success.

\begin{figure*}[p]
    \begin{minipage}[t][0.995\textheight][t]{\linewidth}
    \centering
    \begin{subfigure}[t]{0.85\linewidth}
        \centering
        \includegraphics[width=\linewidth]{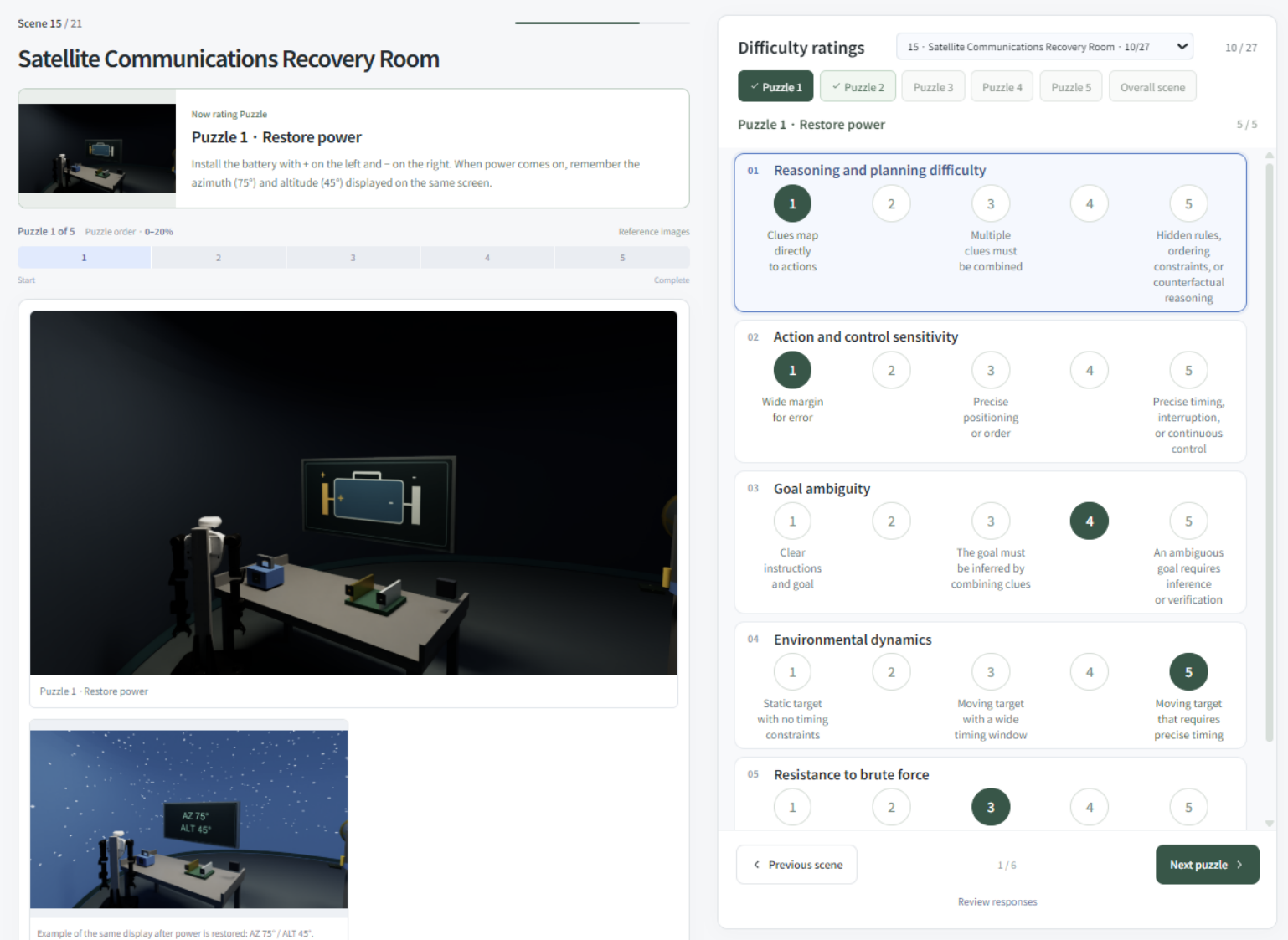}
        \caption{Participant rating interface.}
    \end{subfigure}

    \vspace{5pt}
    \begin{subfigure}[t]{0.85\linewidth}
        \centering
        \includegraphics[width=\linewidth]{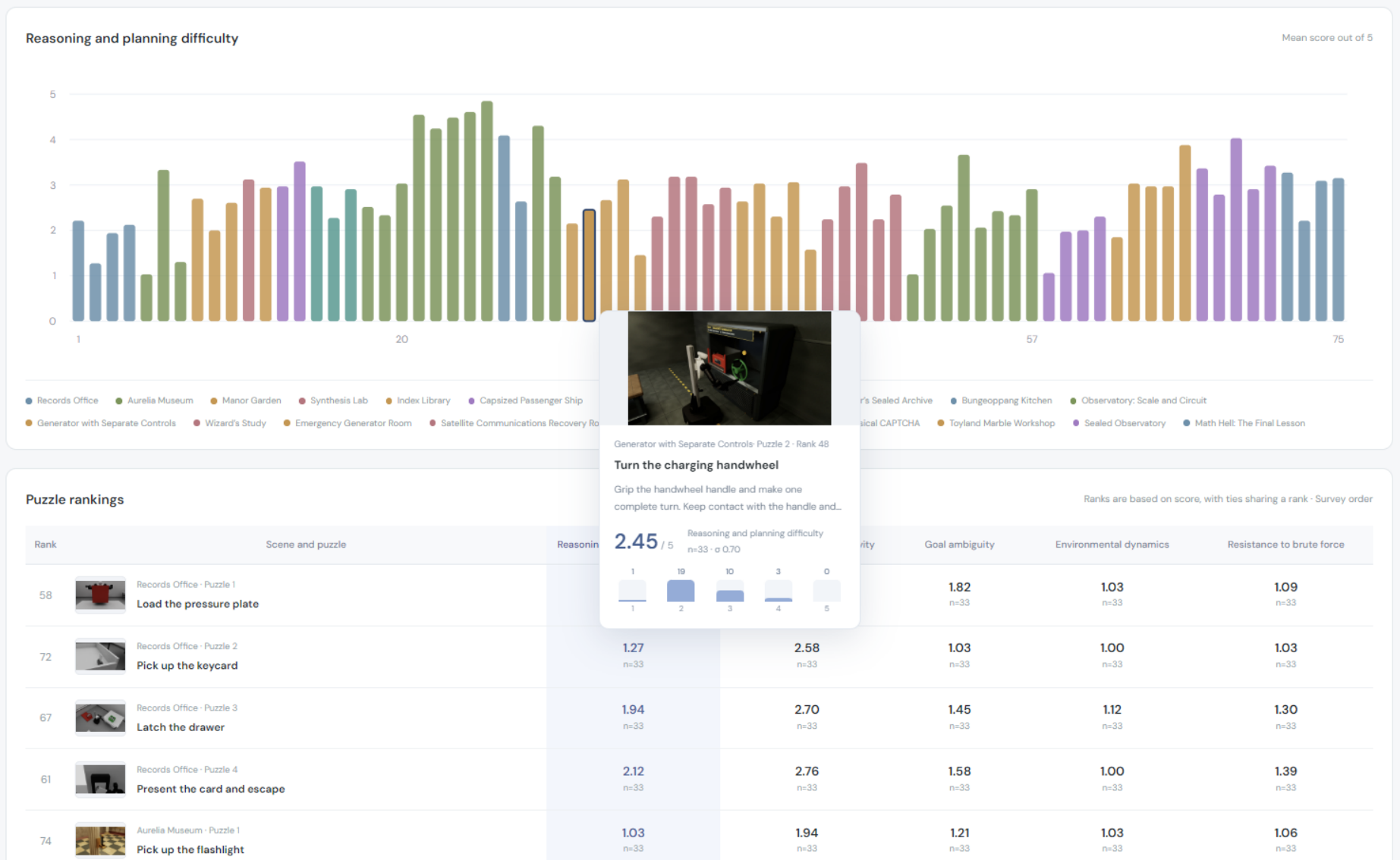}
        \caption{Difficulty analysis dashboard.}
    \end{subfigure}
    \caption{\textbf{Puzzle difficulty survey and analysis interface.}
    (a) The participant screenshot shows instructions and reference images for the first puzzle from Satellite scenario alongside five-point rating items with anchors at 1, 3 and 5.
    (b) The dashboard screenshot shows mean reasoning and planning difficulty in survey order,
    with ratings by axis and the score distribution for a selected puzzle.}
    \label{fig:supp-survey-interface}
    \end{minipage}
\end{figure*}

\pipar{Operators and survey raters.}
Five operators who solved scenarios by teleoperation rated 14 scenarios. Each scenario received two to five operator ratings, giving 50 ratings per axis. These are scenario-level judgments. The survey group contains 20 raters who watch puzzle clips, with full-scenario clips for long-term memory. The survey unit is thus a puzzle for the other axes and a scenario for long-term memory. Keeping the groups separate preserves the distinction between experienced physical difficulty and difficulty inferred from video.
\Cref{fig:supp-survey-interface} shows the participant rating interface and the difficulty analysis dashboard.

\pipar{Aggregation.}
The operator column of \cref{tab:human-eval} pools the 50 raw scores per axis and reports their mean and sample standard deviation without correcting individual scoring tendencies. Because scenarios receive different numbers of ratings, the pooled mean weights ratings equally rather than scenarios equally. Its standard deviation combines differences between scenarios and disagreement between operators; it is not a confidence interval or an agreement statistic. Operator and survey means also have different evaluation units, limiting direct interpretation of their difference.

\pipar{Agent judges.}
The agent survey uses Luna~6~\cite{openai2026gpt6luna}, Astra~6~\cite{openai2026gpt6astra}, Sol~6.1~\cite{openai2026gpt61sol}, and Terra~6.1~\cite{openai2026gpt61terra} with the same axis definitions, Likert items, and source clips as the survey raters. Agent scores remain separate and do not define difficulty levels. This avoids defining the benchmark axes through the model family later evaluated for task performance.

\pipar{Difficulty rankings.}
\Cref{tab:supp-difficulty-rankings} compares the highest-ranked puzzles and scenarios across the three evaluation groups.

\begin{table*}[p]
\begin{minipage}[t][0.995\textheight][t]{\linewidth}
\pitable
\setlength{\tabcolsep}{2.4pt}
\setlength{\arrayrulewidth}{0.3pt}
\renewcommand{\arraystretch}{1.08}
\caption{\textbf{Top-five difficulty rankings by criterion.}
For each axis, we list the five highest-ranked puzzles or scenarios for the operators, human survey raters, and agent judges. Survey and Agent entries are ordered by the mean of available 1--5 ratings for each item, where higher scores indicate greater difficulty and ties follow survey order.
A dash in the Puzzle column denotes a scenario-level entry. Reasoning and planning is shown at both levels.
Bold marks entries that appear in all three top-five lists for the same axis.}
\label{tab:supp-difficulty-rankings}
\begin{tabular*}{\linewidth}{@{\extracolsep{\fill}}>{\raggedright\arraybackslash}p{0.144\linewidth}c >{\raggedright\arraybackslash}p{0.162\linewidth}c >{\raggedright\arraybackslash}p{0.162\linewidth}cc >{\raggedright\arraybackslash}p{0.162\linewidth}cc@{}}
\toprule
\rowcolor{piPaper}
& & \multicolumn{5}{c}{\textbf{Human}} & \multicolumn{3}{c}{} \\
\rowcolor{piPaper}
& & \multicolumn{2}{c}{\textbf{Operator}} & \multicolumn{3}{c}{\textbf{Survey}} & \multicolumn{3}{c}{\textbf{Agent}} \\
\cmidrule(lr){3-4}\cmidrule(lr){5-7}\cmidrule(lr){8-10}
\rowcolor{piPaper}
\textbf{Difficulty Axis} & \textbf{Rank} & \textbf{Scenario} & \textbf{Puzzle} & \textbf{Scenario} & \textbf{Puzzle} & \shortstack{\textbf{Mean}\\\textbf{score}} & \textbf{Scenario} & \textbf{Puzzle} & \shortstack{\textbf{Mean}\\\textbf{score}} \\
\midrule
\arrayrulecolor{piGrid}
\multirow[t]{5}{=}{\raggedright \textbf{Action and control sensitivity}\par \textcolor{piSub}{(Puzzle)}} & 1 & Satellite Recovery & P1 & Synthesis Lab & P1 & 3.75 & Generator Controls & P4 & 5.00 \\
\cline{2-10}
 & 2 & Satellite Recovery & P4 & Bungeoppang Kitchen & P1 & 3.67 & Generator Controls & P2 & 4.97 \\
\cline{2-10}
 & 3 & Satellite Recovery & P2 & Generator Controls & P4 & 3.67 & Generator Controls & P3 & 4.83 \\
\cline{2-10}
 & 4 & Math Hell & P4 & Button World & P4 & 3.33 & Marble Workshop & P4 & 4.73 \\
\cline{2-10}
 & 5 & Synthesis Lab & P1 & Marble Workshop & P4 & 3.33 & Wizard's Study & P5 & 4.63 \\
\arrayrulecolor{piHair}\specialrule{0.4pt}{0.35ex}{0.35ex}\arrayrulecolor{piGrid}
\multirow[t]{5}{=}{\raggedright \textbf{Environmental dynamics}\par \textcolor{piSub}{(Puzzle)}} & 1 & Satellite Recovery & P5 & Satellite Recovery & P5 & 4.33 & \textbf{Generator Controls} & \textbf{P4} & 4.80 \\
\cline{2-10}
 & 2 & Wizard's Study & P4 & Bungeoppang Kitchen & P1 & 3.67 & \textbf{Wizard's Study} & \textbf{P5} & 4.40 \\
\cline{2-10}
 & 3 & \textbf{Wizard's Study} & \textbf{P5} & \textbf{Generator Controls} & \textbf{P4} & 3.67 & Manor Garden & P3 & 3.80 \\
\cline{2-10}
 & 4 & \textbf{Generator Controls} & \textbf{P4} & \textbf{Wizard's Study} & \textbf{P5} & 3.33 & Manor Garden & P1 & 3.77 \\
\cline{2-10}
 & 5 & Marble Workshop & P1 & Flood Recovery & P1 & 3.00 & Sealed Observatory & P5 & 3.73 \\
\arrayrulecolor{piHair}\specialrule{0.4pt}{0.35ex}{0.35ex}\arrayrulecolor{piGrid}
\multirow[t]{5}{=}{\raggedright \textbf{Reasoning and planning}\par \textcolor{piSub}{(Puzzle)}} & 1 & Math Hell & P1 & Sealed Observatory & P3 & 4.00 & Sealed Archive & P5 & 4.97 \\
\cline{2-10}
 & 2 & Math Hell & P4 & Power Plant & P3 & 3.75 & Sealed Archive & P4 & 4.73 \\
\cline{2-10}
 & 3 & Archive 1 & P2 & Sealed Archive & P5 & 3.67 & Sealed Archive & P1 & 4.67 \\
\cline{2-10}
 & 4 & Archive 2 & P1 & Scale Observatory & P1 & 3.67 & Sealed Archive & P3 & 4.60 \\
\cline{2-10}
 & 5 & Wizard's Study & P3 & Scale Observatory & P2 & 3.67 & Sealed Archive & P2 & 4.37 \\
\arrayrulecolor{piHair}\specialrule{0.4pt}{0.35ex}{0.35ex}\arrayrulecolor{piGrid}
\multirow[t]{5}{=}{\raggedright \textbf{Goal or instruction ambiguity}\par \textcolor{piSub}{(Puzzle)}} & 1 & Satellite Recovery & P3 & Capsized Ship & P1 & 4.33 & Sealed Archive & P3 & 3.20 \\
\cline{2-10}
 & 2 & Wizard's Study & P2 & Wizard's Study & P4 & 4.33 & Sealed Archive & P5 & 3.00 \\
\cline{2-10}
 & 3 & Wizard's Study & P3 & Satellite Recovery & P3 & 4.00 & Sealed Archive & P2 & 2.90 \\
\cline{2-10}
 & 4 & Marble Workshop & P1 & Scale Observatory & P2 & 3.67 & Sealed Archive & P4 & 2.90 \\
\cline{2-10}
 & 5 & Archive 2 & P1 & Satellite Recovery & P2 & 3.50 & Sealed Observatory & P3 & 2.90 \\
\arrayrulecolor{piHair}\specialrule{0.4pt}{0.35ex}{0.35ex}\arrayrulecolor{piGrid}
\multirow[t]{5}{=}{\raggedright \textbf{Resistance to brute force}\par \textcolor{piSub}{(Puzzle)}} & 1 & Satellite Recovery & P2 & Bungeoppang Kitchen & P1 & 4.33 & Bungeoppang Kitchen & P1 & 4.17 \\
\cline{2-10}
 & 2 & Satellite Recovery & P3 & Synthesis Lab & P1 & 4.25 & Manor Garden & P1 & 3.80 \\
\cline{2-10}
 & 3 & Math Hell & P1 & Capsized Ship & P1 & 3.33 & Aurelia Museum & P2 & 3.73 \\
\cline{2-10}
 & 4 & Synthesis Lab & P1 & Marble Workshop & P4 & 3.00 & Manor Garden & P3 & 3.43 \\
\cline{2-10}
 & 5 & Archive 1 & P2 & Capsized Ship & P2 & 2.67 & Sealed Archive & P4 & 3.43 \\
\arrayrulecolor{piHair}\specialrule{0.4pt}{0.35ex}{0.35ex}\arrayrulecolor{piGrid}
\multirow[t]{5}{=}{\raggedright \textbf{Reasoning and planning}\par \textcolor{piSub}{(Scenario)}} & 1 & Archive 1 & \textemdash{} & Power Plant & \textemdash{} & 4.00 & Sealed Archive & \textemdash{} & 5.00 \\
\cline{2-10}
 & 2 & Emergency Generator & \textemdash{} & Satellite Recovery & \textemdash{} & 4.00 & Scale Observatory & \textemdash{} & 4.27 \\
\cline{2-10}
 & 3 & Satellite Recovery & \textemdash{} & Marble Workshop & \textemdash{} & 4.00 & Bungeoppang Kitchen & \textemdash{} & 4.23 \\
\cline{2-10}
 & 4 & Math Hell & \textemdash{} & \textbf{Sealed Observatory} & \textemdash{} & 4.00 & \textbf{Sealed Observatory} & \textemdash{} & 4.03 \\
\cline{2-10}
 & 5 & \textbf{Sealed Observatory} & \textemdash{} & Capsized Ship & \textemdash{} & 3.67 & Marble Workshop & \textemdash{} & 3.93 \\
\arrayrulecolor{piHair}\specialrule{0.4pt}{0.35ex}{0.35ex}\arrayrulecolor{piGrid}
\multirow[t]{5}{=}{\raggedright \textbf{Long-term memory}\par \textcolor{piSub}{(Scenario)}} & 1 & Flood Recovery & \textemdash{} & \textbf{Satellite Recovery} & \textemdash{} & 4.00 & Sealed Archive & \textemdash{} & 4.93 \\
\cline{2-10}
 & 2 & Button World & \textemdash{} & \textbf{Sealed Observatory} & \textemdash{} & 4.00 & \textbf{Sealed Observatory} & \textemdash{} & 4.07 \\
\cline{2-10}
 & 3 & \textbf{Satellite Recovery} & \textemdash{} & Flood Recovery & \textemdash{} & 3.67 & Wizard's Study & \textemdash{} & 4.03 \\
\cline{2-10}
 & 4 & Math Hell & \textemdash{} & Power Plant & \textemdash{} & 3.33 & \textbf{Satellite Recovery} & \textemdash{} & 4.03 \\
\cline{2-10}
 & 5 & \textbf{Sealed Observatory} & \textemdash{} & Sealed Archive & \textemdash{} & 3.33 & Bungeoppang Kitchen & \textemdash{} & 3.97 \\
\arrayrulecolor{piInk}
\bottomrule
\end{tabular*}
\end{minipage}
\end{table*}


\subsubsection{Agent Judge survey generation prompt}
\label{supp:agent-judge-survey-generation-prompt}
The following prompt organized the persona-conditioned Luna~6~\cite{openai2026gpt6luna} survey runs.
It is lightly copyedited for grammar and readability.

\clearpage

\begin{promptbox}[Prompt: Persona-conditioned survey-agent generation]
Generate more than 100 diverse fictional profiles for survey agents. Include
robotics experts who understand what robots can and cannot do, as well as people
with no prior exposure to robotics or vision-language-action (VLA) models. Vary
occupations, ages, genders, life experiences, backgrounds, and cognitive abilities.

Save the profiles in a separate directory. One approach is to define reusable
profile attributes for occupation, gender, cognitive ability, personality, skills,
educational attainment, childhood schooling, and family background. Combine these
attributes to form individual profiles, and add other traits to broaden the range
of possible profiles.

Assign one profile to each of 15 Luna, 5 Terra, 5 Sol, 5 Astra agents and have them complete the survey.
Report the results and make it possible to compare the persona-conditioned agents
with an AI baseline without assigned personas.
\end{promptbox}

\subsection{System~1 agent training recipe}
\label{supp:training}

Demonstrations are recorded with LeRobot~\cite{cadene2026lerobot} through the FFW-SG2 interface. Each training example pairs camera observations and robot state with an action and a language instruction. Reproducing the data conversion requires a puzzle and source trajectory identifier for each segment. The simulation and real-robot studies use separate demonstration collections.

\pipar{Recipe details.}
A checkpoint recipe identifies the dataset revision and episodes, camera and state inputs, action format, and normalization. It specifies the optimizer, schedule, batch size, trainable parameters, seed, and training step. The evaluation configuration specifies the action chunk length, control rate, and replanning interval.


\subsection{System~2 agent given prompt}
\label{supp:prompt}

In the scenario and target-puzzle campaigns described here, the participant receives a goal, instructions for the episode command client, and the current full-size head image. Both conditions use medium participant reasoning effort. The instructions allow one robot command per turn and direct the participant to inspect the latest image before acting. The participant uses visible cues and prior public replies to infer progress. The prompt withholds the action catalogue, solution order, and internal completion flags.

\pipar{Scenario trials.}
The goal is to leave the room within 30 simulated minutes. The prompt describes pixel navigation using the latest full-size head image, one manipulation request in ordinary language, head adjustment, and base rotation. Earlier images and filmstrips are available for context. The participant may consult the robot interface sheet and status through the episode client.

\pipar{Target-puzzle trials.}
The harness restores the prerequisite state, verifies placement at a designated station, and delivers prior participant-visible commands, replies, and images before handing over control with a live head image. The prompt names the target by number and sets a 10-minute simulated budget. The participant can adjust the head or request one manipulation. The target's native completion flag ends a successful trial.

\pipar{Feedback.}
After execution, the client delivers frames in time order, sampled once per simulated second and grouped into filmstrips of up to 16 frames, followed by the current full-size image. A refusal returns its reason and the current image. The prompt tells the participant to stop sending commands when the client reports that the episode has ended.

\subsection{Game-Master Agent}
\label{supp:game-master}

Native simulator state determines puzzle completion and escape. These campaigns use GPT-6.2 Sol~\cite{openai2026gpt62astrasol} at high reasoning effort as the GM. It receives each participant command, the referenced head image, and privileged state, including robot pose, held objects, and door state. It queries the relevant tool, then issues one acceptance or refusal. The harness directly handles enabled head and base rotations.

\pipar{Navigation.}
The pixel must refer to the latest full-size head image. A deterministic tool projects it to the floor. For a click on a wall or object, it searches back from the surface for a floor position along the ray where the robot fits. It checks the footprint and a route from the live pose. The GM uses the resulting point and route verdict.

\pipar{Manipulation.}
The GM queries the live action catalogue on every request, including repeats. It first checks that the command specifies one manipulation. For example, ``turn the knob and push the door'' requests two actions and is refused. A coordinated operation qualifies when the participant specifies all its targets and the catalogue provides one matching action. The GM matches the requested object, location, and effect, treating equivalent phrasings alike. A singular reference that fits two visible buttons is ambiguous. A specified placement must match the action's destination.

\pipar{Execution and refusals.}
For a matched action, the catalogue checks prerequisites such as whether the required object is held, then tests whether the robot can align along a route of at most two metres. Both checks must pass before the reference executor attempts the action. The GM reports one refusal reason, distinguishing an ambiguous request, an unsupported action, an unmet prerequisite, and an infeasible route. The prompt supplies a casebook of precedents and scenario-specific action annotations for these decisions.

\pipar{Participant feedback.}
The participant receives the action outcome or a single refusal reason. Navigation uses the tool's neutral reason. Manipulation uses prescribed wording. The prompt limits replies to ``only what a real robot would also perceive or know about itself'' and adds ``No example instructions, no suggested phrasings.'' The GM withholds hidden action identifiers, coordinates, and puzzle logic. In a dead end, the prompt directs the GM to continue judging requests until the harness ends the trial.

\pipar{Clock and scoring.}
Before execution, the simulator advances by the measured participant deliberation time with the robot held. Execution also consumes the budget. GM adjudication and harness overhead are excluded. Logs link each request, decision, public reply, and outcome and distinguish timeouts, native failures, and technical interruptions.

\section{Customization}
\label{supp:customization}

RoboEscape provides modularized interface, environments, and simplified framework RoboEscape Dojo (RED), for train, evaluate, deploy your own hardware, and generate your own scenes.
RED separates scene semantics, robot communication, and model execution. An extension changes one component while preserving the interfaces used for recording and evaluation. Interface compatibility must be followed by validation in the new configuration.

As refer to session 9, we plan to release the code after the paper is accepted.

\subsection{RoboEscape: Code structure}
\label{supp:code}

We organized 5 initial packages to manage all the codes.
\begin{itemize}
    \item \texttt{roboescape-core}: Common interface.
    \item \texttt{roboescape-ros}: Integrated ROS~2~\cite{doi:10.1126/scirobotics.abm6074} interface provider.
    \item \texttt{roboescape-isaac}: Isaac Sim~\cite{nvidia2026isaacsim62} packages.
    \item \texttt{roboescape-unreal}: Unreal Engine~\cite{epicunrealengine} packages (experimental).
    \item \texttt{roboescape-dojo}: RED. Application tool for launching all things (real/sim data collection, system~1 VLA training, online/offline evaluation, scene generation).
\end{itemize}

Each package is initialized with uv~\cite{astraluv}, and the root repository contains all the packages. We wrote \textit{pyproject.toml} to selectively install packages with independent environments, and provided an integrated Docker Compose~\cite{dockercompose} configuration (\textit{docker-compose.yaml}).
Eventually we will expand envs to Unreal, MuJoCo~\cite{todorov2012mujoco}, or other simulators, using \texttt{lerobot-env}~\cite{cadene2026lerobot}.



\subsection{Create new scenes}
\label{supp:maps}
Creating scenes can be decomposed as 4 steps:
1. Brainstorm the puzzles and steps, and make them concrete.
2. Obtain assets (search, create, or generate).
3. Set entire theme by unifying each designs.
4. Verify map by operating platforms on the map.

RED provides a scene-authoring skill that users can apply at each step. A skill-guided agent can author the entire scene directly. In the SceneSmith-assisted workflow, SceneSmith~\cite{pfaff2026scenesmith} generates the room and its furniture, and the skill-guided agent adds the puzzle objects and clues.
Eventually we will provide integrated UI to apply both. We are developing the tools now.

We don't force you to create your own scenes using this tool. We wrapped all our environments using \texttt{lerobot-env}~\cite{cadene2026lerobot}, and you can bring your own complete scenes by wrapping your scenes on this type.

An Isaac Lab scene bundle includes a USD stage and a \texttt{scene/task\_spec.json} file. The example below shows one abbreviated entry from the generator-room bundle's \texttt{subtasks} array, including its language instruction, robot station $(x,y,\mathrm{yaw})$, and completion condition.
\par\noindent\begin{minipage}{\linewidth}
\begin{lstlisting}[style=supplementcode,language=JSON,
  caption={A subtask from the generator-room bundle.},
  label={lst:generator-room-subtask}]
{
  "id": "insert_module",
  "kind": "manipulation",
  "instruction": "Insert the power module.",
  "station": [-1.76, 0.1, 3.1415927],
  "done": [{"stage_at_least": 2}]
}
\end{lstlisting}
\end{minipage}\par
With the bundle installed and ROS~2 sourced, pass the bundle directory name to \texttt{--scene}. Set \texttt{GPU} to the GPU selected for the run.
\par\noindent\begin{minipage}{\linewidth}
\begin{lstlisting}[style=supplementcode,language=bash,
  caption={Launching the generator-room bundle.},
  label={lst:generator-room-launch}]
roboescape env --gpu "$GPU" --camera \
  --robot ffw_sg2 \
  --scene emergency_generator_room
\end{lstlisting}
\end{minipage}\par




\subsection{Bring your own hardware}
\label{supp:hardware}


We use the ROBOTIS AI Worker (FFW-SG2)~\cite{robotisffwsg2} as the primary robot in RoboEscape. It has two seven-joint arms with grippers, a vertical lift, and a wheeled base. The head camera provides a view of the workspace, while the wrist cameras provide close up views of objects during manipulation tasks. The FFW-SG2 adapter supplies observations and accepts actions through the LeRobot~\cite{cadene2026lerobot} robot interface. It reads joint states and camera images and sends joint targets and base velocity commands over ROS~2~\cite{doi:10.1126/scirobotics.abm6074}. The physical robot and its Isaac Sim~\cite{nvidia2026isaacsim62} counterpart expose the same interface, so we use the same code for teleoperation, recording, and policy rollout on both.

RED also supports the Unitree G1 humanoid~\cite{unitreeg1}. We used NVIDIA’s GR00T Decoupled Whole-Body Control (WBC) stack~\cite{nvidiagrootwbc} to control G1. A lower body controller trained with reinforcement learning (RL) handles locomotion, while an inverse kinematics solver tracks the operator’s upper body targets.

\begin{figure}[h]
    \centering
    \includegraphics[width=\linewidth]{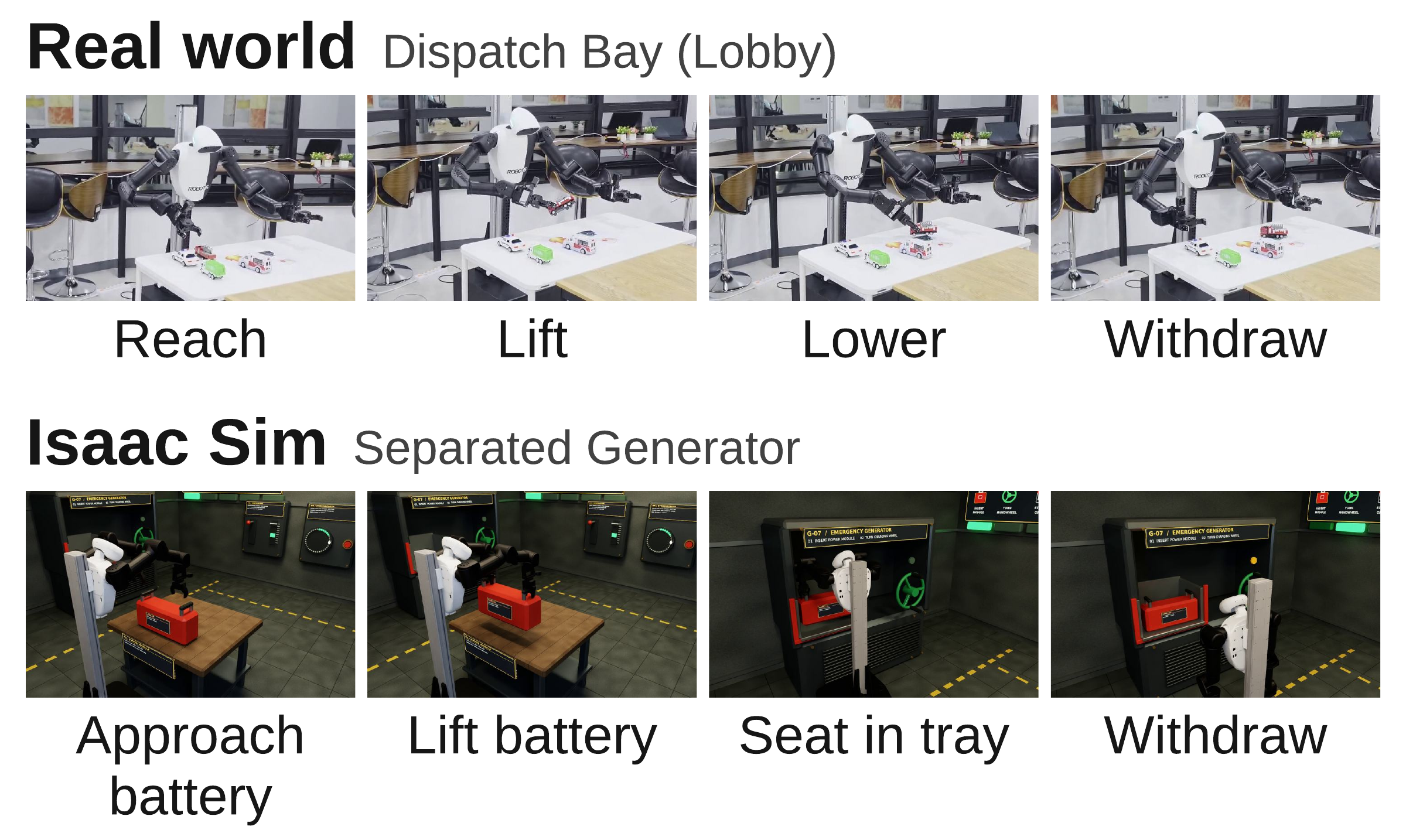}
    \caption{\textbf{FFW-SG2.} The robot repositions a toy vehicle in the real world (\textit{Dispatch Bay}, top) and places a battery in Isaac Sim (Separated Generator, bottom). Both use the same LeRobot interface.}
    \label{fig:sup_10_3_sg2}
\end{figure}

\begin{figure}[h]
    \centering
    \includegraphics[width=\linewidth]{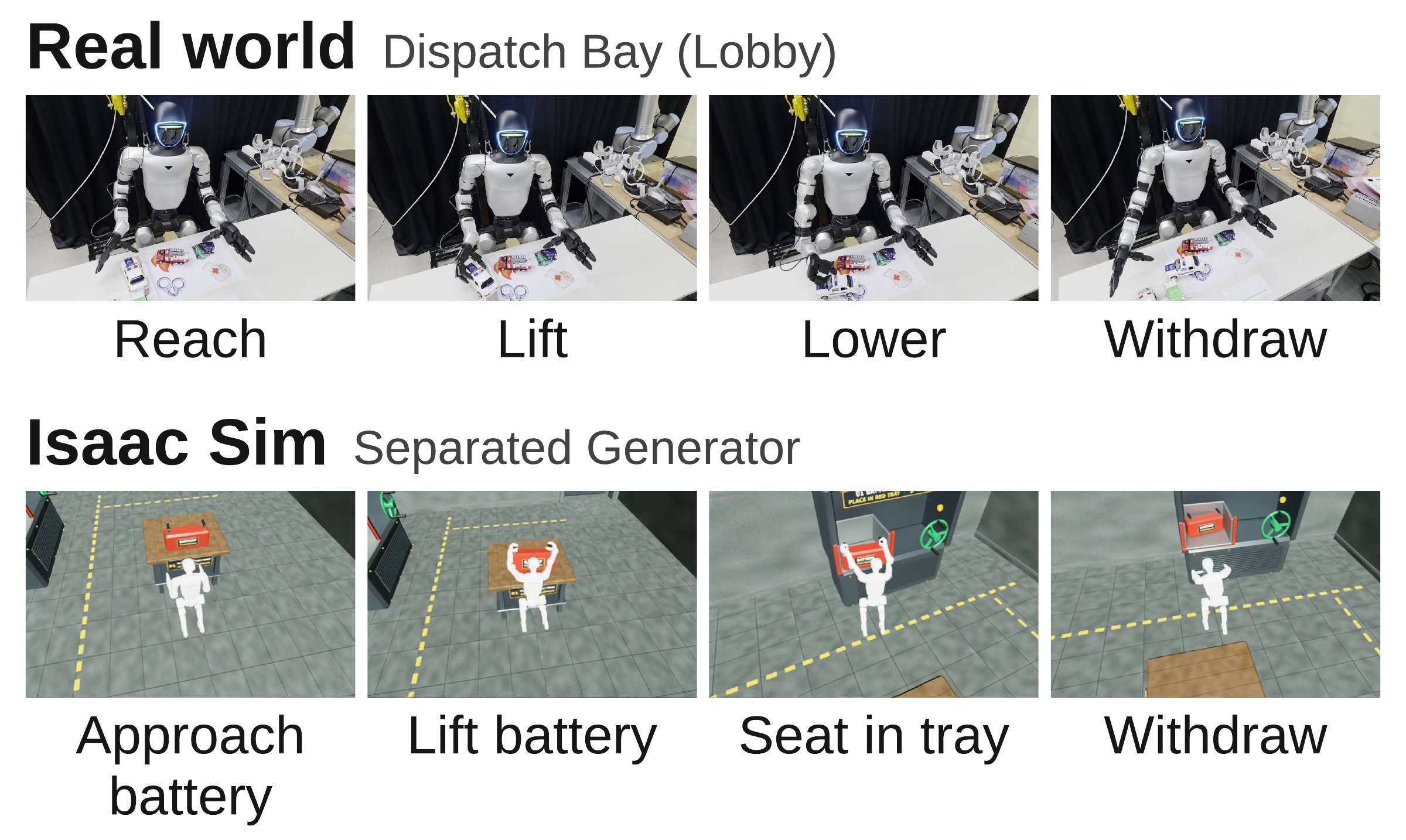}
    \caption{\textbf{Unitree G1.} The robot repositions a toy vehicle in the real world (\textit{Dispatch Bay}, top) and places a battery in Isaac Sim (Separated Generator, bottom) using GR00T whole-body control.}
    \label{fig:sup_10_3_g1}
\end{figure}

You can add your own robot to RED through the LeRobot~\cite{cadene2026lerobot} robot interface. The adapter supplies observations and accepts actions according to your robot’s joint names and ordering, units, command semantics, camera configuration and calibration, state freshness checks, and control limits. Because robots differ in morphology, verify that your robot can reach the required objects and perform the intended interactions for each puzzle. Check that the completion criteria still capture the intended task. Figures~\ref{fig:sup_10_3_sg2} and~\ref{fig:sup_10_3_g1} show the FFW-SG2 and Unitree G1, respectively, performing manipulation tasks via teleoperation in the real world and in Isaac Sim using RED.

The same adapter can read a head image and joint positions from either a running ROS~2 robot or its simulator counterpart. Its \texttt{send\_action} method accepts absolute position targets using the keys in \texttt{action\_features}.
\par\noindent\begin{minipage}{\linewidth}
\begin{lstlisting}[style=supplementcode,language=Python,
  caption={Reading FFW-SG2 observations.},
  label={lst:ffw-sg2-observation}]
from roboescape.ros.ffw_sg2 import (
    FfwSg2, FfwSg2Config,
)

with FfwSg2(FfwSg2Config(id="ffw_sg2")) as robot:
    observation = robot.get_observation()
    head_rgb = observation["head"]
    joint_positions = {
        key: observation[key]
        for key in robot.action_features
    }
\end{lstlisting}
\end{minipage}\par

\subsection{Train your own model}
\label{supp:own-model}

RED provides recording and training commands through LeRobot. Set \texttt{DATASET} to a dataset identifier of the form \texttt{user/name}. With the FFW-SG2 and Quest input source running, record demonstrations and train the repository's example \texttt{simple\_mlp} policy on joint-state observations.

\par\noindent\begin{minipage}{\linewidth}
\begin{lstlisting}[style=supplementcode,language=bash,
  caption={Recording demonstrations and training a policy.},
  label={lst:record-and-train}]
roboescape record --robot.type=ffw_sg2 \
  --teleop.type=ffw_sg2_quest \
  --dataset.repo_id="$DATASET" \
  --dataset.root=data/tray_demos \
  --dataset.single_task="Place the cube in a tray" \
  --dataset.num_episodes=5 \
  --dataset.push_to_hub=false

roboescape train --plugin \
  examples/custom_policy/simple_mlp \
  --dataset.repo_id="$DATASET" \
  --dataset.root=data/tray_demos \
  --policy.type=simple_mlp \
  --policy.push_to_hub=false \
  --output_dir=outputs/simple_mlp --steps=2000
\end{lstlisting}
\end{minipage}\par


\texttt{roboescape train} forwards the dataset and policy configuration to LeRobot~\cite{cadene2026lerobot}. Keep the training configuration alongside the checkpoint. To roll out the trained policy through the same robot adapter, pass the checkpoint directory with \texttt{--policy.path} and reuse the same \texttt{--plugin} argument to register \texttt{simple\_mlp}.

For benchmark evaluation, pair a learned executor with reference planning and use the navigation assistance specified by the evaluation protocol. Pair a learned planner with reference execution. Evaluate each module in isolation before evaluating them together. Keep task instances, resets, observations, budgets, and success checks fixed within each comparison.

\section{Integrating Real Robots and Simulation}
\label{supp:real}
We first present a successful real-world deployment in which we used RED to record operator demonstrations, fine-tune a policy, and run it on the ROBOTIS FFW-BG2. Using the \textit{dispatch bay} puzzle from \textit{Lobby} scenario, we test whether the policy can solve the puzzle.

We then construct a digital twin of the physical workspace using the scene generation tools introduced in this paper. This prepares a controlled, repeatable setting for future evaluation of policies trained on real demonstrations in simulated environments. RED's shared robot interface lets us reuse most of the policy execution pipeline, reducing the effort needed to connect these policies to the simulated workspace. Real2Sim experiments have not yet been conducted.


\subsection{Real-world experiment}
\label{supp:real-puzzle}
\begin{figure}[h]
    \centering
    \includegraphics[width=\linewidth]{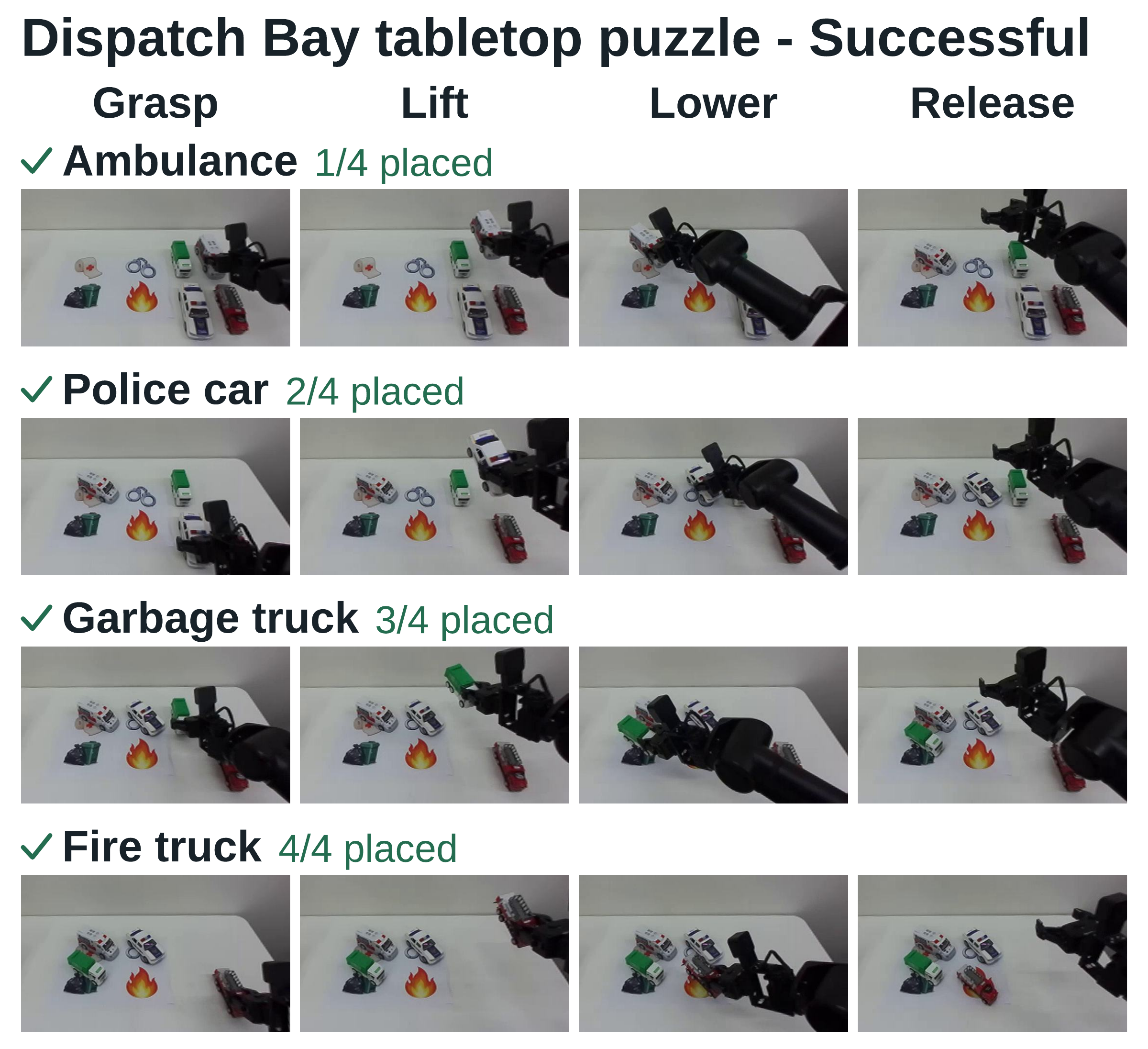}
    \caption{\textbf{Successful real-world rollout on \textit{dispatch bay} puzzle from \textit{Lobby} scenario using $\pi_{0.5}$ fine-tuned on demonstrations collected with RED.} Each row shows the robot placing one vehicle on its matching icon.}
    \label{fig:sup_11_1_rollout}
\end{figure}

\begin{figure}[h]
    \centering
    \includegraphics[width=\linewidth]{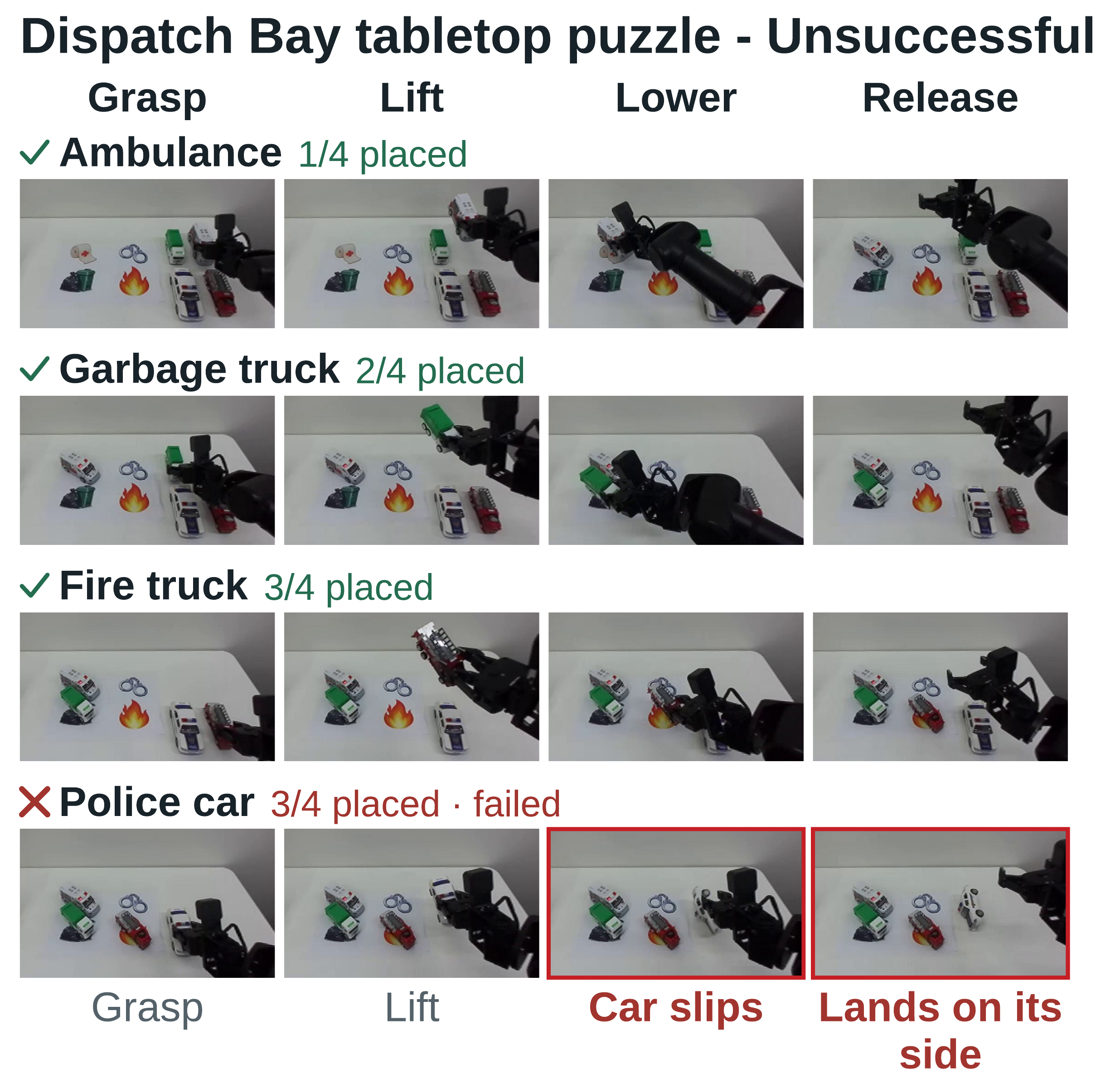}
    \caption{\textbf{Unsuccessful real-world rollout in \textit{dispatch bay} puzzle from \textit{Lobby} scenario using $\pi_{0.5}$ fine-tuned on demonstrations collected with RED.} The robot places three vehicles on their matching icons. In the final row, the police car slips from the gripper during lifting and lands on its side. It fails to recover within the time limits.}
    \label{fig:sup_11_1_rollout_fail}
\end{figure}

We use the \textit{dispatch bay} puzzle from \textit{Lobby} scenario to demonstrate usage of RED to perform data collection, policy fine-tuning, and execution on a real robot. The task includes puzzles involving a police car, a fire truck, a garbage truck, and an ambulance. The operator picks up one vehicle at a time and places it on the image that corresponds to its role. Using RED, an operator recorded 30 successful demonstrations, which we stored as a LeRobot~\cite{cadene2026lerobot} dataset and used to fine tune $\pi_{0.5}$~\cite{pi2025pi05}. After fine-tuning, the policy completed the full scenario in 17 out of 25 trials, achieving a success rate of 68\% in the real world deployment. Figure~\ref{fig:sup_11_1_rollout} shows a successful rollout in which $\pi_{0.5}$ completed the puzzle, while Figure~\ref{fig:sup_11_1_rollout_fail} shows a failure case in which $\pi_{0.5}$ failed to complete the task.

\subsection{Constructing a Digital Twin for Real2Sim}
\label{supp:real2sim}
\begin{figure*}[h]
    \centering
    \includegraphics[width=\linewidth]{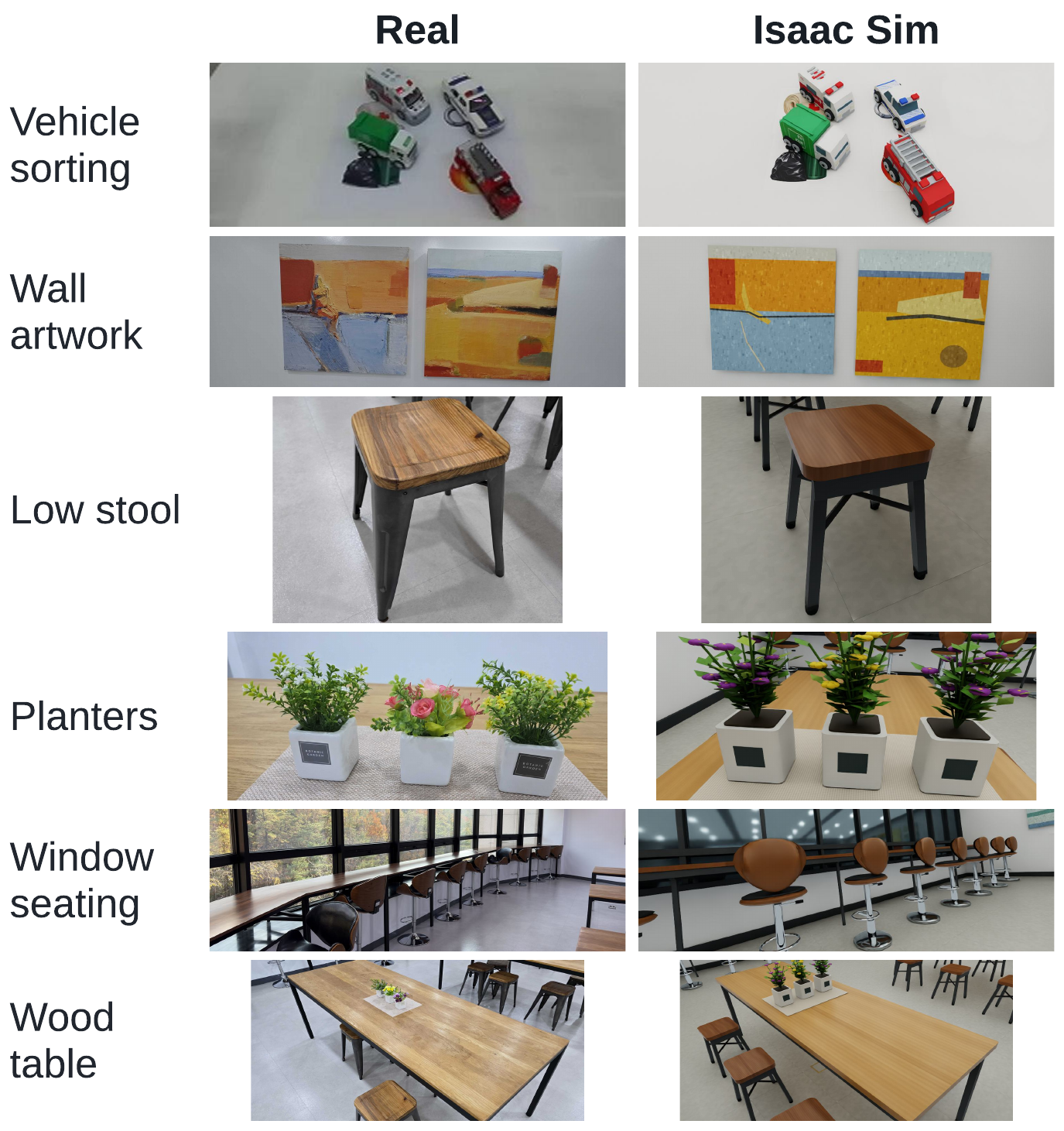}
    \caption{\textbf{Real and simulated views of \textit{Lobby}.} Real images (left) are paired with Isaac Sim renders (right) from approximately matched viewpoints. The top row shows the completed vehicle-sorting arrangement from the robot’s head camera. The remaining rows compare wall artwork, a low stool, tabletop planters, window seating, and a wooden table.}
    \label{fig:dispatch-real2sim}
\end{figure*}

We constructed a digital twin of the physical workspace using the scene generation pipeline introduced in this paper. We aimed to match the layout, object sizes, and lighting as closely as possible. \cref{fig:dispatch-real2sim} shows the physical workspace and its digital twin of \textit{Lobby} scenario side by side.

RED's shared robot interface provides camera images and joint states and accepts commands in both settings. This lets us reuse most of the policy execution pipeline, with small adjustments to the simulated robot and camera configuration. The digital twin is intended to support future evaluation of policies trained on real demonstrations. It could support controlled experiments through systematic, reproducible domain randomization of object positions and lighting, while allowing multiple evaluations to run in parallel. Real2Sim experiments have not yet been conducted.

\begingroup
\providecolor{piInk}{HTML}{1B2A4A}
\providecolor{piSub}{HTML}{55627A}
\providecolor{piHair}{HTML}{D2D9E2}

\newcommand{\REspecScene}[5]{%
  \noindent{\fontsize{11}{12.2}\selectfont\bfseries\color{piInk}#1\par}%
  \vspace{1.8pt}%
  \noindent{\fontsize{9}{10.6}\selectfont #2\par}%
  \vspace{4pt}%
  \noindent\begin{minipage}[t]{.239\linewidth}
    \vspace{0pt}%
    \includegraphics[width=\linewidth,height=72pt,keepaspectratio]{#3}\par
    \vspace{4pt}%
    {\fontsize{8.5}{10.2}\selectfont\raggedright
      \textbf{Escape.} #4\par}
  \end{minipage}\hfill
  \begin{minipage}[t]{.738\linewidth}
    \vspace{0pt}%
    \fontsize{8.5}{10.3}\selectfont
    \setlength{\tabcolsep}{3pt}%
    \renewcommand{\arraystretch}{1.19}%
    \setlength{\heavyrulewidth}{.55pt}%
    \setlength{\lightrulewidth}{.35pt}%
    \arrayrulecolor{piHair}%
    \begin{tabular*}{\linewidth}{@{\extracolsep{\fill}}
      >{\raggedright\arraybackslash}p{.216\linewidth}
      >{\raggedright\arraybackslash}p{.370\linewidth}
      >{\raggedright\arraybackslash}p{.370\linewidth}@{}}
      \toprule
      \textcolor{piInk}{\textbf{Puzzle}} &
      \textcolor{piInk}{\textbf{Interaction}} &
      \textcolor{piInk}{\textbf{Completion condition}} \\
      \midrule
      #5
      \bottomrule
    \end{tabular*}\par
  \end{minipage}\par
  \vspace{11pt}%
}

\newsavebox{\REspecPageBox}
\newcommand{\REspecPage}[1]{%
  \clearpage
  \sbox{\REspecPageBox}{\begin{minipage}{\textwidth}%
    \setlength{\parindent}{0pt}%
    #1%
  \end{minipage}}%
  \typeout{RoboEscape specifications page height:
    \the\dimexpr\ht\REspecPageBox+\dp\REspecPageBox\relax}%
  \ifdim\dimexpr\ht\REspecPageBox+\dp\REspecPageBox\relax>\dimexpr\textheight-8pt\relax
    \PackageError{scene-specifications}{A scene specifications page is overfull}
      {Move a scene to the next specifications page.}%
  \fi
  \twocolumn[{\usebox{\REspecPageBox}}]%
}

\newcommand{\REspecContinued}{%
  \noindent{\small\bfseries\color{piSub}Scenario and Puzzle Specifications (continued)\par}%
  \vspace{10pt}%
}

\REspecPage{%
\section{Scenario and Puzzle Specifications}
\label{supp:scenario-specifications}

Each entry gives a representative scene view, the escape condition, and
the interaction and completion condition for each puzzle.
\par\vspace{9pt}
\REspecScene{Satellite}
  {A three-room communications station links power restoration, telescope alignment, and a timed
transmission.}
  {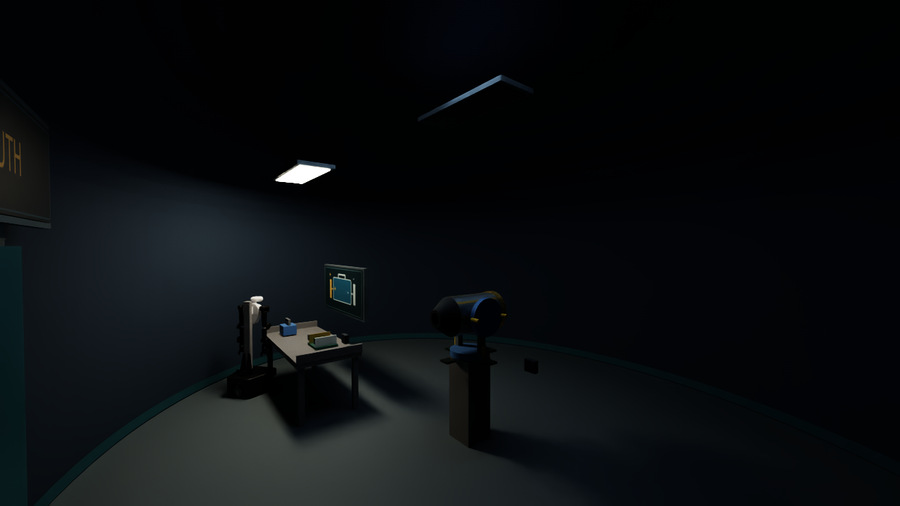}
  {Cross the opened exit and remain in the exterior goal region for 0.2~s.}{
  \textbf{P1.} Power &
  Seat the battery upright, positive terminal left, and release it. &
  Stable for 0.3~s. The display reveals azimuth 75$^\circ$ and altitude 45$^\circ$. \\
  \textbf{P2.} Telescope &
  Set both axes to the displayed angles and release the controls. &
  Both axes settle within 15$^\circ$ of their targets for 0.5~s. \\
  \textbf{P3.} Keypad &
  Reuse the azimuth and altitude as the four-digit code 7545. &
  The complete sequence is accepted. An invalid attempt clears the input. \\
  \textbf{P4.} Carrier levers &
  Move the left lever down and the right lever up at the same time. &
  Both displacements reach 80~mm. The scanner starts and sector II is revealed. \\
  \textbf{P5.} Transmission &
  Press transmit as the scanner enters sector II. &
  The press falls within 24$^\circ$ of 135$^\circ$. An invalid press incurs a 3~s retry delay. \\
}

\REspecScene{Button World}
  {Four rooms increase the number and reach of buttons. The rod introduced in room 3 is reused in room 4.}
  {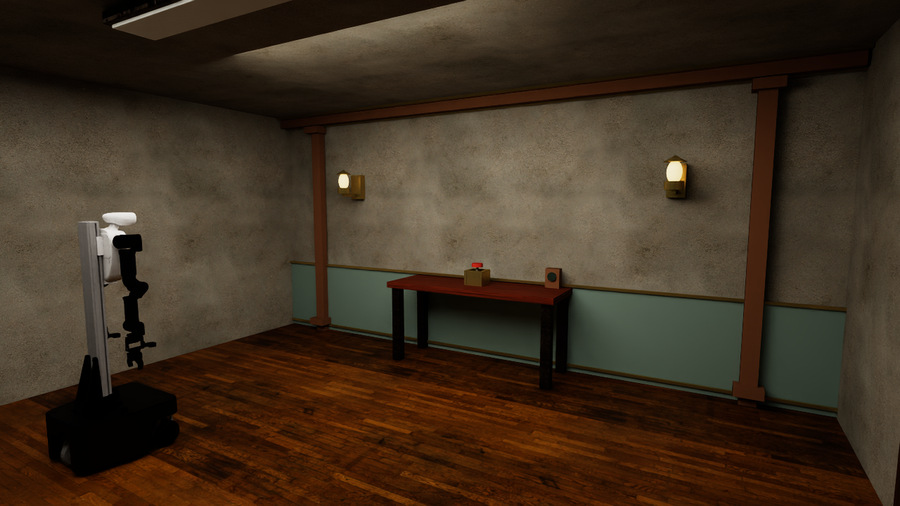}
  {The four solved puzzles release the final door. Drive past the exterior finish line.}{
  \textbf{P1.} Single button &
  Press the red button on the first workbench. &
  A fresh press reaches 25~mm. \\
  \textbf{P2.} Two buttons &
  Press and hold both buttons together. &
  Both reach 25~mm for 0.20~s. \\
  \textbf{P3.} Recessed button &
  Press the recessed button with the rod and retain the rod. &
  Rod contact and 25~mm of travel persist for 0.08~s. \\
  \textbf{P4.} Three buttons &
  Bridge two buttons with the horizontal rod and press the third. &
  All reach 25~mm for 0.20~s while the rod contacts both bridged buttons. \\
}

\REspecScene{The Wizard's Study}
  {Books, portraits, a mirror, and candles provide clues for a sequence of passages and a final clock.}
  {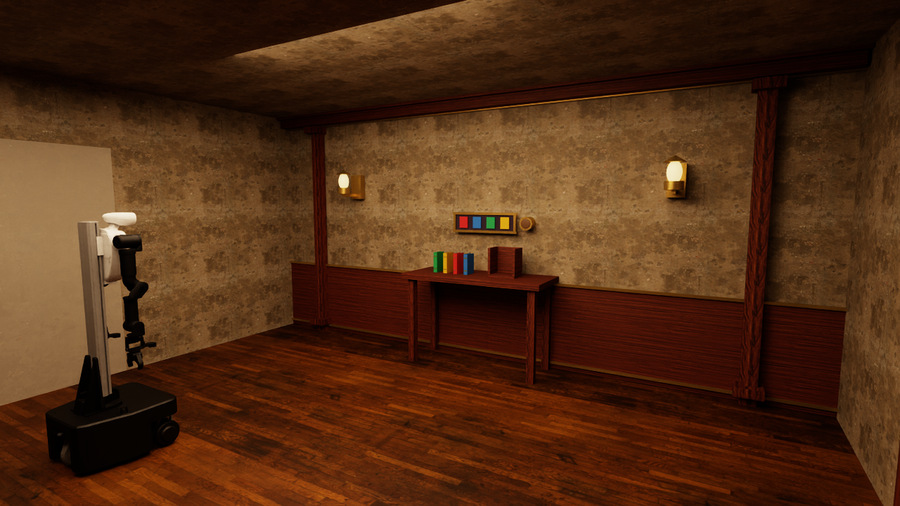}
  {The correct clock stop unlocks the last door. Drive past the exterior finish line.}{
  \textbf{P1.} Bookshelf &
  Arrange the upright books from left to right in red, blue, green, and yellow order. &
  The correct arrangement holds for 0.5~s. \\
  \textbf{P2.} Portraits &
  Follow the gaze of portraits I--III to the globe, skull, and hourglass. Press their symbols in order. &
  The three-press attempt matches the sequence. \\
  \textbf{P3.} Mirror &
  Reverse the reflected moon--star--sun sequence. Enter sun, star, and moon. &
  The opposite panel accepts the three symbols. \\
  \textbf{P4.} Candles &
  Depress both candles and note the clock above them. &
  A 1.5~s simultaneous hold opens the passage. The clock shows three o'clock. \\
  \textbf{P5.} Clock &
  Press stop when the moving hand reaches three o'clock. &
  The press lands within 12$^\circ$ of the target. \\
}
}

\REspecPage{%
\REspecContinued

\REspecScene{Flood Recovery}
  {Raised platforms give access to a leaking valve, a filter housing, a junction, and a manual pump.}
  {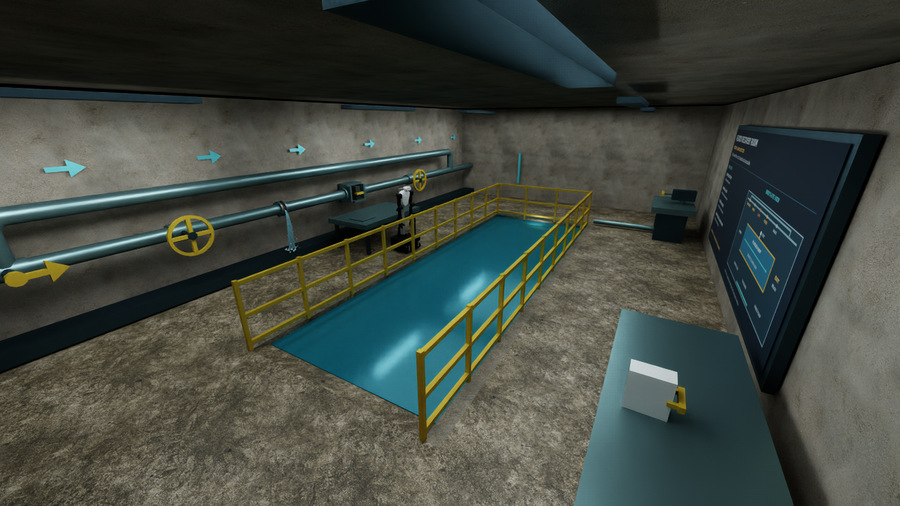}
  {After draining the room, descend the ramp and cross the finish line.}{
  \textbf{P1.} Leak valve &
  Turn the valve to the left of the leak 90$^\circ$ clockwise and release it. &
  The manipulated valve holds within 9$^\circ$ of its target for 0.3~s. \\
  \textbf{P2.} Filter &
  Remove the clogged filter and install the clean filter from the rear bench. &
  The old filter is clear, the new one is seated, and both have been released. \\
  \textbf{P3.} Routing junction &
  Turn the indicator from right to up and release it. &
  The indicator stays within 81$^\circ$--99$^\circ$ for 0.3~s. \\
  \textbf{P4.} Pump &
  Keep the previous settings valid and make three full back--forward--back strokes. &
  All three strokes go from at most 30~mm to at least 265~mm and back. Losing a prerequisite resets the
count. \\
}

\REspecScene{Emergency Generator Room}
  {The manager's memo gives a red-only, blue-only, then dual-battery sequence for restoring the
service-room generator.}
  {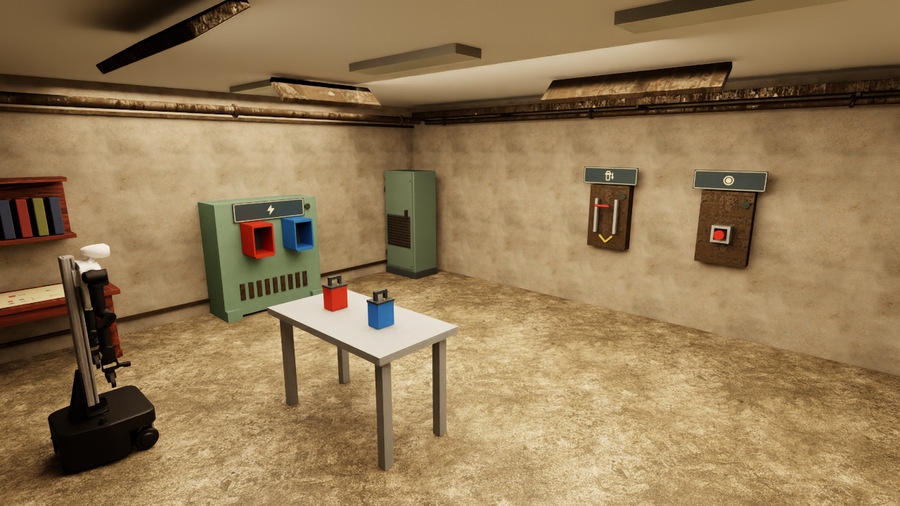}
  {After unlocking the door, drive past the finish line.}{
  \textbf{P1.} Red circuit &
  Seat the red battery alone and press the breaker. &
  Stable seating and a 25~mm contacted stroke arm the breaker. \\
  \textbf{P2.} Blue circuit &
  Remove red, seat blue alone, and pull the safety lever. &
  A 290~mm stroke releases the interlock with the breaker armed. \\
  \textbf{P3.} Dual supply &
  Reinstall red while leaving blue in place. &
  Both batteries are stable with both interlocks latched. \\
  \textbf{P4.} Main switch &
  Slide the main switch right while both batteries are seated. &
  A valid 290~mm stroke starts the generator and displays POWER RESTORED. \\
  \textbf{P5.} Exit button &
  Keep both batteries installed and press the exit button. &
  A valid 25~mm stroke unlocks the door. \\
}

\REspecScene{Physical CAPTCHA}
  {Four stations turn picture selection and shape matching into physical actions. Each station unlocks the
next route.}
  {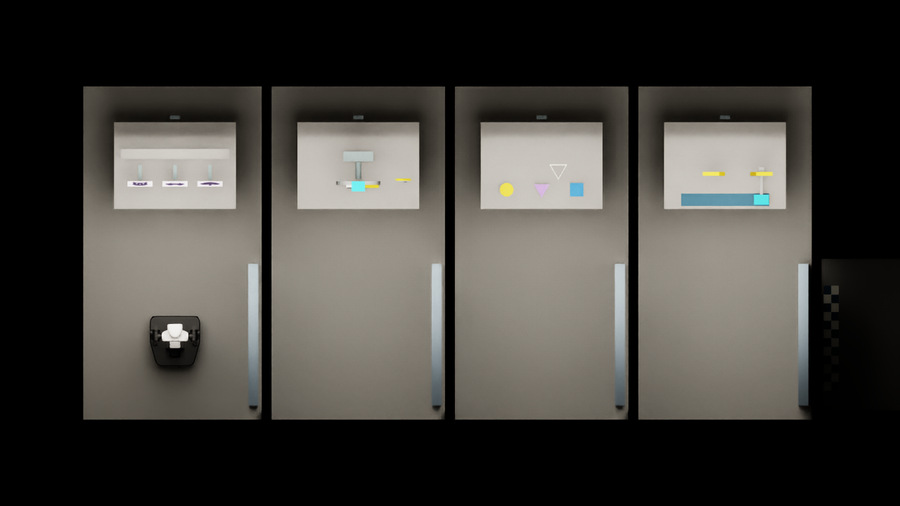}
  {The completed star opens the final door. Cross the exterior finish line.}{
  \textbf{P1.} Cat selection &
  Press and release only the button bearing the cat image. &
  A contacted press reaches 20~mm and no other choice is actuated. \\
  \textbf{P2.} House orientation &
  Rotate the large house to match the reference and release it. &
  The settled orientation stays within 12$^\circ$ for 0.3~s. \\
  \textbf{P3.} Triangle fit &
  Lay the triangle flat on the outlined target and release it. &
  The orientation matches and each position axis is within 18~mm for 0.3~s. \\
  \textbf{P4.} Star slider &
  Slide the right half left to complete the star and release the handle. &
  The slider settles within 20~mm of the target for 1~s. \\
}
}

\REspecPage{%
\REspecContinued

\REspecScene{Math Hell}
  {Two independent classroom tasks reveal the operands for a lock that leads to a fraction puzzle.}
  {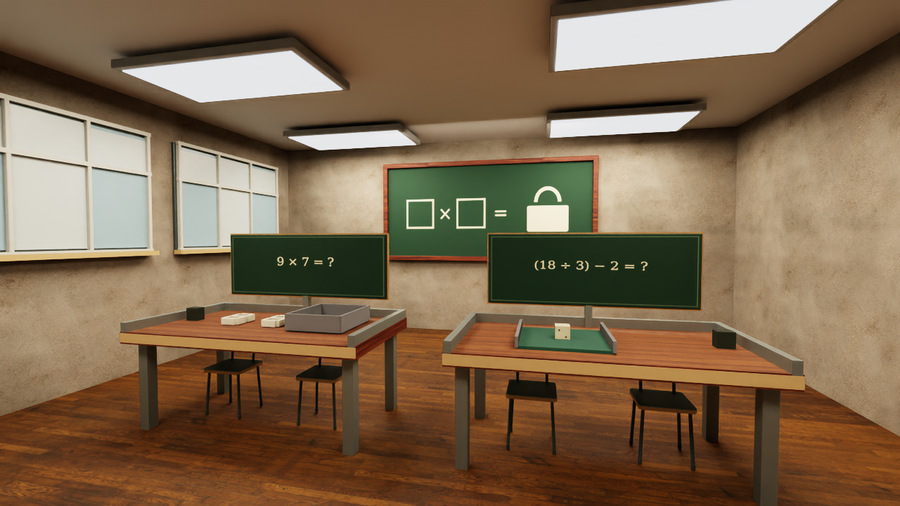}
  {The completed fraction circle opens the exit. Drive into the exterior GOAL region.}{
  \textbf{P1.} Matchsticks &
  Remove three sticks from the display to turn 88 into 63. Put them in the tray. &
  The required sticks are in the tray and the other sticks stay in place. The display reveals 26. \\
  \textbf{P2.} Die &
  Place the die on the tray with four facing upward. &
  The measured placement reveals 19. \\
  \textbf{P3.} Combination &
  Multiply 26 by 19 and set the dials to 494 after P1 and P2. &
  Each dial is within 8$^\circ$ of the corresponding target. \\
  \textbf{P4.} Fractions &
  Fit the one-half, one-third, and one-sixth pieces into the circle. &
  The pieces fill the circle without overlap. The one-quarter distractor stays outside. \\
}

\REspecScene{The Sealed Observatory}
  {An observation log and a light-dependent projection reveal the bearing required to operate a dome and
dial.}
  {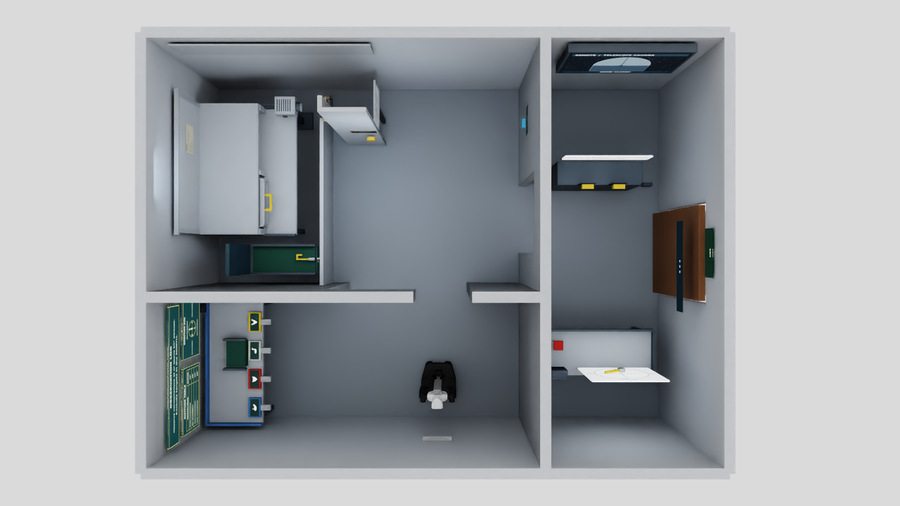}
  {Confirm the bearing and drive past the unlocked exit's finish line.}{
  \textbf{P1.} Constellation &
  Use the log and altitude table to choose the Swan card and place it on the stand. &
  The released card stays on the stand for 0.3~s, opening the first passage. \\
  \textbf{P2.} Filter retrieval &
  Hook the drawer loop, pull the drawer open, and remove the filter. &
  The drawer opens 400~mm, including 360~mm under hook engagement. The filter is removed. \\
  \textbf{P3.} Projection &
  Seat the filter, turn the work light on, and turn the room lights off. &
  The filter and lights meet the required state. The mirrored digits resolve to 315$^\circ$. \\
  \textbf{P4.} Dome &
  Maintain the projection settings and pull both dome handles together. &
  Both contacted handles travel at least 80~mm for 0.5~s. \\
  \textbf{P5.} Bearing &
  With the dome open, press confirm while the needle passes through the 315$^\circ$ quadrant. &
  The needle is strictly inside the upper-left quadrant. A miss incurs a 3~s retry delay. \\
}

\REspecScene{Toyland Marble Workshop}
  {Five workbenches test the release and routing of marbles through different mechanisms into blue
collectors.}
  {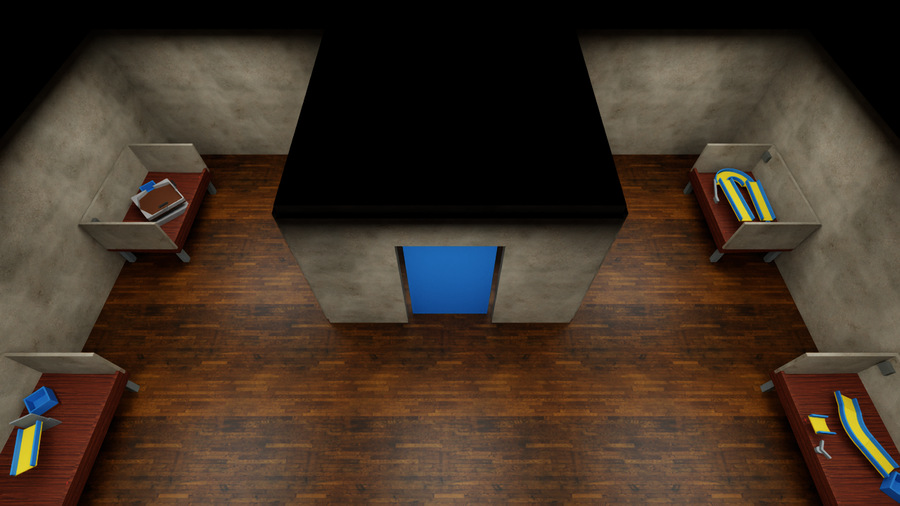}
  {Complete all five workbenches to unlock the final door, then cross the finish line.}{
  \textbf{P1.} Ramp &
  Pick up the marble and release it from the ramp start. &
  The marble follows the ramp and settles in the collector. \\
  \textbf{P2.} U-shaped track &
  Lift the track to the 12~cm detent, then release the marble. &
  The marble travels through the aligned track and settles in the box. \\
  \textbf{P3.} Rotating junction &
  Select the branch connecting the inlet to the box, then release the marble. &
  The marble takes the selected route and reaches the box. \\
  \textbf{P4.} Tilting board &
  Use the handles to tilt the diamond board and route the marble rightward. &
  Handle use and board contact are registered, and the marble settles in the box. \\
  \textbf{P5.} Target bridge &
  Knock down the target, retrieve the same marble, and launch it again across the fallen target. &
  The runtime registers the first return and the second traversal into the box. \\
}
}

\REspecPage{%
\REspecContinued

\REspecScene{Separated Generator}
  {An offline generator requires module placement, a starter wheel, a governor, and a phase-timed
synchronization press.}
  {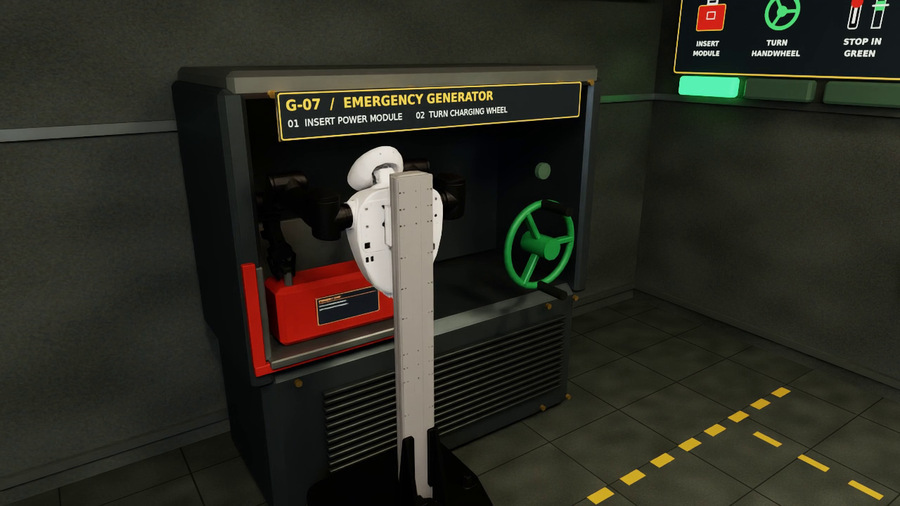}
  {After the exit button is released and the door opens more than 1.32~m, enter the exterior passage.}{
  \textbf{P1.} Module &
  Carry the red power module to the receiving tray. &
  The module center enters the tray bounds. \\
  \textbf{P2.} Starter wheel &
  Turn the starter wheel clockwise. &
  The v2 runtime requires a net half turn. Reverse motion subtracts progress. \\
  \textbf{P3.} Governor &
  Move the lever into the 174--240~mm band and hold it. &
  The lever stays in band below 12~mm/s for 0.7~s. \\
  \textbf{P4.} Synchronization &
  Press the red button in the green interval of the 8~s dial cycle, then release it. &
  The press edge is within the 40$^\circ$--90$^\circ$ window. \\
  \textbf{P5.} Exit button &
  Press and release the green exit button after synchronization. &
  A complete press and release unlocks the door. \\
}

\REspecScene{Appraiser's Archive I}
  {A balance console, reference record, statement drawers, and lamp circuit reuse the identity of a heavier
token.}
  {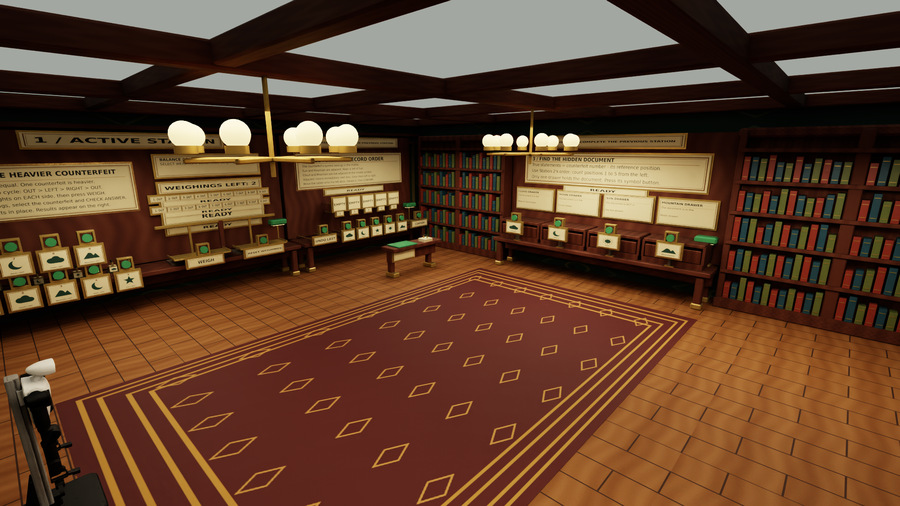}
  {Confirm the reconstructed record and pass through the unlocked vault exit.}{
  \textbf{P1.} Token comparison &
  Assign equal-size groups of one to three tokens to the pans and make two comparisons. &
  Confirm token 5, which bears a star. \\
  \textbf{P2.} Reference record &
  Enter cloud, moon, star, sun, and mountain. Move the tablet to the green dock. &
  The sequence is correct and the tablet is docked at confirmation. \\
  \textbf{P3.} Statement drawer &
  Subtract the star's position (3) from its token number (5). Use the resulting truth count. &
  The cloud drawer has exactly two true statements and reveals the circuit rule. \\
  \textbf{P4.} Lamp circuit &
  Target the second symbol, moon. Press buttons 2, 4, and 5. &
  Only moon is lit when confirmed within the three-press budget. \\
  \textbf{P5.} Final record &
  Apply the three numbered adjacent swaps in order, wrapping the index. Rotate to start with star. &
  Confirm star, moon, mountain, cloud, and sun to unlock the vault. \\
}

\REspecScene{Appraiser's Archive II}
  {A physical balance identifies a heavier weight whose symbol selects the buttons on a wired seal table.}
  {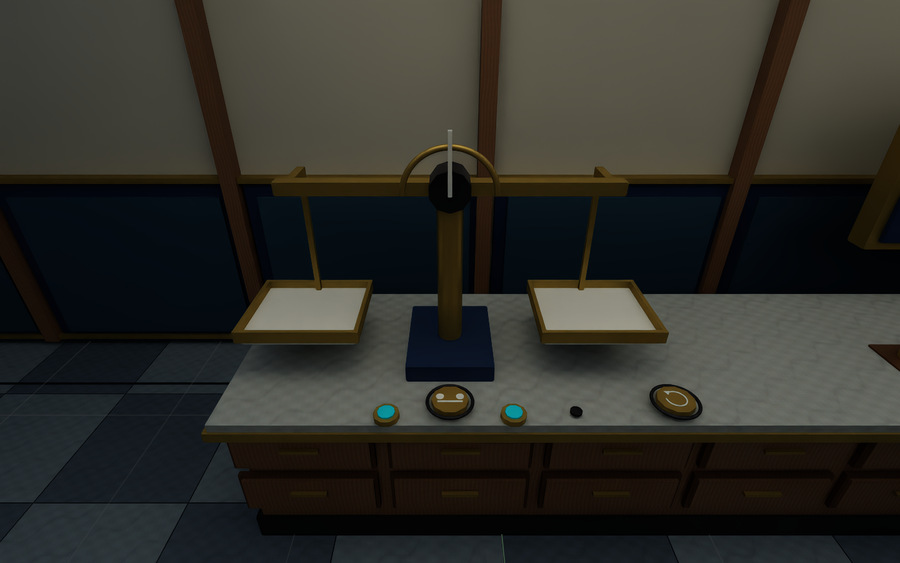}
  {The accepted circuit releases the exit. Drive beyond the door.}{
  \textbf{P1.} Balance &
  Move groups of one or two weights per pan to make two valid comparisons. &
  Select the heavier weight. In the documented instance it is weight 5, marked with a star. \\
  \textbf{P2.} Symbol circuit &
  Trace the wire and press the matching symbols in wire order. &
  The documented star sequence is positions 2, 5, and 8. A wrong input clears the sequence. \\
}
}

\REspecPage{%
\REspecContinued

\REspecScene{Bungeoppang Kitchen}
  {A two-bay pan gives 180~s of active heating for three pastries. The serving station has three additional
prebaked pastries.}
  {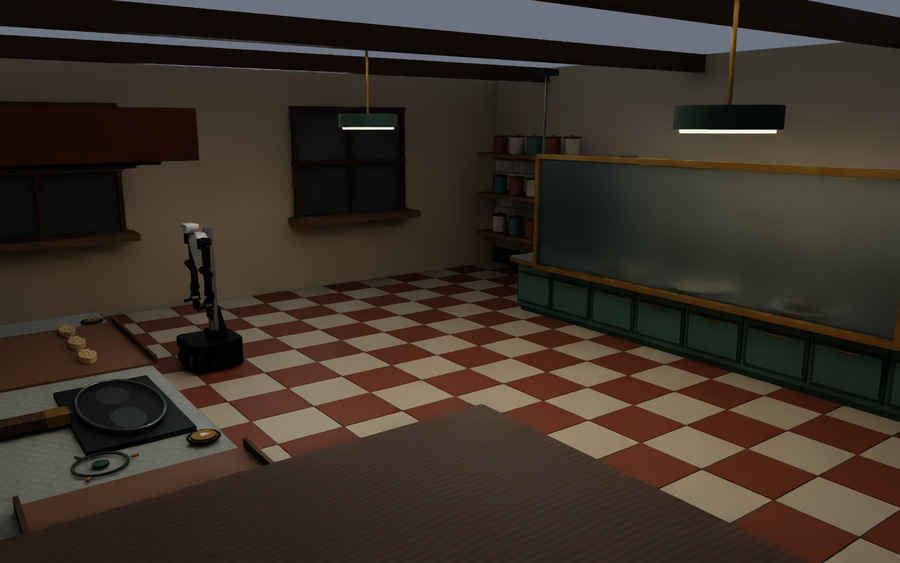}
  {A valid serve action opens the exit. Drive through the door.}{
  \textbf{P1.} Cook both sides &
  Heat two faces per 60~s round. One schedule is A/B fronts, A back/C front, then B/C backs. &
  All six faces cook within 180~s of active heat. The service gate opens. \\
  \textbf{P2.} Serve six pastries &
  Use the three newly cooked pastries to fill the plates, which start at counts of 1, 0, and 2. Press
serve. &
  Each plate holds exactly two cooked pastries. \\
}

\REspecScene{Aurelia Museum}
  {A gallery has five laser rows. A flashlight near the entrance reveals traversable gaps in the beams.}
  {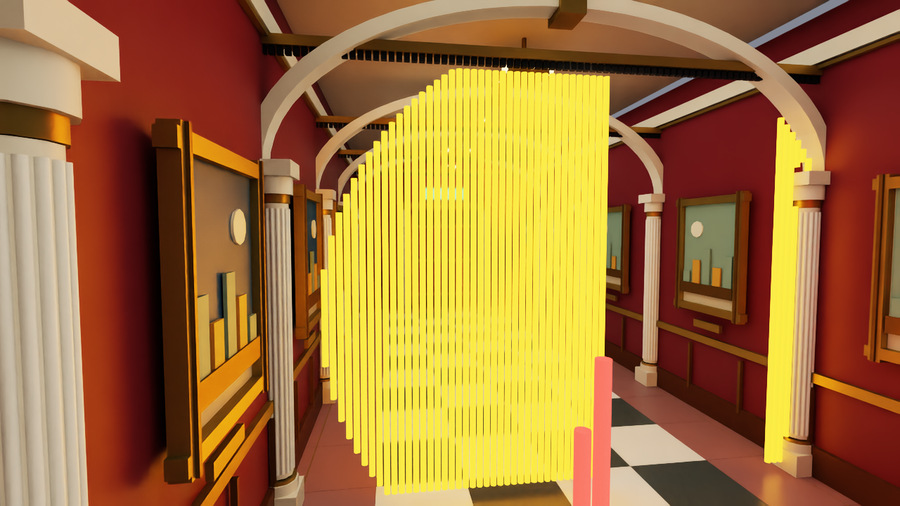}
  {Drive through the far door and reach the exterior goal after the last crossing.}{
  \textbf{P1.} Flashlight &
  Lift the flashlight from the column shelf. &
  The light switches on above 70~mm of lift. \\
  \textbf{P2.} Laser gaps &
  Use the light to find and cross the gap in each row in order. &
  All five crossings are valid. Beam contact or an invalid crossing resets progress. \\
  \textbf{P3.} Gallery exit &
  Pass through the far door after the fifth row. &
  The robot reaches the exit beyond the final laser check. \\
}

\REspecScene{Manor Garden}
  {Sweeping searchlights patrol a garden with a pressure-plate gate and a branch that can keep it open.}
  {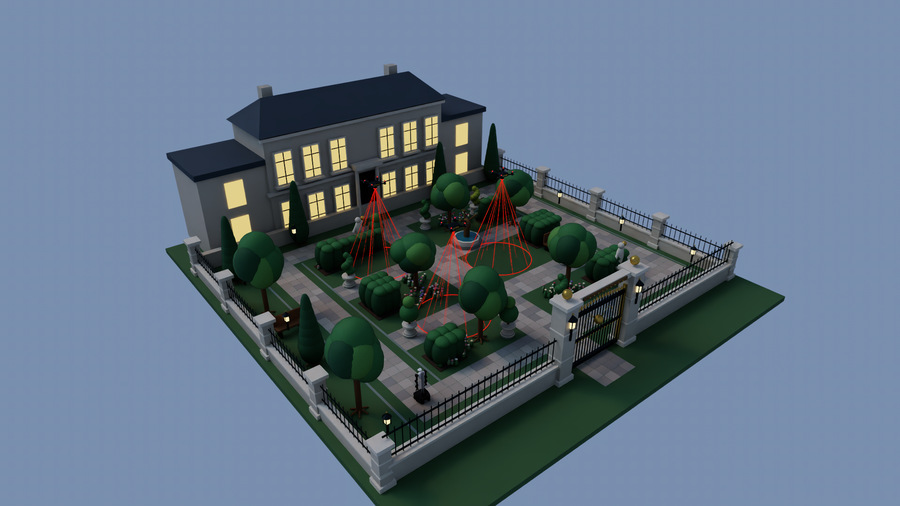}
  {Reach the far side of the open gate without being detected by a searchlight.}{
  \textbf{P1.} Branch &
  Approach between sweeps and lift the branch from its supports. &
  The branch is recovered without detection. Detection resets the attempt. \\
  \textbf{P2.} Pressure plate &
  Place the branch on the gate's pressure plate. &
  The branch holds the plate down and opens the gate. \\
  \textbf{P3.} Gate transit &
  Leave the branch on the plate and drive through the gate while avoiding the lights. &
  The robot reaches the exterior exit region. \\
}

\REspecScene{Synthesis Laboratory}
  {A labeled mixing bench has three ingredient flasks, a receiver, and a wall outlet.}
  {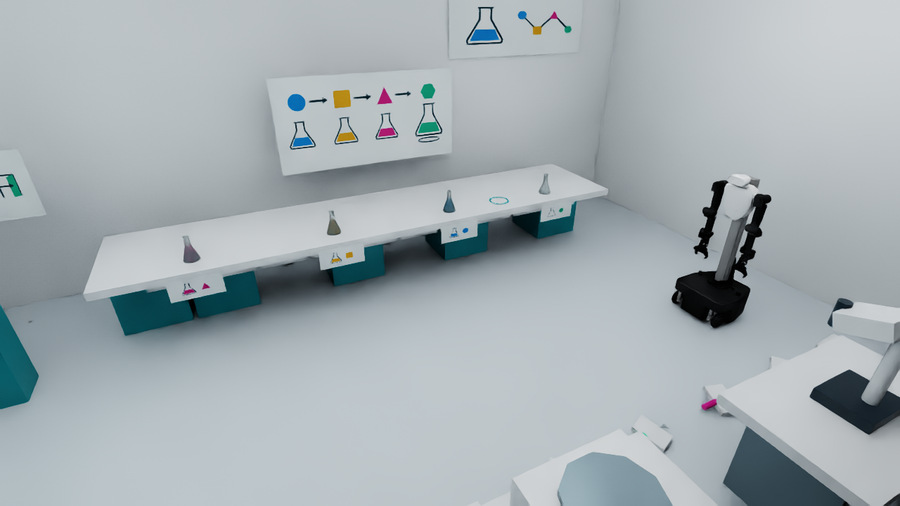}
  {Dispense the valid mixture to unlock the door and cross the exit.}{
  \textbf{P1.} Recipe and outlet &
  Read the recipe, place the receiver on the ring, and pour Azure, Amber, and Magenta in order. Pour the
mix into the outlet. &
  Each grasped, aligned pour holds for 1.2~s. The outlet accepts the completed sequence. \\
}
}

\REspecPage{%
\REspecContinued

\REspecScene{Indexed Library}
  {Entrance arithmetic identifies a book whose extraction lowers a shelf and reveals a concealed passage.}
  {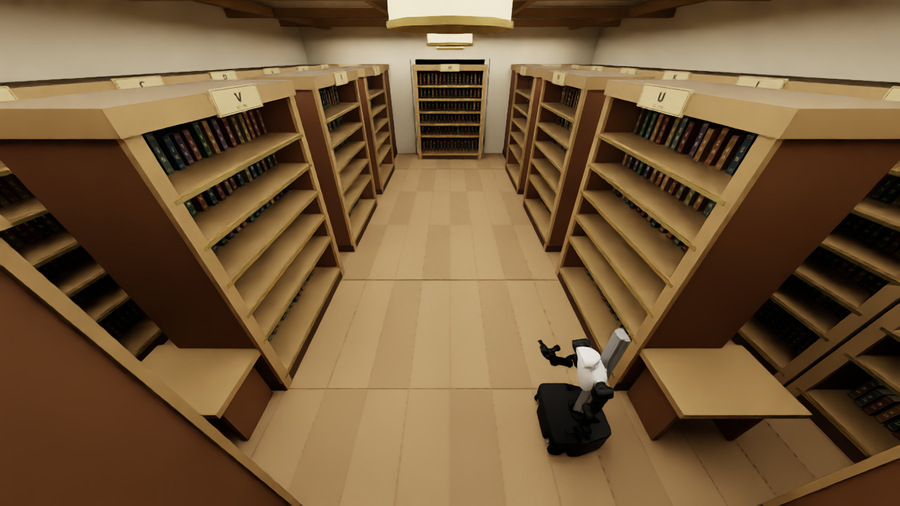}
  {Enter the exit region through the opening after the shelf lowers.}{
  \textbf{P1.} Indexed volume &
  Use 8 + 5 = 13 to get M, and 9 + 8 = 17 to get the index. Grasp and pull M17. &
  The book moves at least 320~mm with both fingers of the grasping hand in contact. \\
}

\REspecScene{Capsized Liner}
  {An inverted ship combines electrified water, a ramp, and a lift. A porthole and chandelier provide
orientation cues.}
  {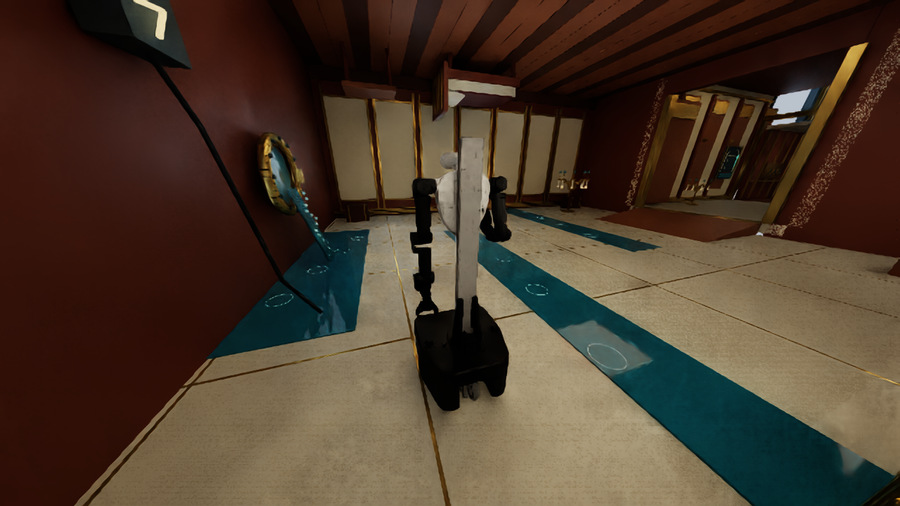}
  {Ride to the safe deck, pass the gate, and enter the exterior hull region.}{
  \textbf{P1.} Dry route &
  Use the orientation cues and travel through dry gaps to the ramp and lift. &
  Reach the lift without entering the electrified water. \\
  \textbf{P2.} Safe deck &
  Read the inverted deck diagram, board the lift, and select original Deck 1. &
  The lift reaches the highest dry landing. \\
}

\REspecScene{Moving Staircase Hall}
  {Three movable stair flights link successive landings. Each flight can translate and rotate.}
  {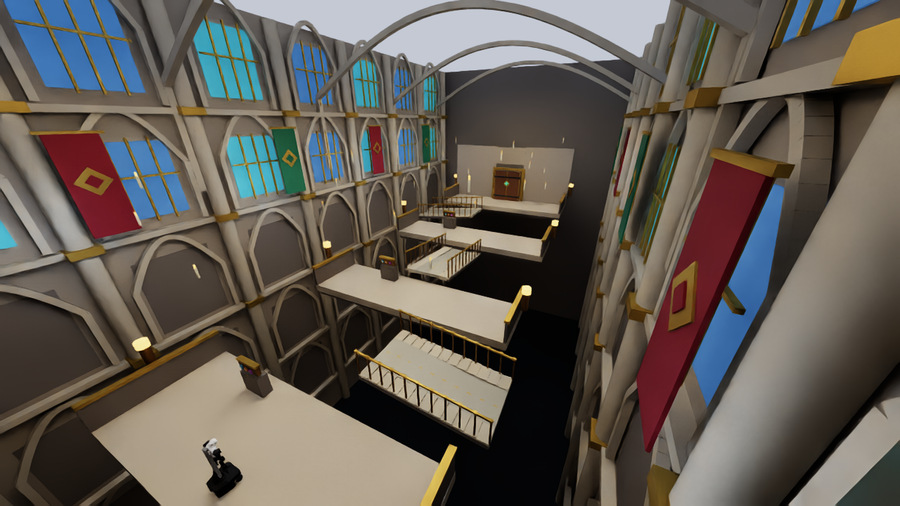}
  {After aligning the three flights, cross the upper passage into the goal.}{
  \textbf{P1.} First flight &
  Press Left once and Rotate three times from the authored start. &
  The first flight connects to the next landing in the middle lane. \\
  \textbf{P2.} Second flight &
  Press Rotate twice at the second station. &
  The middle flight faces uphill in the middle lane. \\
  \textbf{P3.} Upper flight &
  Press Right once and Rotate once at the third station. &
  The three aligned flights open the exit route. \\
}
}

\REspecPage{%
\REspecContinued

\REspecScene{Records Office}
  {A heavy box loads a pressure plate to expose a keycard. A drawer interlock controls the exit reader.}
  {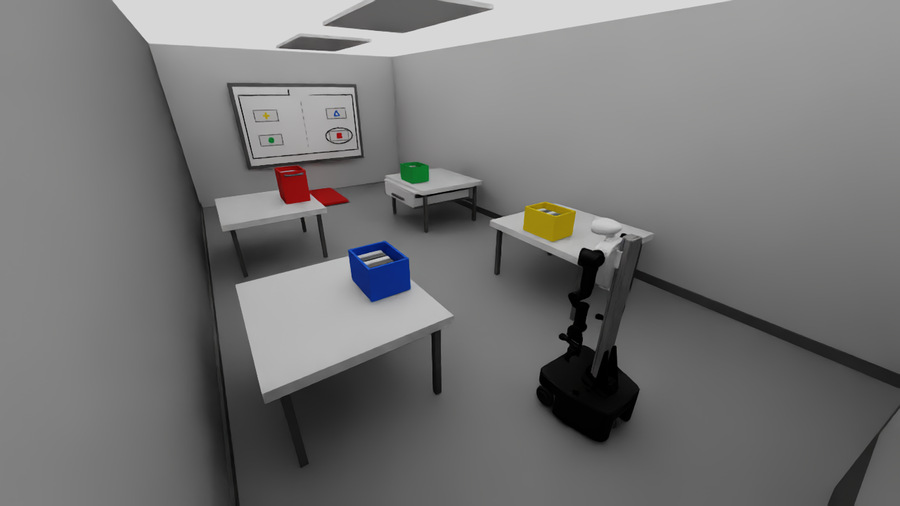}
  {After the reader accepts the card, drive through the open sliding door.}{
  \textbf{P1.} Pressure plate &
  Use the plan to find the red desk and carry its box to the plate. &
  The box holds the plate down and opens the drawer. \\
  \textbf{P2.} Keycard &
  Leave the box on the plate and take the card from the open drawer. &
  The card is removed from the drawer compartment. \\
  \textbf{P3.} Drawer latch &
  Keep the card and push the drawer fully closed. &
  The drawer latches and enables the reader stage. \\
  \textbf{P4.} Card reader &
  Present the card to the reader beside the door. &
  The reader accepts the card with the drawer closed. \\
}

\REspecScene{Power Plant}
  {A live circuit shows how batteries power numbered pads. Two batteries are needed to open the two exit
leaves.}
  {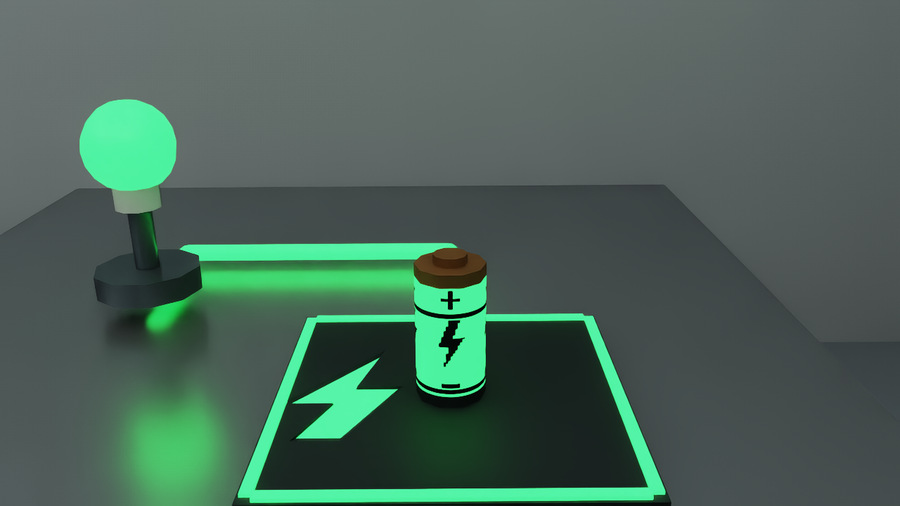}
  {With both leaves powered and open, drive through the passage.}{
  \textbf{P1.} Demonstration circuit &
  Trace the pad-to-bulb wire and remove the demonstration battery. &
  The original circuit is interrupted. \\
  \textbf{P2.} Battery cabinet &
  Place the battery upright on pad 1 and retrieve the second battery. &
  The pad powers the cabinet lock and allows access to the second battery. \\
  \textbf{P3.} Door power &
  Move one battery to pad 2 and the other to pad 3. &
  Both occupied pads power the corresponding exit leaves. \\
}

\REspecScene{Lobby}
  {Movable walls divide the lobby into three stations. Completing each of the first two puzzles raises the
adjacent wall and reveals the next station.}
  {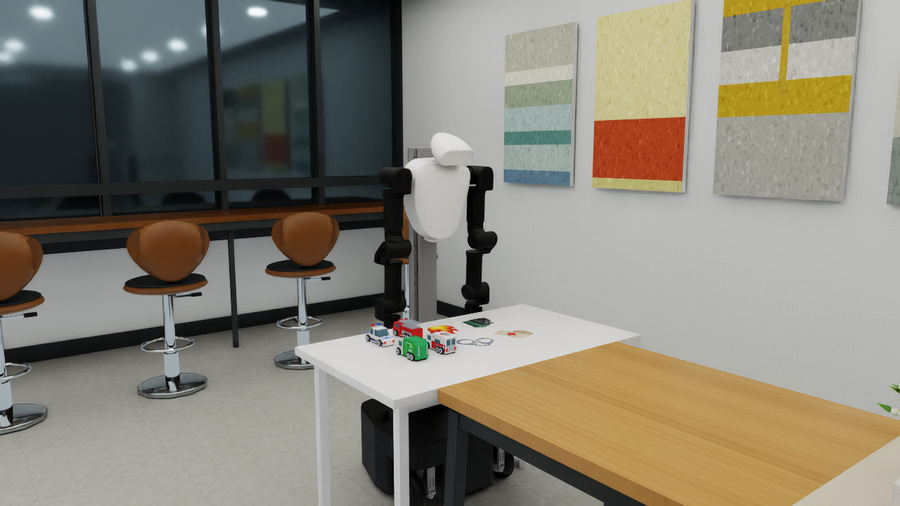}
  {The final puzzle raises the large exit wall. Pass through the opening.}{
  \textbf{P1.} Dispatch Bay &
  Match each toy vehicle to the picture card associated with its role. &
  Every vehicle rests on its matching card. \\
  \textbf{P2.} Tangram assembly &
  Arrange the seven tangram pieces into the target figure. &
  The assembled figure matches the target. \\
  \textbf{P3.} Sword and scabbard &
  Pick up both objects, align the blade with the opening, and insert it. &
  The sword is sheathed. \\
}
}

\clearpage
\endgroup

\printsupplementreferences

\end{document}